\documentclass[Afour,sageh,times]{sagej}
\usepackage{multirow}
\usepackage{moreverb,url}
\usepackage[ruled,linesnumbered,vlined]{algorithm2e}
\usepackage{xcolor}
\usepackage{pifont}
\usepackage{fontawesome}
\newcommand{\bl}{{\textsc BLIT*}}
\newcommand{\bm}{{\textsc BRIT*}}
\usepackage[colorlinks,bookmarksopen,bookmarksnumbered,allcolors=blue!55!black]{hyperref}
 
\usepackage[switch]{lineno}
\newtheorem{theorem}{Theorem}
\newtheorem{lemma}{Lemma}
\newtheorem{definition}{Definition}
\usepackage{subfig}
\usepackage{silence}
\usepackage{tikz}
\newcommand\BibTeX{{\rmfamily B\kern-.05em \textsc{i\kern-.025em b}\kern-.08em
T\kern-.1667em\lower.7ex\hbox{E}\kern-.125emX}}

\newcommand{\alg}{{\textsc BRIT*}}

\newcommand\open{\text{{\textsc{Open}}}\xspace}

\newcommand{\rpT}{$Q_{\text{r}\text{-}\mathcal{F}}$}
\newcommand{\si}{\ensuremath{\mathbf{x}_{\rm{start}}}\xspace}
\newcommand{\sg}{\ensuremath{\mathbf{x}_{\rm{goal}}}\xspace}

\newcommand{\currCost}{\ensuremath{C_{\text{curr}}}\xspace}

\newcommand{\fmin}{\ensuremath{f_{\min}}\xspace}

\newcommand{\fminf}{\ensuremath{\widehat{f}_{\min{\text-}\mathcal{F}}}\xspace}

\newcommand{\fminb}{\ensuremath{\widehat{f}_{\min{\text-}\mathcal{B}}}\xspace}

\newcommand{\cbest}
{\ensuremath{C_{\operatorname{best}}}\xspace}

\newcommand{\ghat}{\ensuremath{{\widehat{g}_{\mathcal{F}}}}}
\newcommand{\ghatb}{\ensuremath{{\widehat{g}_{\mathcal{B}}}}}
\newcommand{\hhat}{\ensuremath{\widehat{h}_{\mathcal{F}}}}
\newcommand{\fhat}{\ensuremath{\widehat{f}_{\mathcal{F}}}}
\definecolor{darkgreen}{rgb}{0.0, 0.5, 0.0}
\newcommand{\ftr}{\ensuremath{{\mathcal{T_F}}}}

\definecolor{mybrow}{rgb}{0.55,0.15,0.2}

\definecolor{vstate}{HTML}{3498DB}

\definecolor{figstart}{rgb}{0.30,0.69,0.31}   
\definecolor{figgoal}{rgb}{0.84,0.15,0.13}    
\definecolor{figpath}{rgb}{0.95,0.50,0.10}    
\definecolor{figobst}{rgb}{0.66,0.49,0.31}    
\definecolor{figcan}{rgb}{0.10,0.15,0.36}     
\definecolor{figtarget}{rgb}{0.80,0.12,0.11}  

\newcommand{\cbar}[1]{\raisebox{0.35ex}{\textcolor{#1}{\rule{2.4ex}{0.65ex}}}}

\newcommand{\btr}{\ensuremath{{\mathcal{T_B}}}}

\newcommand{\gval}{\ensuremath{{g}_{\mathcal{F}}}}
\newcommand{\hval}{\ensuremath{{h}_{\mathcal{F}}}}
\newcommand{\fval}{\ensuremath{{f}_{\mathcal{F}}}}

\newcommand{\allpath}{\ensuremath{\Sigma_{\text{free}}}}

\newcommand{\astate}{\ensuremath{\mathbf{x}}\xspace}
\newcommand{\pr}{\ensuremath{\mathbf{x}.{\mathbf{p}}}\xspace}
\newcommand{\prf}{\ensuremath{\mathbf{x'}.{\mathbf{p}}}\xspace}

\newcommand{\fsuccf}{\ensuremath{f_{\text{near}{\text-}\mathcal{F}}}\xspace}

\newcommand{\near}{\ensuremath{V_{\text{neighbors}{\text-}\mathcal{F}}}\xspace}

\newcommand{\thickrelbar}[1][1.5pt]{\ensuremath{\mathrel{\rule[0.5ex]{1em}{#1}}}}

\newcommand{\dreldbar}[1][1.5pt]{\ensuremath{\mathrel{\rule[0.5ex]{1em}{#1}}\hspace{0.01em}\rule[0.5ex]{1em}{#1}}}

\newcommand{\smallsquare}{\rule{0.25em}{0.25em}} 

\newcommand{\ignore}[1]{}

\makeatletter\newcommand{\onecolalg}{\@twocolumnfalse}\makeatother

\def\volumeyear{2026}
\begin{document}

\runninghead{Wang, Weiss, Koenig, Salzman}

\title{Asymptotically Optimal Sampling-Based Motion Planning by Anytime Incremental Lazy Bidirectional Heuristic Search
} 

\author{ Yi Wang\affilnum{1}, 
         Eyal Weiss\affilnum{2},          Sven Koenig\affilnum{1},
and Oren Salzman\affilnum{3}
}

\affiliation{\affilnum{1} University of California, Irvine, CA, USA\\
\affilnum{2} Carnegie Mellon University, PA, USA\\
\affilnum{3} Technion - Israel Institute of Technology, Haifa, Israel\\  
}

\corrauth{Yi Wang, Department of Computer Science, University of California, Irvine, 3054 Donald Bren Hall, Irvine, CA 92697, USA
}

\email{yi.wang@uci.edu}

\begin{abstract}
Sampling-based motion planning (SBMP) is a dominant paradigm for finding high-quality paths for robots and autonomous systems in high-dimensional continuous state spaces, yet finding such paths efficiently remains an open challenge.
The main computational burdens are edge collision checks, nearest-neighbor (NN) queries, and the curse of dimensionality.
Informed sampling, lazy edge evaluation, and unidirectional heuristic search (Uni-HS) have substantially improved search efficiency. However, these burdens persist as the sampled graph grows, and inefficiencies inherent to the algorithmic structure of Uni-HS can even dominate the overall computational cost.

Bidirectional heuristic search (Bi-HS) with the \emph{meet-in-the-middle property} (MMP) can, in theory, reduce the number of state expansions exponentially, but bringing such a Bi-HS framework into SBMP with practical gains in search efficiency has remained open.

In this paper, we establish the first algorithmic framework for SBMP based on anytime incremental lazy Bi-HS and instantiate it as two algorithms, Bidirectional Lazy Informed Trees (\bl) and Bidirectional Repaired Informed Trees (\bm).
The framework introduces (i)~the first anytime incremental Bi-HS that preserves the MMP and optimality at the search layer, (ii)~a new repair mechanism for adapting to invalid search trees, and (iii)~a selective lazy edge evaluation strategy that concentrates expensive collision detection primarily on states near obstacles.
Both algorithms are probabilistically complete and asymptotically optimal, and they preserve the MMP. Empirical results show that they find initial solutions earlier and converge faster than other SBMP planners, particularly in complex high-dimensional nonholonomic and kinodynamic planning problems.
\end{abstract}


\maketitle

\section{Introduction}
\begin{figure*}[t]
\centering
\subfloat[\centering Lazy unidirectional heuristic search]{
  \scalebox{0.32}{
    \includegraphics[width=\linewidth]{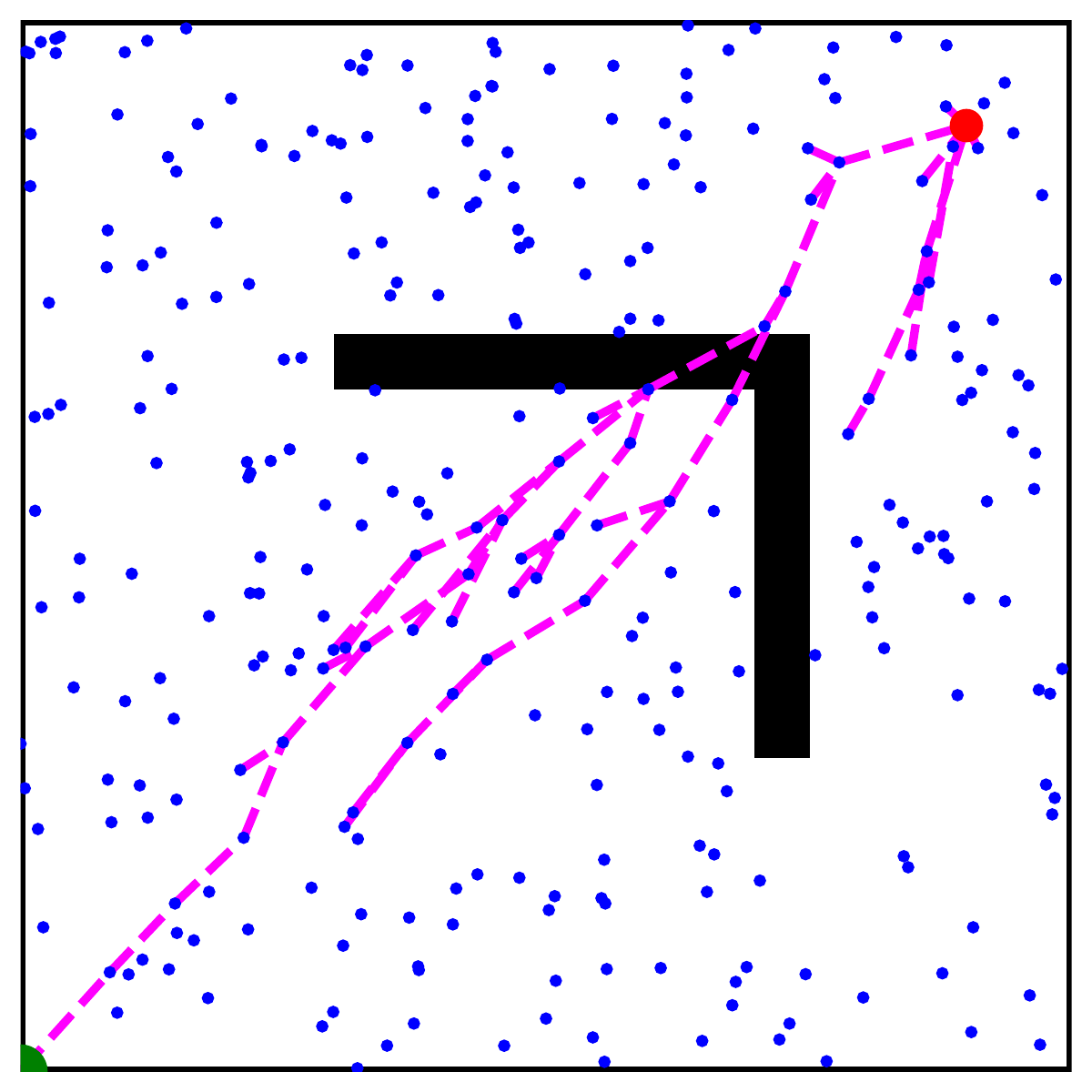}
    
  }
  \label{luhs}
}
\subfloat[\centering Lazy bidirectional heuristic search]{
  \scalebox{0.32}{
      \includegraphics[width=\linewidth]{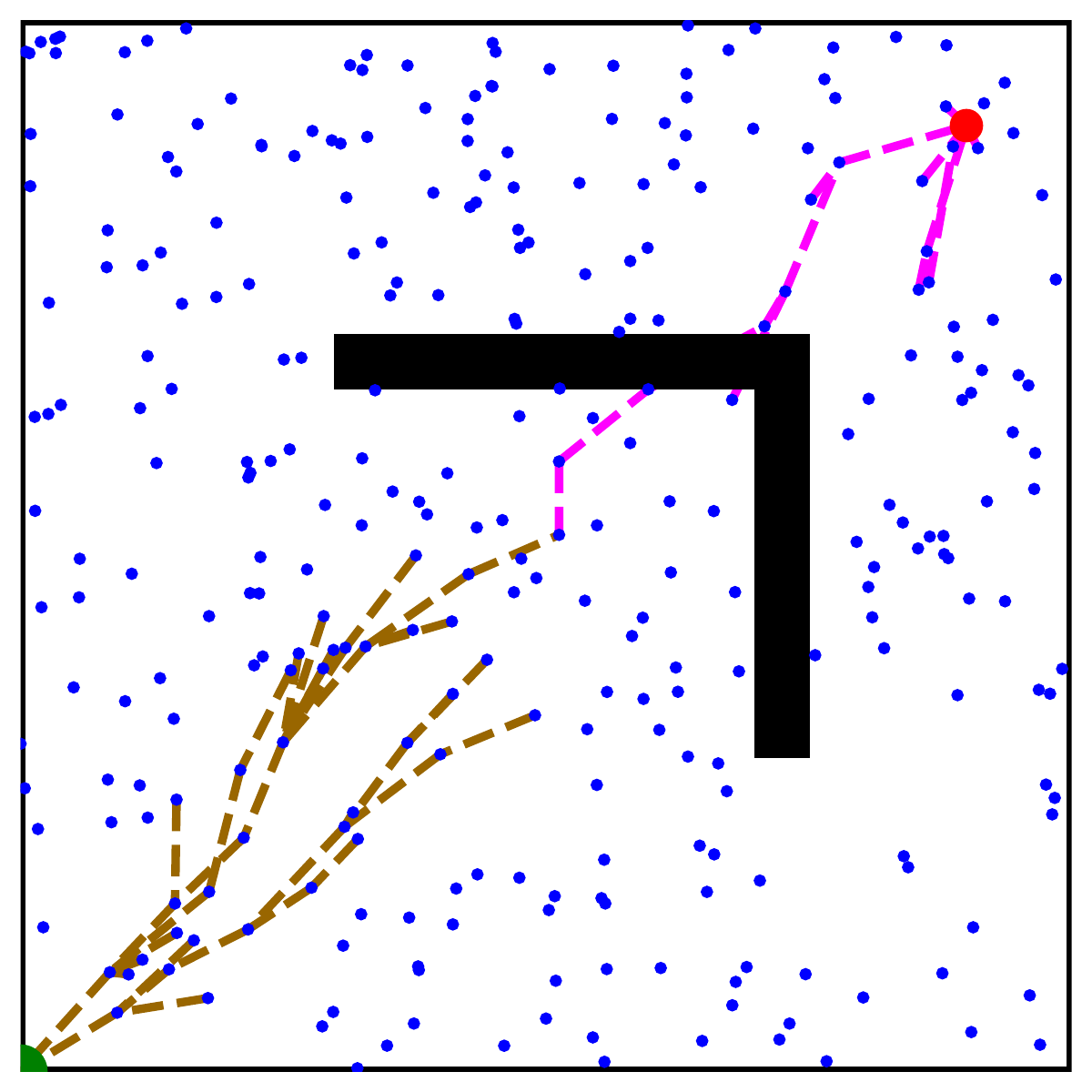}
  }
\label{lbhs}
}
\subfloat[\centering Insufficient samples]{

  \scalebox{0.32}{
    \includegraphics[width=\linewidth]{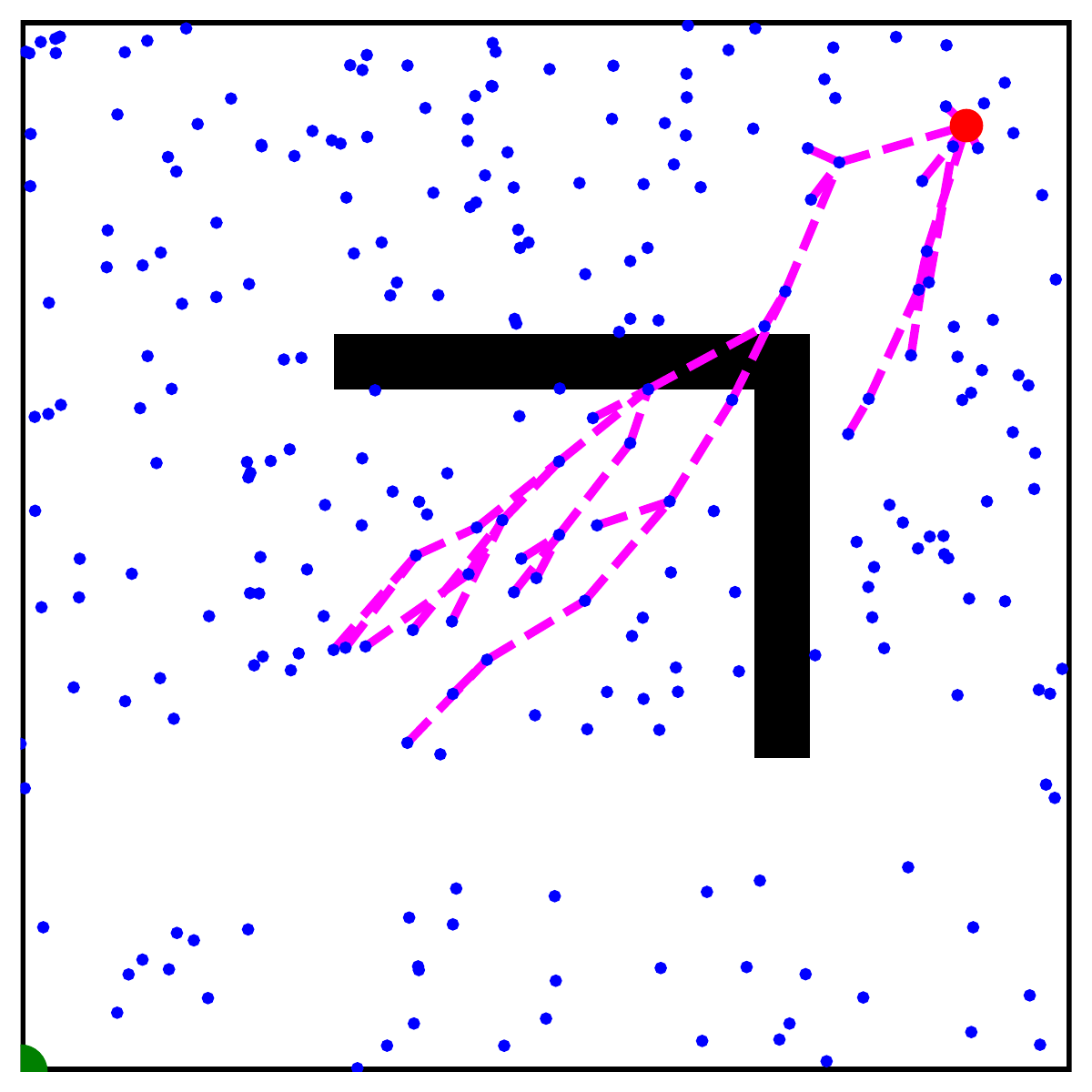}
  }
\label{nfp}
}

\captionsetup{justification=justified, singlelinecheck=false}
\caption{
Lazy unidirectional and bidirectional heuristic search within a batch of samples.
(\textcolor{magenta}{$\dreldbar$}) and (\textcolor{red!60!green}{$\dreldbar$}) represent the forward and backward lazy search trees, respectively, and
\textcolor{red}{$\bullet$} and \textcolor{darkgreen}{$\bullet$} denote the start state $\si$ and the goal state $\sg$.
Fig.~\ref{luhs} shows a lazy unidirectional heuristic search that finds an invalid candidate path, and Fig.~\ref{lbhs} shows a lazy bidirectional heuristic search with the same outcome, in which half of the candidate path is invalid.
In Fig.~\ref{nfp}, too few samples leave the graph without a feasible path.
}
\label{fig:illustrations_ins}
\end{figure*}
Motion planning is a fundamental problem in robot navigation~\citep{lavalle2006planning}. In its basic form, it asks for a feasible path\footnote{Hereafter, a \emph{solution} is a collision-free feasible path.} that avoids obstacles and leads from a given start to a given goal at minimal cost.
Motion-planning algorithms operate over the robot's state space~$X$ (e.g., the configuration space in geometric planning), which they either discretize into a finite set of states or explore by random sampling. Search over a discretized state space suffers from the curse of dimensionality~\citep{bellman}, since the number of discrete states grows exponentially with the dimension of the space. \emph{Sampling-based motion planning} (SBMP) avoids exhaustive discretization by approximating $X$ with randomly sampled states.

SBMP finds high-quality feasible paths in high-dimensional continuous state spaces~\citep{PRM,RRTs}, and over the past decades it has become a leading paradigm for motion planning in robotics and autonomous systems~\citep{Salzman19,orthey2023sampling}.
At a high level, this success rests on two interleaved and complementary steps, namely (S1)~approximating $X$ with a discrete graph whose vertices are sampled states and whose edges represent local motions between nearby states, and (S2)~searching this graph efficiently~\citep{dijkstra1959note} for a collision-free path from the start to the goal.
Asymptotically optimal SBMP (AO-SBMP) algorithms further guarantee convergence to an optimal solution as the number of samples approaches infinity~\citep{rrtStar}.

However, converging to the optimum is computationally demanding, because the basic costs of SBMP, namely collision checking, nearest-neighbor queries, and the curse of dimensionality, grow with both the number of samples and the dimension of the state space~\citep{LazyPRM*,nnexpensive}. Lazy collision checking and heuristically biased sampling mitigate these costs and substantially improve the convergence rate~\citep{akgun,informedrrt,FMT,LazyPRM*,salzman2015asymptotically,lazysp,Salzman19,nnexpensive,kyaw2024greedy}. A different approach, which can be combined with these, processes informed samples in \emph{batches} and runs heuristic search~\citep{Pearl}, a well-established algorithmic foundation for planning, over the resulting graph. We refer to this class of methods, a distinct paradigm within SBMP, as \emph{batch-wise SBMP} (Bw-SBMP)~\citep{bit,abit,EIT,fcit_2024}.

Over the past decade, Bw-SBMP has become a leading paradigm for AO-SBMP and has been studied and applied extensively~\citep{gammell2021asymptotically}. BIT*~\citep{bitj} and AIT*/EIT*~\citep{EIT} are prominent examples of its two main algorithmic foundations, unidirectional heuristic planning and asymmetric bidirectional planning, respectively. Both ground batch-wise planning in the proven machinery of heuristic search. Each batch defines an implicit random geometric graph (RGG)~\citep{penrose2003random} whose candidate edges are defined on demand, and the planner searches this RGG in the order of solution quality estimated by heuristics.
Indeed, existing Bw-SBMP planners build on established heuristic search algorithms, namely the one-shot search A*~\citep{A*}, the incremental search LPA*~\citep{koenig2001incremental}, and the anytime incremental search ATD*~\citep{aine2013truncated,TA*}.

Bw-SBMP planners improve practical planning performance over many other planners, but the basic computational costs persist and grow with the number of samples, particularly for real robotic systems. Incorporating new search algorithms or techniques into these planners is not straightforward either, because it can introduce bottlenecks of its own. These are (i)~repeated restarts or repairs of the entire invalid part of the search, caused by the lazy search paradigm (Fig.~\ref{luhs}), (ii)~less focused sampling and informed exploration in later batches when the heuristic is inadmissible, and (iii)~exhaustive exploration of a batch that contains no solution (Fig.~\ref{nfp}). These inefficiencies are inherent mainly to the algorithmic structure of unidirectional heuristic search (Uni-HS), particularly lazy Uni-HS, and they can become a dominant source of computational cost beyond the basic costs themselves (Sec.~\ref{ch}). Propagating local inconsistency, the foundational mechanism of incremental repair, can also become a bottleneck within SBMP (Sec.~\ref{pli}).

Further progress therefore requires more than refining individual components of existing Bw-SBMP planners. It requires an algorithmic foundation in which heuristic search, lazy edge evaluation, and search-tree recovery reinforce each other, so that informed exploration and the savings of lazy evaluation are preserved while unnecessary search effort and repeated recovery are minimized. In particular, collision-checking effort should concentrate where invalid edges are most likely to affect the search. Such an algorithmic foundation for SBMP has not been established.

\emph{Bidirectional heuristic search} (Bi-HS)~\citep{nicholson1966finding}, another paradigm of heuristic search, has a long history but has seen far less development than its unidirectional counterpart, and it remains largely unexplored in SBMP, particularly in Bw-SBMP.
In theory, Bi-HS can reduce the number of expanded states exponentially, because each search needs to proceed only up to half the solution cost when the \emph{meet-in-the-middle property} (MMP) holds, that is, when neither search expands beyond the midpoint of an optimal solution. However, achieving this promise remained an open question~\citep{bi1,bi2} for nearly half a century, until MM~\citep{mm} became the first Bi-HS algorithm guaranteed to satisfy both the MMP and optimality (together, \emph{MMO}).

Despite these theoretical advantages, achieving practical efficiency in runtime and in state expansions with Bi-HS remained a long-standing challenge. At each iteration, MM requires iterating over the entire \open\ lists of both search directions, which hold the candidate states that may lie on an optimal path, and this can incur a large computational overhead. More recently, MEET~\citep{meet,wang2026tighter} introduced tighter termination conditions with which Bi-HS achieves competitive runtime and state-expansion efficiency while preserving MMO. However, these advances were developed mainly for explicit graphs in discrete state spaces, where edge evaluations are relatively inexpensive. In SBMP, graphs are implicit and edge evaluation can dominate the computational cost, so incorporating the increasingly mature machinery of Bi-HS into SBMP requires a fundamentally different algorithmic framework.

In particular, a lazy Bi-HS framework inherits the inefficiencies already present in Uni-HS-based Bw-SBMP planners. The underlying RGG also grows with each new batch of samples while edge validity is only partially evaluated, so maintaining MMO over this evolving implicit graph poses intertwined theoretical and algorithmic challenges, which remain largely unexplored.

In this paper, we introduce a new class of asymptotically optimal sampling-based motion planners based on lazy Bi-HS (Fig.~\ref{fig:lbihs}). Within this class, we present the first algorithmic framework that incorporates anytime incremental lazy Bi-HS into Bw-SBMP. The framework improves solution quality over time by reusing prior search effort. It gives rise to two algorithms that differ fundamentally in how they recover from invalid candidate paths, \emph{Bidirectional Lazy Informed Trees} (\bl) and \emph{Bidirectional Repaired Informed Trees} (\bm). When a candidate path turns out to be invalid, \bl\ restarts its search from scratch, whereas \bm\ incrementally repairs the invalid search trees to preserve previous search effort.
   
\begin{table*}[!ht]
\centering
\scalebox{1}{
\begin{tabular}{lcc}
\toprule
\textbf{Concept} & \textbf{MM} & \textbf{\bl} $\&$ \textbf{\bm} \\
\midrule
First in Search Class & \textcolor{green}{\textsc{Yes}} & \textcolor{green}{\textsc{Yes}} \\
Graph Changes & \textcolor{red}{\textsc{No}} & \textcolor{green}{\textsc{Yes}} \\
Invalidity Adaptation & \textcolor{red}{\textsc{No}} & \textcolor{green}{\textsc{Yes}} \\
Lazy Edge Evaluation & \textcolor{red}{\textsc{No}} & \textcolor{green}{\textsc{Yes}} \\
Online Heuristic Refinement & \textcolor{red}{\textsc{No}} & \textcolor{green}{\textsc{Yes}} \\
Heuristic Admissibility& \textcolor{green}{\textsc{Yes}} & \textcolor{green}{\textsc{Yes}} \\
MMP and Optimality & \textcolor{green}{\textsc{Yes}} & \textcolor{green}{\textsc{Yes}}\\
Candidate Path Formation &
Frontier-to-frontier meeting &
Frontier-to-tree meeting \\
Termination Condition Complexity &
O($|\open_\mathcal{F}| + |\open_\mathcal{B}| $) & O(1) \\
\bottomrule
\end{tabular}
}
\captionsetup{justification=justified, singlelinecheck=false}
\caption{
Key differences between MM and our planners, \bl\ and \bm.
All planners satisfy the MMP and guarantee optimality.
Unlike MM, \bl\ and \bm\ adapt to invalid search trees and add lazy edge evaluation, online heuristic refinement, and a relaxed termination condition.
$\open_\mathcal{F}$ and $\open_\mathcal{B}$ denote the forward and backward search frontiers, respectively, where a search frontier contains all promising states under consideration that may lead to a better solution. A search tree contains both frontier states and states already incorporated into the corresponding search direction. Evaluating the termination condition of MM requires iterating over both frontiers, which takes O$(|\open_\mathcal{F}|+|\open_\mathcal{B}|)$ time at each iteration, whereas our planners evaluate their termination condition in O(1) time.
}
\label{MMCom}
\end{table*}

\begin{table*}[ht]
\centering
\resizebox{\textwidth}{!}{
\begin{tabular}{@{}llcccccc@{}}
\toprule
 &  &BIT* & ABIT* & AIT* & EIT*  &\textbf{\bl} \& \textbf{\bm}\\
\midrule
\multicolumn{2}{c}{\textbf{First in Search Class}}  &\textcolor{red}{\textsc{No}} & \textcolor{red}{\textsc{No}} & \textcolor{red}{\textsc{No}}& \textcolor{red}{\textsc{No}} & \textcolor{green}{\textsc{Yes}}\\
\midrule
\multirow{4}{*}{\textbf{Forward}}
& {Edge Evaluation}  & Full Check& Full Check & Full Check& Full Check & Lazy \\
& {Invalidity Adaptation}  & \textcolor{red}{\textsc{No}} & \textcolor{red}{\textsc{No}} & \textcolor{red}{\textsc{No}} & \textcolor{red}{\textsc{No}} & \textcolor{green}{\textsc{Yes}} \\
& Online Heuristic Refinement  & \textcolor{red}{\textsc{No}}& \textcolor{red}{\textsc{No}} & \textcolor{green}{\textsc{Yes}} & \textcolor{green}{\textsc{Yes}}& \textcolor{green}{\textsc{Yes}} \\ 
& {Priority Ordering}  & Admissible solution cost & In-/admissible solution cost & Admissible solution cost & In-/admissible solution cost \& effort& Admissible solution cost\\
& {Search Algorithm}  & Edge-queue TLPA* & Edge-queue ATD* & Edge-queue A* & Edge-queue AEES& Vertex-queue Best-First Search  \\

\midrule
\multirow{4}{*}{\textbf{Backward}}
& {Edge Evaluation}  & —& — & Lazy & Lazy & Lazy  \\
& {Invalidity Adaptation} & — & — & \textcolor{green}{\textsc{Yes}} &\textcolor{green}{\textsc{Yes}} & \textcolor{green}{\textsc{Yes}} \\

& Online Heuristic Refinement  & — & — & \textcolor{red}{\textsc{No}} & \textcolor{red}{\textsc{No}}& \textcolor{green}{\textsc{Yes}}  \\ 
& {Priority Ordering}  & — & — & Admissible solution cost & Admissible solution cost \& effort& Admissible solution cost \\
& {Search Algorithm}  & — & — & Vertex-queue LPA* & Edge-queue A*& Vertex-queue Best-First Search \\

\bottomrule
\end{tabular}
}
\captionsetup{justification=justified, singlelinecheck=false}
\caption{
Key components of \bl, \bm, and other Bw-SBMP algorithms.
All planners incrementally approximate the continuous state space by growing a random geometric graph (RGG) with batches of informed samples.
The rows compare edge evaluation, heuristic refinement, adaptation to invalid search trees, priority ordering, and the underlying search algorithm.
Only \bl\ and \bm\ combine lazy edge evaluation with incremental bidirectional heuristic refinement performed \emph{on-the-fly}. A queue represents a search frontier.
}
\label{algs-comparison}
\end{table*}
   
  \subsection{Distinctive Properties of \bl\ and \bm}
  Four properties distinguish \bl\ and \bm\ from other planners (Tables~\ref{MMCom} and~\ref{algs-comparison} give detailed comparisons). First, unlike existing Bw-SBMP planners that search over an implicit RGG, they adaptively refine the heuristic \emph{on-the-fly} for selected states while preserving admissibility. Second, in contrast to MM, they ensure MMO while adapting to graph changes. Third, they go beyond conventional restart strategies and the foundational incremental repair mechanisms of replanning algorithms~\citep{koenig2004lifelong,Dlite,AD*} by incorporating a new lazy edge evaluation strategy (Sec.~\ref{subsec:optimizations}) into their restart and repair procedures, respectively. The lazy incremental repair strategy of \bm\ adapts efficiently to graph changes and makes \alg\ the first anytime incremental Bi-HS algorithm that repairs an invalid search tree instead of restarting from scratch while maintaining MMO. Fourth, \bl\ and \alg\ adaptively concentrate computational effort on states near obstacles.

\subsection{Statement of Contributions}
  \begin{figure}[!ht]
      \centering
      \includegraphics[width=\linewidth]{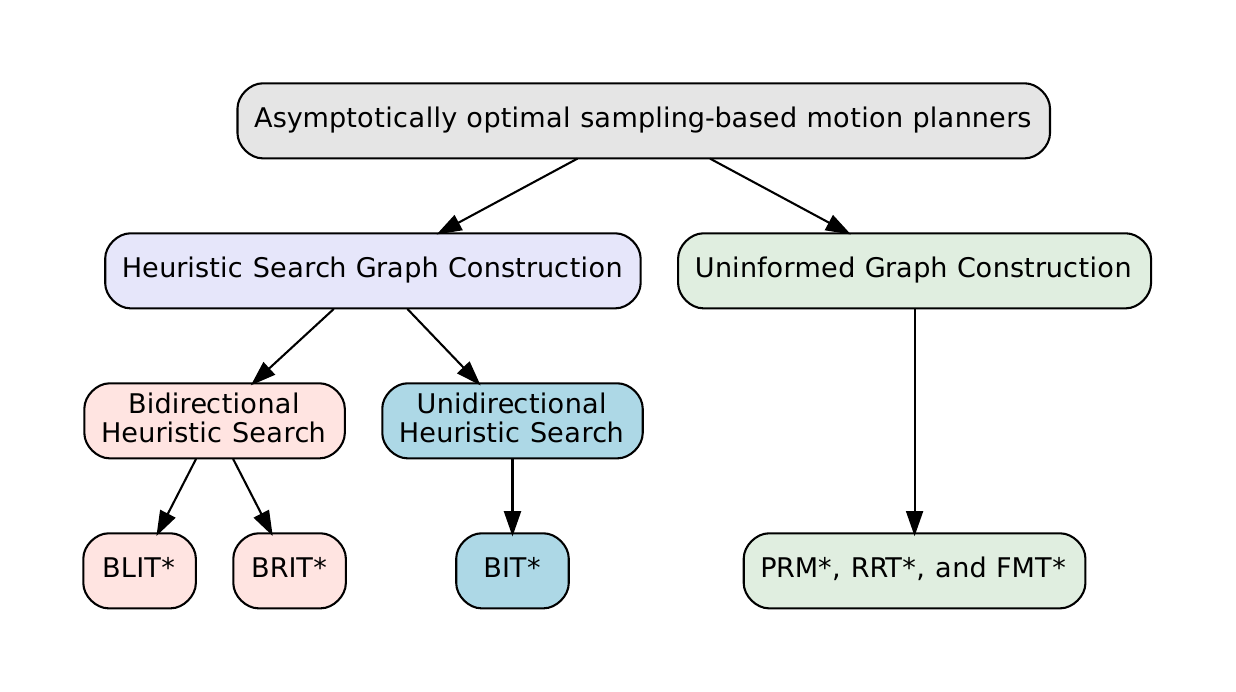}
      \captionsetup{justification=justified, singlelinecheck=false}
\caption{
Taxonomy of asymptotically optimal sampling-based planners by graph construction strategy, annotated with the contributions that each was the first to make.
PRM$^*$, RRT$^*$, and FMT$^*$ introduced graph-based, incremental tree-based, and one-shot batch-based planning, respectively, without using heuristic search to construct the graph or tree.
BIT$^*$ was the first to incorporate unidirectional heuristic search into batch-wise sampling-based motion planning (Bw-SBMP).
\bl\ and \bm\ are the first to develop anytime incremental bidirectional heuristic search with lazy edge evaluation within the Bw-SBMP framework, and they define a new class of asymptotically optimal sampling-based motion planners based on \emph{lazy bidirectional heuristic search}.
}

      \label{fig:lbihs}
  \end{figure} 

   Foundational optimal sampling-based planners, such as RRT*~\citep{rrtStar}, Informed RRT*~\citep{informedrrt}, Lazy RRG*~\citep{LazyPRM*}, and BIT*~\citep{bitj}, advanced the sampling, informed sampling, lazy collision checking, and graph construction aspects of motion planning, respectively. Our work contributes to a complementary and largely unexplored part of the pipeline, namely the search layer and an adaptive, heuristically guided lazy edge evaluation mechanism. These components are essential for efficient optimal planning in high-dimensional continuous state spaces, on graphs that may contain invalid edges, and with expensive edge evaluation, all common in real-world robotic applications.

   This paper builds on ideas first presented in~\citet{blit}. It presents the first systematic analysis of MMO in anytime incremental Bi-HS and the first algorithms within Bi-HS and its anytime incremental variants that achieve asymptotic optimality, probabilistic completeness, and the MMP simultaneously within AO-Bw-SBMP (Fig.~\ref{fig:lbihs}).

   The contributions of this paper are as follows.
   (i)~We establish the first algorithmic foundation for SBMP based on anytime incremental lazy Bi-HS, which generalizes \bl.
   (ii)~We introduce \bm, a lazy Bw-SBMP algorithm that answers an open question, namely whether a heuristic search framework with incremental repair, which reuses prior search effort, can be more efficient than restarting from scratch, even when invalidity affects large parts of the search trees.
   (iii)~We prove that \bl\ and \bm\ are asymptotically optimal and probabilistically complete, and that they satisfy the \emph{meet-in-the-middle} property.
   (iv)~We demonstrate empirically the effectiveness, efficiency, and robustness of \bl\ and \bm\ on a variety of robotic systems with high-dimensional continuous state spaces, including geometric, nonholonomic, and kinodynamic systems.
   We believe that these contributions provide an algorithmic foundation for future research on efficient planning and replanning in high-dimensional continuous state spaces, with potential applications in real-world robotics and intelligent systems, for both single-robot and multi-robot planning.

   The remainder of this paper is organized as follows. Sec.~\ref{sec:problem} defines the problem and the classes of planners we consider, and Sec.~\ref{sec:related} reviews related work and the challenges that heuristic search faces in SBMP. Sec.~\ref{sec:notation} introduces our notation, and Sec.~\ref{sec:framework} describes the main procedure and the procedures shared by \bl\ and \bm. Secs.~\ref{sec:blit} and~\ref{sec:brit} describe the procedures specific to \bl\ and to \bm, respectively, and Sec.~\ref{subsec:optimizations} describes their algorithmic components. Sec.~\ref{sec:analysis} analyzes their theoretical properties, and Sec.~\ref{sec:experiments} reports our experiments. Sec.~\ref{limita} discusses limitations, and the last section concludes the paper.


\section{Problem Setting and Formulation}\label{sec:problem}
This section defines the planning problem and the classes of planners that we consider. Our setting and formulation closely follow those of~\citet{rrtStar,bitj}.

\subsection{Problem Setting}

We consider the robot's state space, an $n$-dimensional continuous space $X \subseteq \mathbb{R}^n$. Each state specifies the robot's configuration (e.g., position and orientation) and, when system dynamics are considered, may also include variables such as velocity, angular velocity, acceleration, torque, and jerk.
The space is partitioned into the obstacle region $X_{\text{obs}}$ and the collision-free region $X_{\text{free}}$.
The obstacle region $X_{\text{obs}} \subset X$ contains the states in which the robot intersects obstacles, called \emph{invalid states},
and $X_{\text{free}} = \text{cl}(X \setminus X_{\text{obs}})$ contains the states in which it does not, called \emph{valid states},
where $\text{cl}(\cdot)$ denotes the closure of a set.

To support optimal motion planning, we assume, following~\citet{rrtStar,bitj}, that $X$ is equipped with a well-defined metric $ \rho : X \times X \rightarrow \mathbb{R}_{\geq 0} $, defined for all pairs of states in $X$, that gives the transition (edge) cost between them, regardless of whether the corresponding edge lies entirely within $X_{\text{free}}$. Besides avoiding obstacles, a state may be subject to geometric constraints (e.g., joint limits), dynamic constraints (e.g., limits on velocity, angular velocity, acceleration, torque, and jerk), or both. The metric accounts for these constraints through the cost of an optimal transition path or of the control effort (e.g., the Euclidean distance in geometric planning, Dubins or Reeds-Shepp paths for nonholonomic systems, or the trajectory cost of an optimal controller for kinodynamic systems). We further assume that $X$ is a measurable subset of \(\mathbb{R}^n\), and that both $X$ and \(X_{\text{free}}\) have well-defined Lebesgue measures~\citep{informedrrt}. These assumptions provide the basic structure that sampling-based motion planning requires, whereas asymptotic optimality additionally depends on the assumptions of the underlying sampling-based planner.

\citet{rrtStar} formulate their theoretical analysis on $X = (0,1)^d$, whereas BIT*~\citep{bit,bitj} considers $X \subseteq \mathbb{R}^n$, where $d$ and $n$ denote the dimensions of the respective state spaces.
Our formulation neither requires $X$ to be a manifold nor excludes state spaces with a manifold structure. It imposes no manifold or topological assumptions beyond those of the underlying sampling-based planner. It requires well-defined notions of sampling, feasible transition generation, and transition cost, together with the planner-specific conditions for asymptotic optimality, in line with the general assumptions of prior formulations of optimal kinodynamic sampling-based motion planning~\citep{krrt,webb2013kinodynamic,kinorrt*}.



\subsection{Problem Definition}

We are given a start state and a goal state $\si, \sg \in X_{\text{free}}$.
A path $\sigma:[0,1]\rightarrow X_{\text{free}}$ is a continuous mapping with $\sigma(0) = \si$ and $\sigma(1) = \sg$.
We denote by \allpath\ the set of all collision-free paths with bounded total variation. The cost $C(\sigma)$ of a path $\sigma \in \allpath$ is a nonnegative real number.
Following~\citet{rrtStar}, we assume that the cost function $C:\allpath \rightarrow \mathbb{R}_{\ge 0}$ is monotonic, bounded, and continuous.
\begin{definition}[Optimal Motion Planning Problem~\citep{rrtStar}]
    The optimal motion planning problem asks for a path of minimal cost if one exists. Formally, find $\sigma^* \in \allpath$ such that \[
C(\sigma^*) = \min_{\sigma \in \allpath} C(\sigma).
\]
\end{definition}

Let $\mathbf{ALG}_\mathcal{M}$ be a motion planning algorithm.

\begin{definition}[Anytime Motion Planning Algorithm]\label{dfi:2}
 $\mathbf{ALG}_\mathcal{M}$ is \emph{anytime} if it can be terminated at every finite planning time $t>0$ and then returns a path $\sigma_t \in \allpath$.

Formally, $\mathbf{ALG}_\mathcal{M}$ returns a sequence of paths $\{\sigma_1, \sigma_2, \dots, \sigma_k, \dots\} \subset \allpath$ satisfying 
\begin{align*}
    &C(\sigma_{t+1}) \le C(\sigma_t), 
      \quad \forall\, t \ge 1 
      &&\text{(monotonic refinement)},\\[2pt]
     \text{and}~ 
    &\lim_{t \to \infty} C(\sigma_t) = C(\sigma^{\!*})
      &&\text{(asymptotic optimality)},
\end{align*}
where $C(\sigma^*)$ is the optimal cost, assuming $C(\sigma^*) < \infty$. Sampling-based planners typically achieve monotonic refinement by
adding samples.
\end{definition}

Probabilistic completeness is a fundamental prerequisite for the optimality of an $\mathbf{ALG}_{\mathcal M}$ in sampling-based motion planning, and it is typically established under the assumption of \emph{robust feasibility}.

\begin{definition}[Robust Feasibility~\citep{rrtStar}]
    A motion planning problem is \emph{robustly feasible} if and only if (iff) there exists a path $\sigma \in \allpath$ with strictly positive clearance from all obstacles.
\end{definition}

 Let $\mathcal{P}$ be a robustly feasible planning problem. 
\begin{definition}[Probabilistic Completeness~\citep{rrtStar}]
$\mathbf{ALG}_\mathcal{M}$ is \emph{probabilistically complete} iff, for any $\mathcal{P}$, the probability that $\mathbf{ALG}_\mathcal{M}$ finds a solution tends to one as the number of samples approaches infinity.
Formally,
$$
\lim_{q \rightarrow \infty} \mathbb{P}\left[\sigma_{q, \mathbf{ALG}_\mathcal{M}} \in \Sigma_{\text{free}}\right] = 1,
$$
where $\sigma_{q, \mathbf{ALG}_\mathcal{M}}$ denotes the path found by $\mathbf{ALG}_\mathcal{M}$ after $q$ samples, if one exists, with $\sigma_{q, \mathbf{ALG}_\mathcal{M}}(0) = \si$ and $\sigma_{q, \mathbf{ALG}_\mathcal{M}}(1) = \sg$.
\end{definition}

\begin{definition}[Asymptotic Optimality~\citep{rrtStar}]
 $\mathbf{ALG}_\mathcal{M}$ is \emph{asymptotically optimal} if, for any $\mathcal{P}$ with $C(\sigma^*)$, the probability that the solution cost returned by $\mathbf{ALG}_\mathcal{M}$ converges to $C(\sigma^*)$ is one as the number of samples approaches infinity.
Formally,
\[
 \mathbb{P}\left(\lim_{q \rightarrow \infty}  C(\sigma_{q, \mathbf{ALG}_\mathcal{M}}) = C(\sigma^*)\right) = 1,
\]
where $\sigma_{q, \mathbf{ALG}_\mathcal{M}}$ is the path returned by $\mathbf{ALG}_\mathcal{M}$ from $q$ samples, if one exists, and $\sigma^*$ is an optimal solution,  with $\sigma_{q, \mathbf{ALG}_\mathcal{M}}(0) = \si$ and $\sigma_{q, \mathbf{ALG}_\mathcal{M}}(1) = \sg$. If no solution is found, we define $C(\sigma_{q,\mathbf{ALG}_{\mathcal M}})=\infty$.
\end{definition}

We next define the \emph{lazy edge evaluation strategy} (LEES)~\citep{LazyPRM*}, which is commonly used in motion planning to reduce the computational overhead of frequent or exhaustive collision checks.

\begin{definition}[Lazy Edge Evaluation Strategy]
An edge evaluation strategy is \emph{lazy} iff it does not check the validity of an edge when the edge is formed, but defers the check until the edge is needed (e.g., for inclusion in a path).
\end{definition}

\begin{definition}[Implicit Random Geometric Graph~\citep{bitj}]
A random geometric graph (RGG) is \emph{implicit} if its potential edges are defined by a geometric connection rule instead of being constructed and stored in advance, and its adjacency relationships are determined on demand during the search, without constructing the entire graph.
\end{definition}

\begin{definition}[Explicit Graph]
    A graph is \emph{explicit} if its edges and adjacency relationships are constructed and stored before the search, so that they are directly available to the search.
\end{definition}

Let $\mathcal{G}$ be an implicit RGG constructed from a given number of informed samples with a specific connection strategy, and suppose that a path $\sigma \in \allpath$ exists.

\begin{definition}[Batch-Wise Sampling-Based Motion Planning]
 $\mathbf{ALG}_\mathcal{M}$ is a \emph{Bw-SBMP} planner if it constructs $\mathcal{G}$ incrementally from successive batches of informed samples and, after each new batch is added, performs a heuristic search over $\mathcal{G}$ between $\si$ and $\sg$. The search is anytime, that is, it continually improves the solution as new batches are incorporated.
\end{definition}

 A \emph{lazy heuristic search} avoids unnecessary collision checks of edges that are not part of a candidate path, which reduces the computational burden.

\begin{definition}[Lazy Heuristic Search]
A heuristic search algorithm is \emph{lazy} if it omits or defers edge-validity checks in $\mathcal{G}$ and, before a candidate path $\sigma$ is found, checks collisions selectively instead of exhaustively.
\end{definition}

We consider an incremental heuristic search strategy adapted to the case in which a candidate path turns out to be invalid.\footnote{
Unlike the typical invalidation of search trees by environmental changes, the invalidity considered here arises from the deferred edge-validity checks inherent to lazy search.
}

\begin{definition}[Incremental Heuristic Search]
A heuristic search is \emph{incremental} iff, after detecting that the current path $\sigma$ is invalid, it reuses previous search effort, including previously computed state labels and search-tree information, to find a new candidate path efficiently, either by restarting from scratch or by repairing the affected parts of the search trees.
\end{definition}

\begin{definition}[MM-Optimality]
A bidirectional heuristic search algorithm is \emph{MM-optimal} iff it is guaranteed to (i)~find an optimal solution and (ii)~satisfy the MMP.
\end{definition}

\begin{definition}[Informed Sampling~\citep{informedrrt}]\label{informSet}
A sampling method is \emph{informed} iff it samples from the subset of states whose estimated solution cost may improve the incumbent solution. Given an estimate $\hat{f}(\astate)$ of the cost of a solution through state \astate, this \emph{informed set} consists of the states with $\hat{f}(\astate) < C(\sigma_{q, \mathbf{ALG}_\mathcal{M}})$.
\end{definition}



 \section{Related Work}\label{sec:related}
 This section reviews heuristic search in discrete state spaces, lazy collision checking, bidirectional search in SBMP, and Bw-SBMP with heuristic search, and then discusses the challenges that heuristic search faces in SBMP and the cost of propagating local inconsistency. Unlike all of these lines of work, \bl\ and \bm\ embed anytime incremental bidirectional heuristic search in batch-wise sampling-based motion planning and concentrate computational effort on states close to obstacles.
\subsection{Heuristic Search in Discrete State Spaces}
Heuristic search~\citep{Pearl}, a fundamental algorithmic framework for efficient planning in artificial intelligence, finds high-quality solutions for arbitrary pairs of start and goal states by exploring promising states first. A heuristic estimates the cost from a state to the goal and guides the search toward the goal. By their search mechanism, heuristic search algorithms fall into two paradigms, unidirectional and bidirectional heuristic search.
 \subsubsection{Unidirectional Heuristic Search}
 
  Unidirectional heuristic search (Uni-HS), which explores the state space in a single direction, has long been a dominant paradigm in motion planning~\citep{A*,koenig2001incremental,Dlite}. In complex environments with finite planning time, however, finding an optimal solution can be difficult or infeasible. Anytime heuristic search algorithms address this challenge by finding an initial solution quickly and improving it iteratively until the planning time expires. Anytime Repairing A* (ARA*)~\citep{ARA} first returns a suboptimal solution with an inflated heuristic (a loose bound) and then gradually decreases the inflation, which narrows the search toward an optimal solution and guarantees optimality if the planning time suffices. Its reuse of previous search effort while it tightens the bound makes the search efficient. Anytime Weighted A* (AWA*)~\citep{AWA} finds an initial, possibly suboptimal solution with an inadmissible heuristic and then improves it, using a lower-bound evaluation function, until it converges to an optimal solution given enough planning resources.
These planners are designed mainly for static environments and do not adapt to dynamic ones.

An optimal solution can also quickly become obsolete when the environment changes. Incremental heuristic search algorithms~\citep{koenig2001incremental,Dlite,sun2008generalized} respond to such changes in a dynamic graph by reusing prior search effort to find a new feasible path efficiently in unknown or dynamic domains. Anytime incremental heuristic search algorithms~\citep{AD*,TA*,lim2022lazy} address dynamic changes and limited planning resources together, refining the current solution within the available planning time and repairing it efficiently, with previous search effort, when the graph changes.

Lifelong Planning A* (LPA*)~\citep{koenig2001incremental} returns shortest paths between given start and goal locations in dynamic environments, recomputing only the parts of the path affected by changes instead of searching from scratch. D* Lite~\citep{Dlite} returns shortest paths from the goal to the robot's current location as edge costs change while the robot moves toward the goal, and it sets the cost of edges that become untraversable to infinity. Adaptive A*~\citep{sun2008generalized} replans a minimum-cost path from the robot's current location to a given set of goal locations whenever the graph changes, and it updates its heuristic values incrementally from previous searches, which makes each search more informed and more efficient. Anytime Dynamic A* (ADA*)~\citep{AD*} combines anytime planning with replanning in dynamic environments. It decreases the heuristic inflation to improve the solution cost when more planning time is available, and it corrects the solution as the graph changes. Anytime Truncated D*~\citep{TA*} is a variant of ADA* that uses truncation to improve both planning and replanning. Lifelong-GLS~\citep{lim2022lazy} uses a lazy LPA* search tree with admissible heuristic edges to find a new optimal path quickly while minimizing the overhead of edge evaluations in dynamic environments.

\subsubsection{Bidirectional Heuristic Search}
  Research on bidirectional heuristic search has grown in recent years, owing to its potential to reduce the search space and its theoretical efficiency~\citep{mm,sturtevant2018brief,alcazar2021consistent,kuroiwa2021front,hu2022bidirectional,SiagSFS23}.
  Most Bi-HS algorithms use a {\em front-to-end} heuristic, which estimates the distance from a state to the origin of the opposite search.
   Achieving the {\em meet-in-the-middle} property (MMP) of the forward and backward searches with such a heuristic is difficult, as discussed by~\citet{bi2}, who posed two conjectures. Conjecture $\mathbf{BK1}$ states that Bi-HS expands more states than Uni-HS if more than half of the states expanded by Uni-HS have costs not exceeding $\frac{C^*}{2}$, where $C^*$ denotes the cost of an optimal solution. Conversely, conjecture $\mathbf{BK2}$ states that if less than half of the states expanded by Uni-HS with a heuristic have costs below $\frac{C^*}{2}$, then Bi-HS with this heuristic does not reduce the number of expanded states.
   
   These conjectures contributed to the development of MM~\citep{mm}, the first optimal Bi-HS algorithm that guarantees the MMP. Instead of prioritizing states $s$ on the \open\ lists only by their $f$-values, the estimated total path costs, MM uses the priority function $pr_\mathcal{F}(s) = \max(f_\mathcal{F}(s), 2g_\mathcal{F}(s))$ in the forward search, where $g_\mathcal{F}(s)$ denotes the cost of the cheapest known path from the start state to $s$. The backward search is defined analogously. At each iteration, MM expands a state with the minimum priority over the forward and backward \open\ lists. It terminates when $U \leq \max(C, fmin_\mathcal{F}, fmin_\mathcal{B}, gmin_\mathcal{F}+gmin_\mathcal{B}+\epsilon)$, where $U$ denotes the cost of the best solution found so far, $pr$ is the minimum priority across both \open\ lists, $C = \min(prmin_\mathcal{F}, prmin_\mathcal{B})$ denotes the minimum priority across both \open\ lists, $\epsilon$ denotes the minimum edge cost in the graph, and $fmin$ and $gmin$ denote the corresponding minimal values on each \open\ list. This termination test can become inefficient as the \open\ lists grow, which slows MM down, especially in runtime, and restricts the scalability of Bi-HS across planning domains.
The theory of must-expand pairs (MEPs) for Bi-HS~\citep{eckerle2017sufficient,jingwei,shahafIjcai} characterizes, under admissible heuristics, the pairs of forward and backward states of which any admissible Bi-HS algorithm must expand at least one to guarantee an optimal solution. However, constructing and maintaining the associated must-expand graph explicitly may incur substantial computational overhead, which can offset the benefit of fewer state expansions.

MEET~\citep{meet,wang2026tighter} addresses these bottlenecks with a tighter termination condition based on inexpensive computations. It can terminate the search without exploring all potentially better solutions, even when naive lower bounds suggest that further search might improve the incumbent solution, while maintaining the MMP and optimality.

Graph-based search algorithms, both unidirectional and bidirectional, face the curse of dimensionality~\citep{bellman} in high-dimensional continuous planning domains, where building and searching a discretization require extensive computational resources and the discretization may miss feasible paths that appear only at finer resolutions. Heuristic search in discretized domains also often need not validate edges, whereas the unstructured workspace of a continuous state space makes edge validation essential.

Sampling-based planners, such as PRM~\citep{PRM} and RRT~\citep{RRTs}, address these challenges by sampling states randomly. They are efficient in high-dimensional continuous state spaces and probabilistically complete, but they do not guarantee solution optimality, whereas their variants PRM* and RRT*~\citep{rrtStar} also converge to an optimal solution as the number of samples approaches infinity, a property called asymptotic optimality (AO). Their key computational bottlenecks, namely the collision checks that validate each edge, nearest-neighbor queries, and sampling of the entire state space, have been addressed over the past decade by lazy edge evaluation~\citep{LazyPRM*}, heuristic search~\citep{bit,lazysp}, and informed sampling~\citep{informedrrt}, individually or in combination.
 
\subsection{Lazy Edge Collision Checks} 

  Search efficiency in SBMP depends not only on how states are sampled but also on how edges are evaluated, because validating every edge becomes a computational burden as the number of samples grows and slows down convergence.
  
  Lazy-PRM* and Lazy-RRG*~\citep{LazyPRM*} defer complete collision detection (C-CD) until a candidate path is found, then remove invalid edges from the current roadmap and prune every vertex or edge that cannot provide a better solution. These planners converge faster and need substantially fewer collision checks, but they do not use heuristics to guide the search. As the number of samples grows, the increasing number of potential connections near obstacles may also cause lazy edge evaluation to generate candidate paths through the same obstacle-adjacent regions repeatedly, which increases the computational burden of search and path validation.
  
  \citet{bialkowski2016efficient} reduce collision checking in SBMP with \emph{safety certificates}, which label a collision-free region around each point that passes an initial collision check, so that later points inside this region need no further checks. However, the approach works mainly per sample, and its efficiency decreases in higher-dimensional state spaces because of the curse of dimensionality, since each certified region covers a smaller fraction of the state space as the dimension grows and thus prevents fewer future collision checks. It also does not account for how informative later states are.
  
  The Lazy Shortest Path (LazySP) framework~\citep{lazysp} uses an {\em edge selector} function that sets the order in which edges are evaluated for collisions until a candidate path is found.
 Algorithms within this framework include Lazy Receding Horizon A*~\citep{lra} and Generalized Lazy Search (GLS)~\citep{gls}, which uses {\em evaluation events} to synchronize edge evaluations with the progress of the search.
These algorithms improve search performance, but they may require considerable search effort, may not reuse previous information, or have no optimality guarantees.

\subsection{Bidirectional Search in SBMP} 

   Because of its theoretical efficiency, bidirectional search has been used extensively in SBMP, together with heuristically biased sampling or the \emph{connect} heuristic, to reduce the search time and improve path quality. RRT-Connect~\citep{rrtconect} quickly finds a feasible path with the \emph{connect} heuristic, which repeatedly tries to extend and connect two trees, one rooted at the start and one at the goal, but it neither prioritizes path quality nor guarantees optimality. Bidirectional WA* Extend~\citep{WA_Extend} uses an {\em extend} operator for bidirectional heuristic SBMP and quickly finds a solution of bounded suboptimality in high-dimensional continuous state spaces, but it has no optimality guarantee. \citet{akgun} propose a bidirectional version of RRT*~\citep{rrtStar} that uses a locally biased sampling heuristic to improve path quality and a node rejection strategy to improve search efficiency. It is efficient and ensures optimality, but it does not use heuristics to guide the search.

\subsection{Bw-SBMP with Heuristic Search}\label{bwsbmp}
Traditional sampling-based planners perform per-sample operations at each iteration, whereas Bw-SBMP planners~\citep{bit,abit,EIT} search batch-wise. They search over batches of samples that form an increasingly dense sequence of implicit RGGs, whose vertices are informed states, selected because they are more likely to contribute to an optimal solution.
 
Batch Informed Trees (BIT*)~\citep{bit} combines heuristic search with anytime sampling-based motion planning. It first finds an initial solution quickly with an admissible heuristic, then uses the current solution to define an informed region, the set of states that may provide a better solution, prunes the states outside this region, and adds new samples inside it. It keeps improving the current solution, reusing previous search information, until it converges to the optimum or the planning time runs out. Advanced BIT* (ABIT*)~\citep{abit} integrates anytime truncated incremental search into the batch-wise framework, finding a first solution quickly with an inadmissible heuristic and then using truncation, similar to that of Truncated LPA*~\citep{TA*}, in subsequent searches. These algorithms improve search efficiency, but their heuristics are fixed \emph{a priori}, so their accuracy cannot be improved during the search.
 
 Batches of informed states also make it possible to update heuristics \emph{on-the-fly}, which many other planning methods cannot do. The states are sampled in free space, so they outline a region in which an optimal path may lie. Asymmetric bidirectional planners, namely Adaptively Informed Trees (AIT*) and Effort Informed Trees (EIT*)~\citep{EIT}, exploit this with a lazy reverse search, guided by an \emph{a priori} heuristic, that computes a more accurate heuristic for their forward search. The main difference between the two is that EIT* uses sparse collision detection in its lazy reverse search. Both improve search performance over their predecessor BIT*, but they still have inefficiencies, which Sec.~\ref{ch} discusses.

 Fully Connected Informed Trees (FCIT*)~\citep{fcit_2024}, the most recent Bw-SBMP planner, introduces fully connected graphs, which remove the need for nearest-neighbor search, and uses SIMD parallelism~\citep{orthey2023sampling,VAMP} to reduce the bottleneck traditionally caused by nearest-neighbor connectivity and edge evaluations. However, FCIT* does not improve heuristic accuracy during the search, does not evaluate edges lazily, and does not exploit bidirectional search. Heuristic search is known to suffer from ties caused by the limited accuracy of heuristics, and the fully connected graph used in its local edge selection may aggravate this problem as the number of samples grows. Because FCIT* relies heavily on the admissible $f$-value for local edge selection, it is also at a higher risk of selecting states near the goal (or start) or far from the expanded state whose edges are invalid, a risk that nearest-neighbor strategies mitigate. These potential inefficiencies may lead to bottlenecks in edge collision checking as the graph becomes denser.

\subsection{Challenges in SBMP with Heuristics}\label{ch}

This subsection describes the challenges that heuristic search faces in SBMP, which motivate the design of \bl\ and \bm. How much heuristics improve search performance depends on their accuracy, and an inaccurate heuristic may drive the search into local minima, where it explores unpromising directions and expands many unnecessary states. In discrete domains, each vertex has fixed neighbors determined by the structure of the domain (e.g., adjacent vertices of a grid). In contrast, informed sampling-based algorithms must check collisions to establish the validity of edges (pairs of states) constructed with a connection strategy such as {\em r-disc or k-nearest}. Hence, even a heuristic that is more informative than an \emph{a priori} heuristic risks reducing search efficiency or the convergence rate if it is inaccurate, because it may misguide the search and thereby require extensive collision checking.

The computational burden of sampling-based motion planning is conventionally attributed to complete collision detection of every edge and to uninformed search, whereas the hidden burden of intensive nearest-neighbor (NN) queries is often overlooked.
\citet{nnexpensive} showed that finding nearest neighbors can be more expensive than collision checking, especially as the graph grows. This expense has three sources. (i)~Distance computations become more complex as the dimension of the state space grows. (ii)~NN queries become more frequent and more expensive as the graph becomes denser. (iii)~The algorithms depend inherently on frequent NN queries to connect states and to expand graphs or trees.

  Traditional Uni-HS typically does not consider edge validity, because the state space is discretized and all edges are assumed to be valid.
 If the search tree becomes obsolete or invalid because the graph changes, the search must either restart from scratch or repair the obsolete tree, focusing on the edges directly affected by the changes.
 LPA*~\citep{koenig2004lifelong} is the best-known approach to this problem, but repairing the search tree with LPA* is often less efficient than restarting the search from scratch~\citep{aine2013truncated,TA*,EIT}. Restarting, although more efficient, repeats unnecessary search in unchanged regions.

 Lazy edge evaluation and biased sampling improve search efficiency, but the bottlenecks caused by the basic costs persist as the number of samples grows, and they become worse when lazy heuristic search is incorporated into Bw-SBMP, because lazy heuristic search omits full edge checks~\citep{EIT}. Once a candidate path is found to be invalid, the current lazy tree becomes invalid as well (Fig.~\ref{luhs}). This invalidity poses two challenges that conventional Uni-HS does not face. (i)~Restarting (as in EIT*) or repairing (as in AIT*) may still operate on an invalid search, so that the new candidate path is again invalid. (ii)~The new candidate path may be suboptimal or may not be found at all, because the invalid search can interrupt the propagation of solution feasibility or optimality.
 
 Besides NN \emph{search}, which traverses a data structure (e.g., a kd-tree or an approximate nearest-neighbor index) to find the nearest neighbors, lazy heuristic search within Bw-SBMP also requires frequent NN \emph{access}, which retrieves neighbors from a cache or another precomputed data structure, and this cost has been largely overlooked. Within a batch, intensive NN access can be a large computational burden, because whenever a candidate path is invalid, the planner must update its internal data structures (e.g., reconnect edges, recompute costs, and rewire) to incorporate the retrieved neighbors. In this paper, \emph{NN queries} comprise both NN search and NN access.


 Adaptive sparse collision detection (S-CD) within the lazy search of EIT* improves search efficiency considerably compared with AIT*, but the computational overhead persists, mainly because an invalid edge makes the lazy search restart A* from scratch, which leads to \emph{repetitive NN queries}. This burden is heaviest in domains with local minima and many invalid edges. The predefined heuristics do not account for obstacles, so an insufficiently accurate heuristic can easily lead the search into local minima or regions dense with invalid edges, which increases the number of NN queries further.

Inadmissible heuristics, which overestimate the \emph{cost-to-go}, can also reduce search efficiency. They often reduce search times, but they may degrade search efficiency in three ways. (i)~Their inaccuracy can lead the search into local minima. (ii)~Using them in the forward search (as in EIT*) can lengthen the reverse search and thus increase the number of NN queries, because the lazy search may begin when the estimated total path cost of the best edge is less than that of the best edge in the forward queue. (iii)~They typically return a suboptimal solution, which enlarges the sampling region of the next batch. The new batch may then contain unnecessary samples, and computational resources may be wasted on regions that are less promising or far from an optimal path.

Finally, Bw-SBMP planners approximate the continuous state space incrementally with batches of $m$ informed samples each, and complex or highly constrained planning problems may require several batches before the RGG contains a feasible path. With the addition of each batch, the planner may have to explore every informed sample that could contribute to a feasible path in the current graph before it establishes that no feasible path exists, which is computationally expensive.


\subsection{{Cost of Propagating Local Inconsistency}}\label{pli}

Propagating local inconsistency is the foundational mechanism with which incremental search recovers invalid search trees after graph changes while reusing previous search results~\citep{koenig2001incremental,Dlite,AD*,aine2013truncated,TA*}. To support it, LPA*- and D* Lite-based algorithms maintain, besides the conventional \emph{cost-to-come} ($g$-value), a one-step lookahead value $\operatorname{rhs}$. For a non-root state $\astate$, $\operatorname{rhs}(\astate)$ is the minimum one-step lookahead \emph{cost-to-come} through its neighboring states, where the \emph{cost-to-come} is measured from the start in a forward search and from the goal in a backward search. A state \astate\ is \emph{locally consistent} if $g(\astate) = \operatorname{rhs}(\astate)$, and \emph{locally inconsistent} otherwise. When an edge-cost change makes a state locally inconsistent, restoring consistency requires updating its cost information and propagating the change to its successors. These successors may in turn become inconsistent, so that the change propagates recursively through the affected part of the graph.

However, such propagation can incur substantial computational overhead even when the underlying change is local. \citet{aine2013truncated,TA*} show that even a small local change may require regenerating a large part of the search tree, particularly when the change occurs close to the root, because cost changes must be propagated to all states whose previously computed \emph{cost-to-come} values are no longer valid. This degrades search efficiency considerably. Their truncated approaches substantially reduce the extent of inconsistency propagation, but its cost remains, because propagation is still the underlying repair mechanism. Computing the $\operatorname{rhs}$-value is inexpensive in discrete state spaces with a bounded number of neighbors per state, but it becomes increasingly expensive as the number of neighboring connections grows, because it requires accessing and processing the incident edges of these neighbors.

This limitation matters in particular in Bw-SBMP, where the RGG grows incrementally as samples are added. As the graph becomes denser, a locally inconsistent state may have more and more neighboring connections, and propagating its inconsistency requires accessing and processing an increasingly large set of affected states and candidate neighbors, which incurs overhead even when the connections are cached or precomputed. More importantly, the edge costs of an explicit graph are typically predefined and readily accessible (e.g., unit or other fixed transition costs in grid-based planning). In sampling-based planning, in contrast, connections between neighboring samples are generally constructed implicitly, and their costs may have to be computed when the edges are accessed. In geometric planning, a connection is typically a direct interpolation between neighboring states, with its cost given by an appropriate state-space metric. A single such connection may be inexpensive to construct, particularly in low dimensions, but the aggregate cost of repeatedly processing a growing number of neighboring connections becomes substantial as the dimension and the size of the RGG increase.

The overhead can be even larger for nonholonomic and kinodynamic systems, where a connection between two states generally cannot be represented by straight-line interpolation. Constructing or evaluating a connection may then require dynamically feasible motion propagation or the solution of a local steering problem, and its cost is that of the resulting trajectory under the planning objective. Processing graph changes, updating the corresponding $\operatorname{rhs}$-values, and each subsequent re-expansion may also require computing edge costs to neighboring states, including connections that are not part of the current search tree. Propagating local inconsistency in an increasingly dense RGG may therefore trigger not only repeated state updates and NN queries but also expensive connection generation or evaluation. Avoiding such propagation altogether is thus an important opportunity to reduce the computational burden of incremental search in SBMP, especially in Bw-SBMP.

\subsection{Potential Advantages of Bi-HS in Bw-SBMP} \label{pbi}

  In Bw-SBMP, lazy incremental Bi-HS has four potential advantages that Uni-HS lacks.

  (i)~An invalid candidate path may consist of an invalid forward path and a valid backward path, or vice versa. When a candidate path is invalid, repairing or restarting may therefore need to proceed only to half the solution depth (Fig.~\ref{lbhs}).

  (ii)~When an RGG contains no viable solution path, Uni-HS with a connection strategy may discover this only in the late stages of the search. Bi-HS can detect early that no viable path exists, which eliminates the exhaustive exploration that Uni-HS typically requires (Fig.~\ref{nfp}).

  (iii)~In discretized planning domains, obstacles (blocked cells) are explicitly marked as untraversable, whereas heuristic search in Bw-SBMP has no prior knowledge of feasibility. Uni-HS must therefore interact with obstacle-influenced regions (OIR) up to the solution depth (cost), whereas continuing or restarting the search with Bi-HS may need to interact with OIR only up to half the solution depth (cost).

  (iv)~As the RGG becomes denser, the connection radius shrinks, and local rewiring decisions, dominated by this shrinking radius, may replace previously optimal edges with suboptimal ones in Uni-HS. In Bi-HS, such an edge may be rewired in the forward direction but preserved in the backward direction, which can lead to a better solution or to finding a solution more quickly.

\section{Algorithm Notation}\label{sec:notation}
This section introduces the notation used by both algorithms. Our bidirectional search algorithm maintains two search trees, a forward tree rooted at \si\ and a backward tree rooted at \sg.
For brevity, we give the notation for the forward direction~$\mathcal{F}$, and the backward direction~$\mathcal{B}$ is analogous.

We denote the forward search tree by $\ftr:=(V_\mathcal{F},E_\mathcal{F})$.
In our implementation, $V_\mathcal{F} \subseteq X_{\text{free}}$.
For an edge $(\astate, \astate') \in E_\mathcal{F}$, we call $\astate$ the \emph{parent} of $\astate'$, and we denote the parent of a state in~$\ftr$ by~$\pr_\mathcal{F}$.

As is common in heuristic search, we use heuristics to estimate the cost of paths. In this paper, the given heuristics are the Euclidean norm, and, as described below, the algorithms update them as the search progresses.
The functions \ghat(\astate), \hhat(\astate), and \fhat(\astate) are admissible estimates of the costs from \si\ to \astate, from \astate\ to \sg, and from \si\ to \sg\ through \astate\ in the forward search on the graph, respectively, where $\fhat(\astate):=\ghat(\astate)+\hhat(\astate)$.
Similarly, \gval(\astate), \hval(\astate), and \fval(\astate) denote the corresponding true costs in the forward search.





$Q_\mathcal{F}$ denotes the priority queue of states of $\mathcal{F}$ that have been generated but not yet expanded, ordered by their $\fhat$-value. We denote by~\fminf\ the minimal $f$-value among all states in $Q_\mathcal{F}$, and we set $\fmin := \min \left(\fminf,\fminb \right)$.

We denote the admissible estimate and the true cost of an edge by $\widehat{c}(\pr,\astate)$ and $c(\pr,\astate)$, respectively.
We denote by $C_\text{curr}$ the cost of the current candidate path, which may be in collision, and by $C_{\text{best}}$ the cost of the incumbent solution.


 

Finally, for sets $A$ and $B$, we write $A \xleftarrow{+} B $ and $A \xleftarrow{-} B $ for the compound operations $A \xleftarrow{} A \cup B  $ and $A \xleftarrow{} A\setminus B$, respectively.

\section{Algorithm Description}\label{sec:framework}

This section describes the main procedure of \bl\ and \bm\ and the procedures they share, and Secs.~\ref{sec:blit} and~\ref{sec:brit} describe the procedures specific to each of them. Both algorithms address the challenges outlined in Secs.~\ref{ch} and~\ref{pli}, and both exploit the fact that batches of informed states, sampled in free space, make it possible to update heuristics \emph{on-the-fly} (Sec.~\ref{bwsbmp}).
    They differ fundamentally in how they adapt to invalid search effort, namely \bl\ restarts its search from scratch, whereas \bm\ repairs invalid trees with a lazy strategy.
Roughly speaking, \bl\ and \alg~iterate two steps, namely
\textbf{(S1)}~sampling a batch of configurations that, together with the previous samples, if any, implicitly define an RGG,
and
\textbf{(S2)}~performing an incremental lazy bidirectional heuristic search over this RGG.

These steps enable five algorithmic components that are key to the efficiency and correctness of \bl\ and \bm, namely
\textbf{(O1)}~updating the heuristic function \emph{on-the-fly} to better guide later search iterations,
\textbf{(O2)}~performing lazy edge evaluation and collision detection,
\textbf{(O3)}~sampling only configurations that can improve the quality of the incumbent solution,
\textbf{(O4)}~omitting collision checks once the first intersecting state appears,
and
\textbf{(O5)}~repairing invalid search trees with a lazy strategy.
Lazy edge evaluation \textbf{(O2)} has been used in previous search algorithms, but we instantiate lazy edge evaluation and collision detection in a new way that exploits the structure of the search. Informed sampling \textbf{(O3)} is a well-known optimization~\citep{GammellBS18,HRS,YiTGSS18} used in many sampling-based planners before our work (e.g.,~\citealp{abit,EIT}). The adaptive strategy of \textbf{(O2)}, as well as \textbf{(O4)} and \textbf{(O5)}, are tailored to \bm.

\subsection{Main Procedure (Alg.~\ref{alg1})}

\setlength{\floatsep}{0pt}
     \begin{algorithm}[t]
   \scriptsize
   $V_\mathcal{F} \leftarrow {\{{\si}\}}$;  
   $V_\mathcal{B} \leftarrow {\{{\sg}\}}$;
      $C \leftarrow \infty$;
   $C_{\text{best}} \leftarrow {\infty}$
   \\
   
   $E_\mathcal{F} \leftarrow \emptyset$;
   $E_\mathcal{B} \leftarrow \emptyset$;
   $Q_\mathcal{F} \leftarrow \emptyset$;
   $Q_\mathcal{B} \leftarrow \emptyset$;
   $X_{\rm samples} \leftarrow \emptyset$;

\Repeat{Stopped}{
  
  \If{$Q_\mathcal{F} = \emptyset~\text{or}~Q_\mathcal{B} =\emptyset$}{ 
      $X_{\rm samples} \xleftarrow{+}{{\texttt{InformedSample}}(m,{C_{\text{best}}})}$; \hfill \tcp{\textbf{\textcolor{blue}{O3}}}
   $Q_\mathcal{F} \leftarrow \{ \si \}$;
   $Q_\mathcal{B} \leftarrow \{ \sg \}$;\\
  }
  Select $\astate \in Q_\mathcal{F} \cup Q_\mathcal{B}$ with $\fmin $;\\ 
  \eIf{${\texttt{Terminate}(\astate)} {= \textsc{False}}$ 
  }{
        \eIf{$\astate \in Q_\mathcal{F}$}{
           $\astate \xleftarrow{-}{Q_\mathcal{F}}$;~\text{and}~
           ${\texttt{Expand}_\mathcal{F}}(\astate)$;
        }{//Analogous operation in backward search;}
        
  }
  {   
    $\astate_\mathcal{I} \leftarrow$ state $\astate'$ s.t. 
        $\left(\astate' \in \ftr \cap \btr \right)$ and 
        $\left(\widehat{g}_{\mathcal{F}} + \widehat{g}_{\mathcal{B}} = C\right) $
        \\
    res $\leftarrow$\texttt{IsPathValid}$(\astate_\mathcal{I})$; \hfill  \tcp{\textbf{\textcolor{blue}{O2}}}
     \eIf{${\text{res} = \textsc{PathValid}}$}{ 
     $Q_\mathcal{F} \leftarrow {\emptyset}$;
     $Q_\mathcal{B} \leftarrow{\emptyset}$;
     {$C_{\text{best}} \leftarrow C$}; and
     ${\texttt{Prune()}}$;\hfill \tcp{\textbf{\textcolor{blue}{O3}}}
     }
     { \tcp{\textcolor{red}{Operations for \bl}}
        \If{${\text{res} = \textsc{ForwardPathInvalid}}$}{
            $Q_\mathcal{F} \leftarrow {\emptyset}$;
            {$C\leftarrow C_{\text{best}}$}; and
            $Q_\mathcal{F} \leftarrow \{ \si \}$;
        }
        // Analogous operation in backward path.
     }
  }
}





\caption{{\footnotesize Bidirectional Lazy (Repaired) Informed Trees}}
\label{alg1}
\end{algorithm}
\setlength{\floatsep}{0pt}

We now sketch the main procedure of \bl\ and \alg\ (Alg.~\ref{alg1}). It maintains a forward tree and a backward tree over a set of samples in the configuration space.
After initialization (Lines~1-2), the algorithm repeats the following steps.
It first tests whether there are samples that have not been expanded and, if there are none, adds samples to the priority queues
$Q_{\mathcal{F}},Q_{\mathcal{B}}$ of the forward and backward searches (Lines~4-6).
It then chooses the next state~$x$ for expansion from $Q_{\mathcal{F}}$ and $Q_{\mathcal{B}}$ as the state with minimum priority, determined by \fmin\ (Line 7).

Given this state $\astate$, the algorithm tests whether the search should terminate because a candidate path has been found (Line~8 and Lines~28-37). If not, it expands the state (Lines~9-12 and Alg.~\ref{alg2}, described below).

Once a candidate path is found, \bl\ and \bm\ validate it (Alg.~\ref{alg1}, Line 15).
If the path is valid (i.e., collision free), they prune states (Line~17 and Lines~23-27) and restart the search to improve $C_{\text{best}}$, the cost of the incumbent solution (Lines~5-6).

\begin{figure*}[!ht]
\centering
\subfloat[\centering BIT* ($C = 2.9$)]{
  \scalebox{0.8}{
    \includegraphics[width=0.363\linewidth]{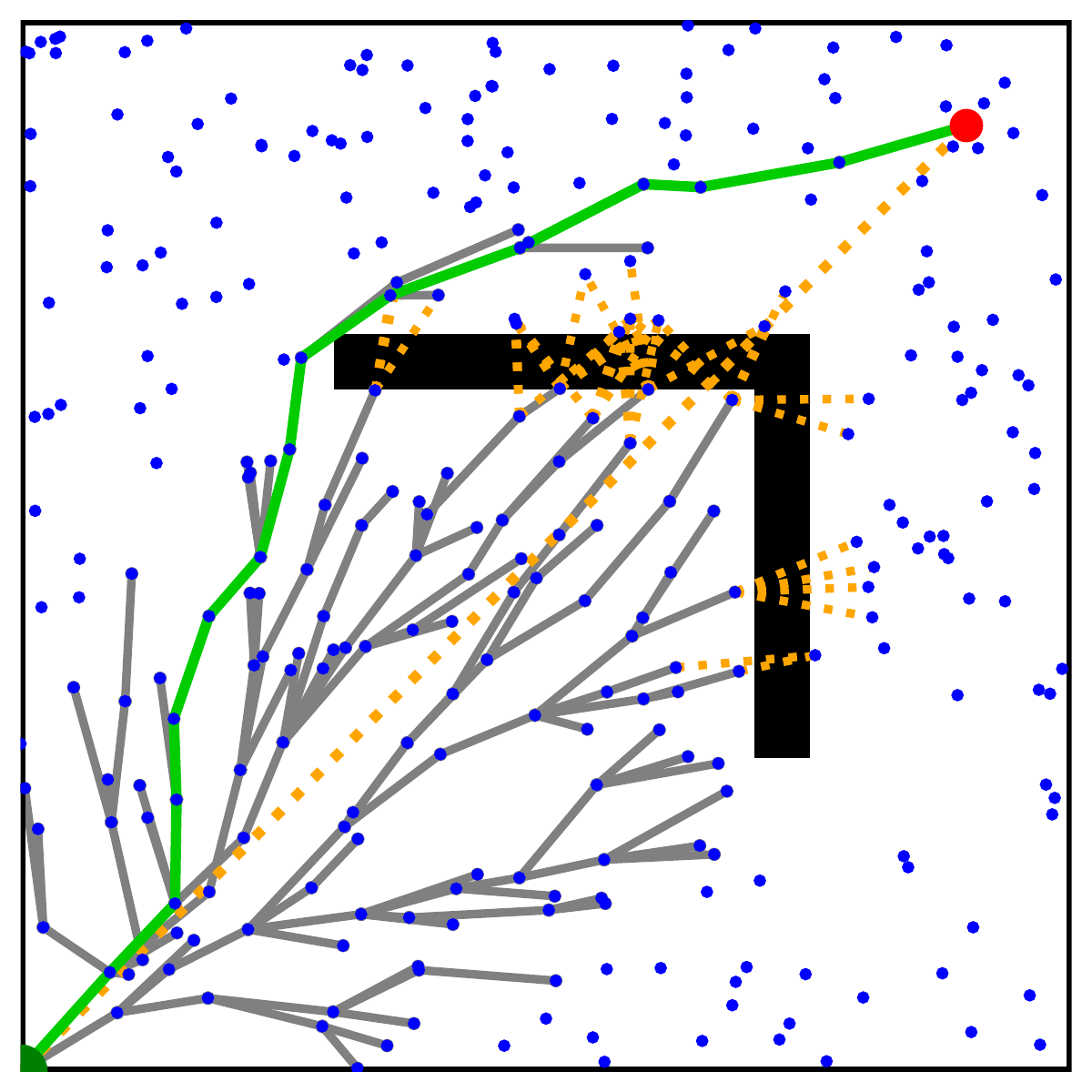}
  }
}
\subfloat[\centering ABIT* ($C = 3.2$)]{
  \scalebox{0.8}{
      \includegraphics[width=0.363\linewidth]{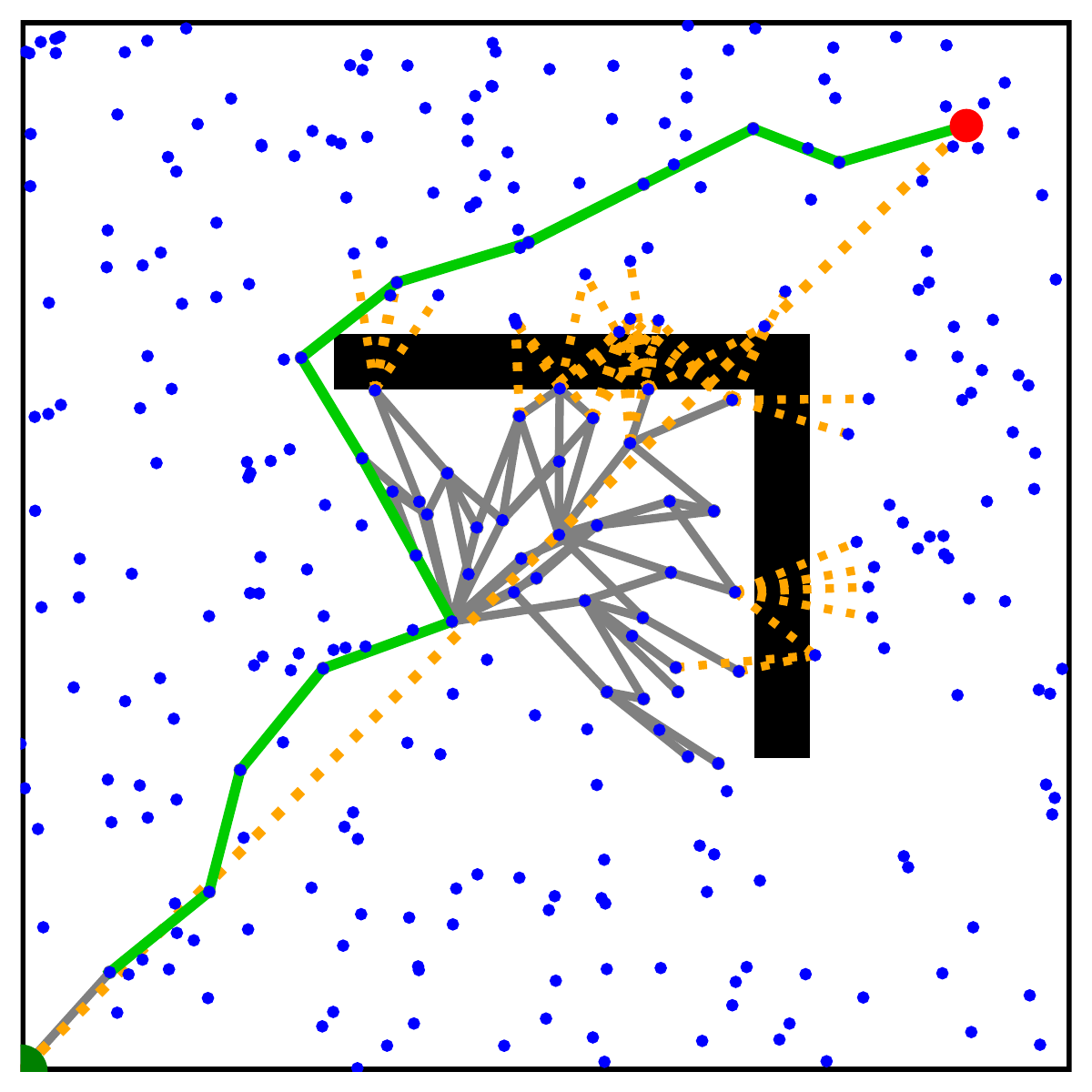}
  }

}
\subfloat[\centering AIT* ($C = 2.9$)]{

  \scalebox{0.8}{
    \includegraphics[width=0.363\linewidth]{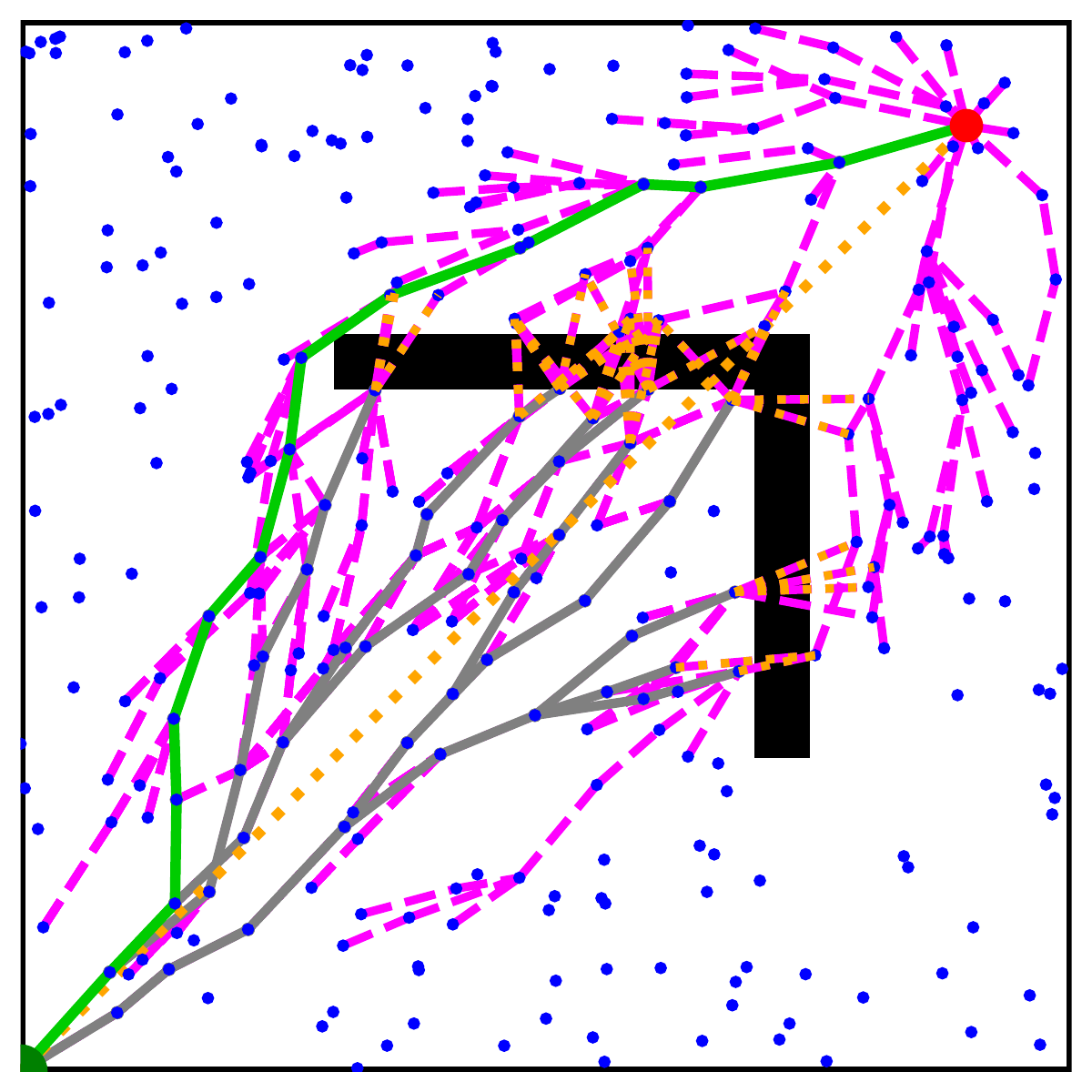}
  }

}

\subfloat[\centering EIT* ($C = 3.5$)]{
  \scalebox{0.8}{
     \includegraphics[width=0.363\linewidth]{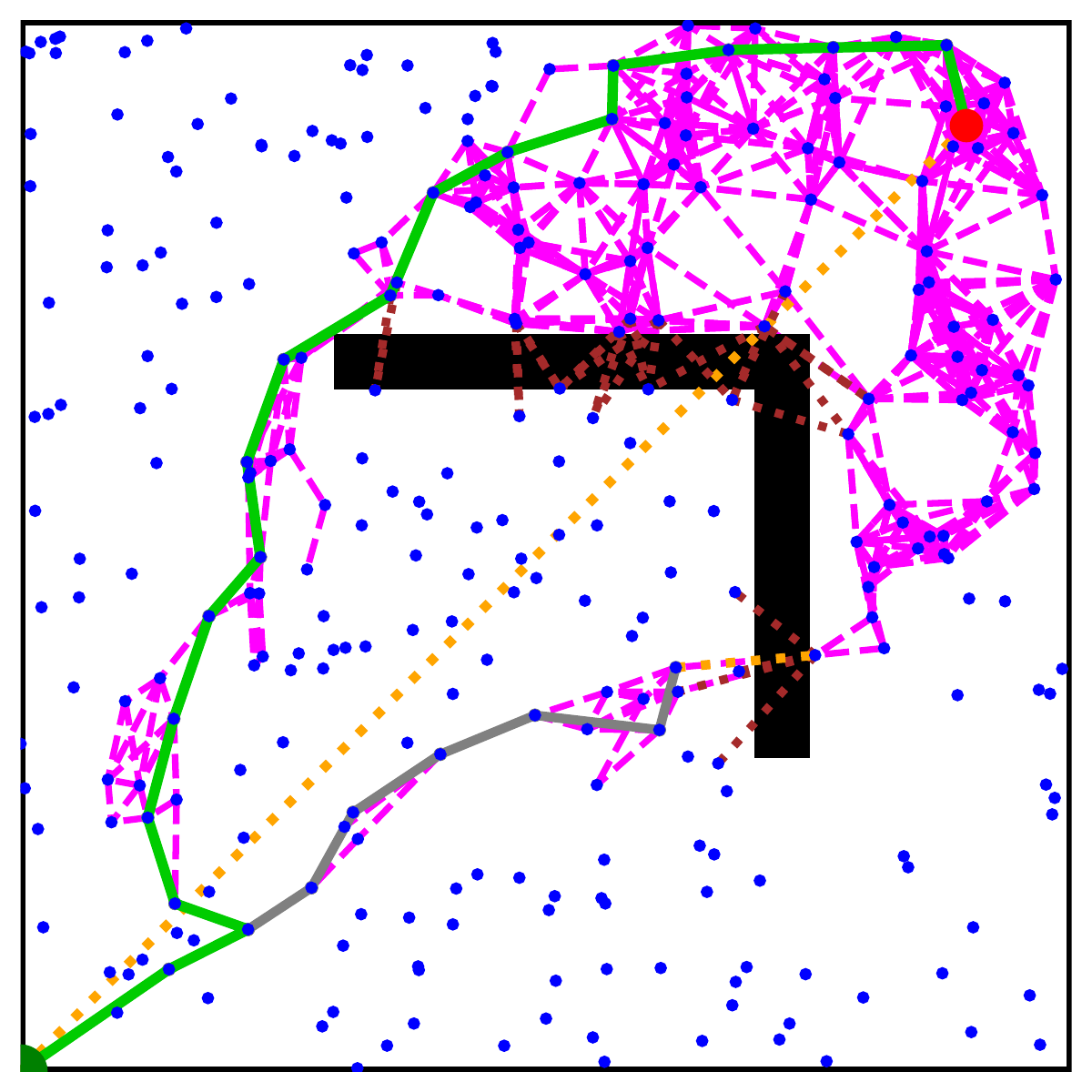}
  }
}
\subfloat[\centering \bl\ ($C = 2.9$)]{
  \scalebox{0.81}{
      \includegraphics[width=0.363\linewidth]{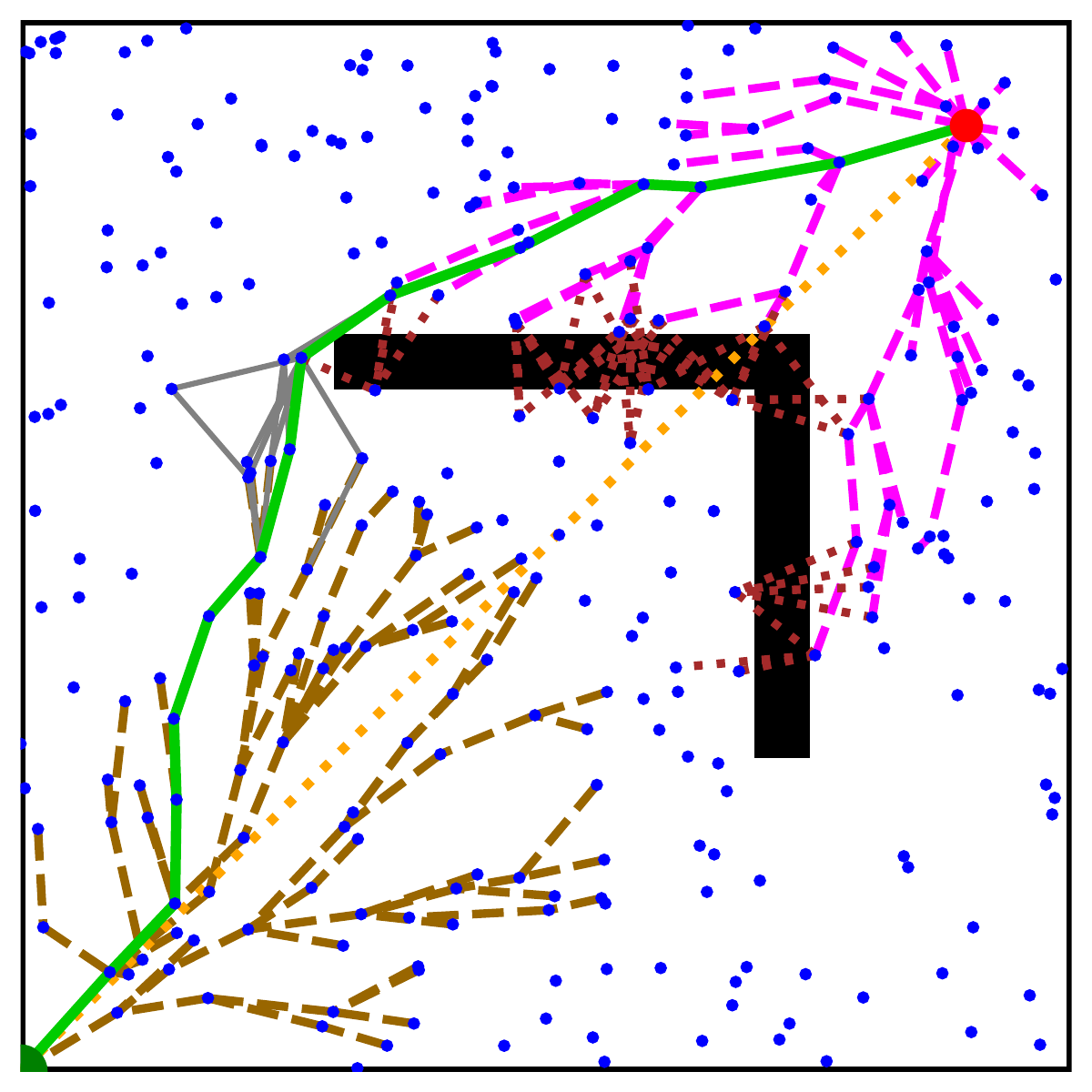}
  }
}
\subfloat[\centering \bm\ ($C = 2.9$)]{
  \scalebox{0.8}{
      \includegraphics[width=0.362\linewidth]{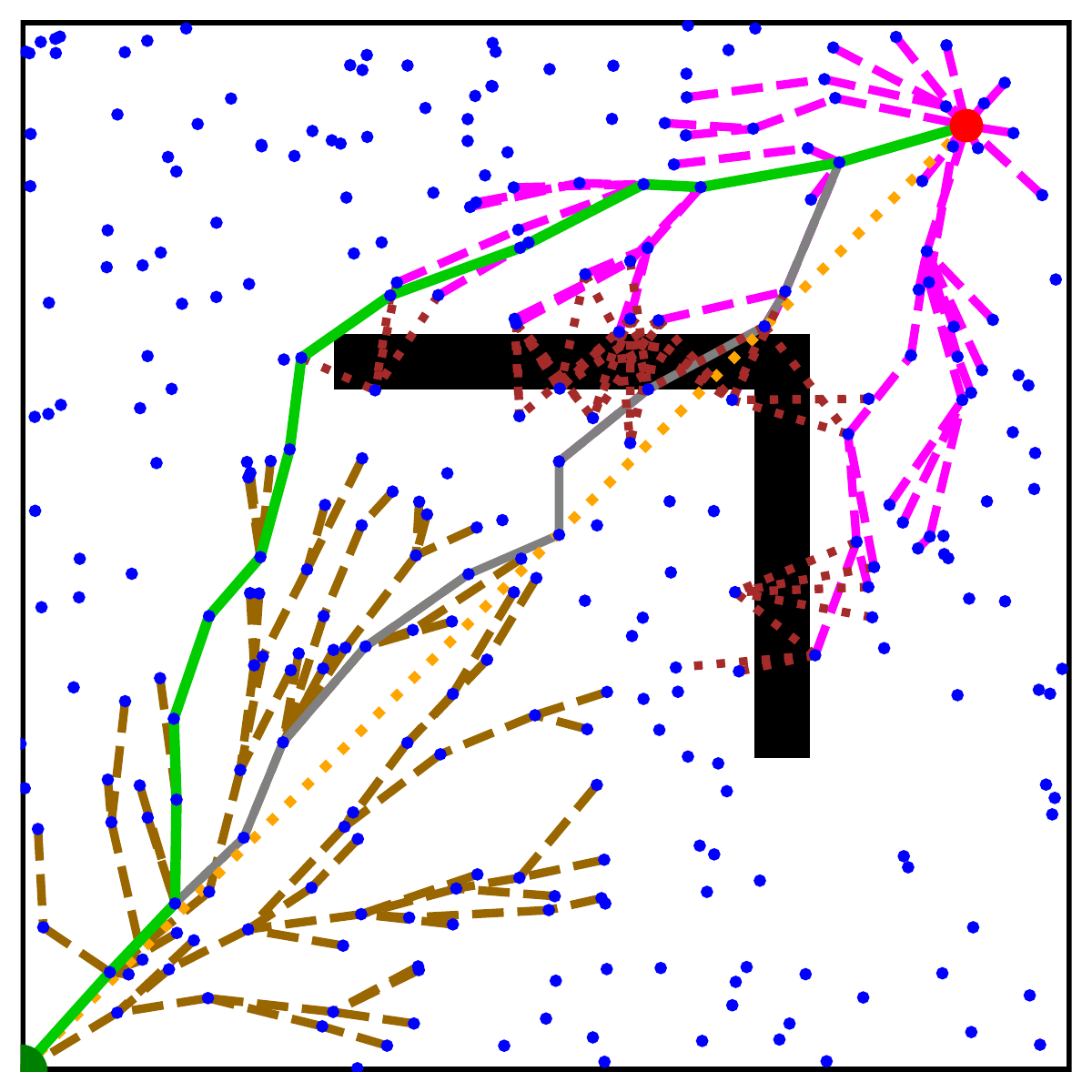}
  } 
}
\captionsetup{justification=justified, singlelinecheck=false}
\caption{Initial solutions found by BIT*, ABIT*, AIT*, EIT*, \bl, and \bm\ in a simulated $\mathbb{R}^2$ domain, with their search trees. Each planner, taken from OMPL, runs until it finds its initial solution, with 300 random states per batch (\textcolor{blue}{$\bullet$}). \alg\ finds its initial solution faster ($t=0.82\,\mathrm{ms}$) than BIT* $(t=2.2\,\mathrm{ms})$, ABIT* $(t=1.2\,\mathrm{ms})$, AIT* $(t=25.9\,\mathrm{ms})$, EIT* $(t=5.3\,\mathrm{ms})$, and \bl\ $(t = 0.87\,\mathrm{ms})$.
 The marks (\textcolor{green}{$\thickrelbar$}), (\textcolor{gray}{$\thickrelbar$}), (\textcolor{orange}{$\smallsquare~\smallsquare~\smallsquare$}), and (\textcolor{mybrow}{$\dreldbar$}) indicate a found path, a valid edge, an invalid edge detected by full collision checks, and an invalid edge detected by sparse collision detection, respectively, for all planners, and (\textcolor{red!40!green}{$\dreldbar$}) and (\textcolor{magenta}{$\dreldbar$}) show the forward and backward lazy search trees, respectively.  }
\label{fig:illustrations}
\end{figure*}

If the path is invalid in the forward search direction, \bl\ restarts the search from \si\ to find a new candidate path (Lines 19-21), and it behaves analogously in the backward direction. \bm\ instead repairs the invalid lazy search trees by resetting the $g$-values of all states of the invalid forward search tree.
 Fig.~\ref{fig:illustrations} shows how \bl, \bm, and other planners find an initial solution.

\subsection{Additional Common Procedures}
\setlength{\floatsep}{0cm}
\begin{algorithm}[!ht]
  \scriptsize
   $X_{\rm samples} \xleftarrow{-}\{ \mathbf{x} \in X_{\rm samples} ~\vert~ \widehat{f}(\mathbf{x}) > \cbest\}$;\hfill \\
   $V_\mathcal{F} \xleftarrow{-} \{ \mathbf{x} \in V_\mathcal{F} ~\vert~  \widehat{f}_\mathcal{F}(\mathbf{x}) > \cbest \}$;\\
     {{$E_\mathcal{F} \xleftarrow{-} \{ (\astate,
      \astate') \in E_\mathcal{F} ~\vert~ \fhat(\astate') > \cbest \}$;}}\\
   //Analogous operation in backward tree.\caption{{\small~$\texttt{prune}$()}}
    \label{prune}
\end{algorithm}
\setlength{\floatsep}{0cm}

\texttt{Prune} (Alg.~\ref{prune}, Lines~{1-4}) discards all samples and tree vertices that cannot be part of a better future solution.
\setlength{\floatsep}{0pt}
\begin{algorithm}[!ht]
  \scriptsize
       \If{$\fmin \geq C$}{return \textsc{True}; \hfill \tcp{\textbf{T1}}}
       \tcp{\textbf{\textcolor{red}{Operations only for \bl\ between Lines 3-9.}}}
           \eIf{$\astate \in Q_\mathcal{F}$}{
      $\text{Nbr}_\mathcal{B} \leftarrow \text{Neighbors}(\astate) \cap \mathcal{T}_\mathcal{B}$;\\
   {$\fsuccf :=\arg\min_{\astate' \in \text{Nbr}_\mathcal{B} }  \{\ghat(\astate') + \ghatb(\astate') \}$};\\

    \If{$\left(\astate \in  \ftr \cap \btr \right)$ 
        \&
        $\left(\widehat{g}_{\mathcal{F}}(\astate) + \widehat{g}_{\mathcal{B}}(\astate) = C\right) $ \&
        $\left(C < \fsuccf \right)$}{
        return \textsc{True}; \hfill \tcp{\textbf{T2}} 
   }
   }
   {
     //Analogous operation in backward tree;
   }
    return \textsc{False};
    \caption{$\texttt{Terminate}(\astate)$}
    \label{tcs}
\end{algorithm}
\setlength{\floatsep}{0cm}

\texttt{Terminate} (Alg.~\ref{tcs}, Lines~{1-13}) uses two conditions to test whether the search iteration should terminate.
The first, \textbf{T1}, tests whether the lowest $f$-value is larger than the cost of the solution.
The second, \textbf{T2}, tests whether the cost of the best candidate path, provided by an expanded state \astate, is less than the minimum cost of a path through one of the neighbors of \astate\ that lie on both trees. If \textbf{T1} and \textbf{T2} hold, \bl\ starts to validate the path, whereas \bm\ starts to validate the path if \textbf{T1} holds.
\setlength{\floatsep}{0pt}
\begin{algorithm}[!ht]
  \scriptsize
        ${\near} \xleftarrow{+} {\texttt{getNN}}(\astate, V_{\mathcal{F}} \cup X_{\text{samples}})$;\\
        {${\near} \xleftarrow{+}\{\astate.\mathbf{p}_\mathcal{B}\} $};\\
        ${\near} \xleftarrow{+} {\astate.\text{children}}_\mathcal{F}$;\\
     return $\near$; \caption{{\small~$\texttt{Neighbors}_\mathcal{F}$(\astate)}}
    \label{nbr}
\end{algorithm}
\setlength{\floatsep}{0cm}

\texttt{Neighbors} (Alg.~\ref{nbr}) computes all nearest neighbors of a new state. The threshold that ensures asymptotic optimality follows standard practice, namely the $k$ nearest neighbors for $k= O(\log n)$, where $n$ is the total number of samples, or alternatively all neighbors within radius $r$ for $r = O\left( (\log n / n)^{1/d}\right)$, where  $d$ is the dimension of the C-space. \citet{rrtStar,bit} give additional details.

\section{Bidirectional Lazy Informed Trees}\label{sec:blit}
This section describes the expansion procedure of \bl.
\subsection{\bl-Algorithmic Details}
\subsubsection{Expansion Procedure (Alg.~\ref{alg2-blit*})}
\begin{figure*}[t]
\begin{minipage}[t]{0.49\textwidth}\onecolalg
\begin{algorithm}[H]
 \scriptsize
   $V_\mathcal{F} \xleftarrow{+} { \{ \astate\}}$;
   ${X_{\rm samples} \xleftarrow{-}  \{\astate \}}$; 
   ${\gval(\astate) \leftarrow \ghat(\astate)}$;\\
   \ForEach{$\astate' \in {\texttt{Neighbors}_\mathcal{F}}(\mathbf{x}) $}{
        \If{$\astate'.\mathbf{p}_\mathcal{F} = \emptyset$}{
          $\ghat(\astate') \leftarrow \infty$;
         }
        {$g'_{\mathcal{F}} \leftarrow  \gval(\mathbf{x}) + \widehat{c}(\mathbf{x},\mathbf{x'})$};\\
      

        \If{%
            $\left( g'_{\mathcal{F}} + \widehat{h}_\mathcal{F}(\astate') > \cbest\right)$~or
            $\left( g'_{\mathcal{F}} > \frac{\cbest}{2}~\&~ \astate' \notin \mathcal{T}_\mathcal{B}   \right)$~or
            $\left((\astate,\astate') \notin E_\mathcal{F}~\&~g'_{\mathcal{F}} \geq \ghat(\mathbf{x'}) \right)$}
                {$\textbf{continue}$;}

           res1 $\leftarrow$\texttt{IsEdgeValid}$(\astate,\astate')$; \hfill  \tcp{\textbf{O2}}
           \If{res1 = \textsc{EdgeValid}}{

           \If{{$(\astate,\astate') \in E_\mathcal{F}$}}{
                    $Q_\mathcal{F} \xleftarrow{+} \{\mathbf{x'}\}$;\\
          $\textbf{continue}$;
        }

           $E_\mathcal{F} \xleftarrow{-} (\prf_\mathcal{F},\astate')$;~ $\prf_\mathcal{F}.\text{children}_\mathcal{F} \xleftarrow{-} \astate'$;\\ 
           
           $\ghat(\mathbf{x'}) \leftarrow g'_{\mathcal{F}}$;~
           $\prf_\mathcal{F} \leftarrow \mathbf{x}$;~
           $\astate.\text{children}_\mathcal{F} \xleftarrow{+} \astate'$;\\
           
           \If{$\ghat(\mathbf{x'}) > \widehat{h}_\mathcal{F}(\mathbf{x'})~\&~{\mathbf{x'} \notin \mathcal{T}_\mathcal{B}}$}{
                          $\widehat{h}_\mathcal{F}(\mathbf{x'}) \leftarrow \ghat(\mathbf{x'})$;\hfill \tcp{\textbf{O1}}
                 }
          \If{$\mathbf{x'} \in {\mathcal{T}_\mathcal{B}}$}{
          


          res2$\leftarrow \texttt{IsEdgeValid}(\astate',\mathbf{x'}.\mathbf{p}_\mathcal{B})$;\hfill \tcp{\textbf{O2}}

            \eIf{%
                $\left(\text{res2} = \textsc{EdgeValid}\right)$~\&
                $\left( \ghat(\mathbf{x'})+\ghatb(\mathbf{x'}) < \currCost \right)$                
                }{
                    $\widehat{h}_\mathcal{F}(\mathbf{x'})\leftarrow \min(\max(\widehat{h}_\mathcal{F}(\mathbf{x'}), \widehat{g}_\mathcal{F}(\mathbf{x'})),\ghatb(\mathbf{x'}))$;\\
             $\currCost\leftarrow \ghat(\mathbf{x'})+\ghatb(\mathbf{x'})$;
            }{
              $\textbf{continue}$;
            }
        }
          \If{$\ghat(\mathbf{x'}) + \widehat{h}_\mathcal{F}(\mathbf{x'}) < \cbest$}{
  $Q_\mathcal{F} \xleftarrow{+} \{\mathbf{x'}\}$;~
            {$E_\mathcal{F} \xleftarrow{+} (\astate,\astate')$; } 
          }
     }
    }

\caption{{\small \bl:~$\texttt{Expand}_\mathcal{F}(\astate)$}}
\label{alg2-blit*}
\end{algorithm}
\end{minipage}\hfill
\begin{minipage}[t]{0.49\textwidth}\onecolalg
\begin{algorithm}[H]
  \scriptsize
   $V_\mathcal{F} \xleftarrow{+} { \{ \astate\}}$;
   ${X_{\rm samples} \xleftarrow{-}  \{\astate \}}$; 
   ${\gval(\astate) \leftarrow \ghat(\astate)}$;\\
   \ForEach{$\astate' \in {\texttt{Neighbors}_\mathcal{F}}(\mathbf{x}) $}{
        \If{$\astate'.\mathbf{p}_\mathcal{F} = \emptyset$}{
          $\ghat(\astate') \leftarrow \infty$;
         }
        {$g'_{\mathcal{F}} \leftarrow  \gval(\mathbf{x}) + \widehat{c}(\mathbf{x},\mathbf{x'})$};\\
      

        \If{%
            $\left( g'_{\mathcal{F}} + \widehat{h}_\mathcal{F}(\astate') > \cbest\right)$~or
            $\left( g'_{\mathcal{F}} > \frac{\cbest}{2}~\&~ \astate' \notin \mathcal{T}_\mathcal{B}   \right)$~or
            $\left((\astate,\astate') \notin E_\mathcal{F}~\&~g'_{\mathcal{F}} \geq \ghat(\mathbf{x'}) \right)$}
                {$\textbf{continue}$;}

           res1 $\leftarrow$\texttt{IsEdgeValid}$(\astate,\astate')$; \hfill  \tcp{\textbf{\textcolor{blue}{O2}}}
           \If{res1 = \textsc{EdgeInValid}}{
              \If{{$(\astate,\astate') \in E_\mathcal{F}$}}{
                   $E_\mathcal{F} \xleftarrow{-} (\astate,\astate')$; \\
                   \If{$\astate'.\text{children}_\mathcal{F} \neq \emptyset$}{
                        $\texttt{Repair}_\mathcal{F}(\astate')$;\hfill \tcp{\textbf{\textcolor{blue}{O5}}}
                   }
              }
              $\textbf{continue}$;
           }
           
            \If{{$(\astate,\astate') \in E_\mathcal{F}$}}{
                    $Q_\mathcal{F} \xleftarrow{+} \{\mathbf{x'}\}$;\\
                    $\textbf{continue}$;
            }
           $E_\mathcal{F} \xleftarrow{-} (\prf_\mathcal{F},\astate')$;~ $\prf_\mathcal{F}.\text{children}_\mathcal{F} \xleftarrow{-} \astate'$;\\ 
           
           $\ghat(\mathbf{x'}) \leftarrow g'_{\mathcal{F}}$;~
           $\prf_\mathcal{F} \leftarrow \mathbf{x}$;~
           $\astate.\text{children}_\mathcal{F} \xleftarrow{+} \astate'$;\\
           
           \If{$\ghat(\mathbf{x'}) > \widehat{h}_\mathcal{F}(\mathbf{x'})~\&~{\mathbf{x'} \notin \mathcal{T}_\mathcal{B}}$}{
                          $\widehat{h}_\mathcal{F}(\mathbf{x'}) \leftarrow \ghat(\mathbf{x'})$; \hfill \tcp{\textbf{\textcolor{blue}{O1}}}
                 }
          \If{$\left(\mathbf{x'} \in {\mathcal{T}_\mathcal{B}}\right)~\&~\left( \ghat(\mathbf{x'})+\ghatb(\mathbf{x'}) < \currCost \right)$}{
                              $\widehat{h}_\mathcal{F}(\mathbf{x'})\leftarrow \min(\max(\widehat{h}_\mathcal{F}(\mathbf{x'}), \widehat{g}_\mathcal{F}(\mathbf{x'}) ),\ghatb(\mathbf{x'}))$; \hfill \tcp{\textbf{\textcolor{blue}{O1}}}
             $\currCost\leftarrow \ghat(\mathbf{x'})+\ghatb(\mathbf{x'})$;\\
             \If{\textsc{firstIntersect}}{
                \textbf{break};\hfill \tcp{\textcolor{blue}{\textbf{O4}}}
             }
        }
          \If{$\ghat(\mathbf{x'}) + \widehat{h}_\mathcal{F}(\mathbf{x'}) < \cbest$}{
  $Q_\mathcal{F} \xleftarrow{+} \{\mathbf{x'}\}$;~
            {$E_\mathcal{F} \xleftarrow{+} (\astate,\astate')$; } 
          }
    }

\caption{{\small \bm:~$\texttt{Expand}_\mathcal{F}(\astate)$}}
\label{alg2}
\end{algorithm}
\end{minipage}
\end{figure*}

We describe the expansion procedure for the forward search, and the backward search is analogous.

The procedure first removes the state $\astate$ to be expanded from the set of samples~$X_{\rm samples}$ and adds it to $V_\mathcal{F}$, the set of vertices of the forward tree $\mathcal{T}_\mathcal{F}$ (Line 1).
It then iterates over all neighbors of $\astate$, computed by \texttt{Neighbors} (Alg.~\ref{nbr}).
For each neighbor $\astate'$ of \astate\ that is not yet connected to $\mathcal{T}_\mathcal{F}$, \bl\ sets its $g$-value to infinity (Lines 3-4).
\bl\ then tests whether $\mathbf{x'}$ may offer a better solution and whether $\astate$ can be a parent of $\mathbf{x'}$ (Line~6).

If so, edge evaluation is worthwhile, and \bl\ tests whether ($\astate ,\mathbf{x'}$) is potentially valid (Line 8).
If the edge is potentially valid and already in $\mathcal{T}_\mathcal{F}$, $\mathbf{x'}$ is inserted into~$Q_\mathcal{F}$ (Lines 10-11).
Otherwise, \bl\ rewires $\mathcal{T}_\mathcal{F}$ by removing the edge~($\astate'.\mathbf{p}_\mathcal{F},\astate'$) from $\mathcal{T}_\mathcal{F}$ (Line 13).
\bl\ then updates the forward tree~$\mathcal{T}_{\mathcal{F}}$ and~$\ghat(\mathbf{x'})$, the cost of reaching $\astate'$ in~$\mathcal{T}_{\mathcal{F}}$ (Line 14).
If possible, it then improves the heuristic estimate with optimization $\textbf{O2}$ (Lines~15-16, Sec.~\ref{subsec:optimizations}).

If $\astate' \in Q_\mathcal{B} \cup V_\mathcal{B}$, that is, if $\astate'$ is already in $\mathcal{T}_\mathcal{B}$, and it provides a better solution, \bl\ checks the validity of the edge between $\mathbf{x'}$ and its backward parent (Lines 17-19).
If the edge is valid, \bl\ updates the $h$-value and the best solution found so far (Lines 20-21).
Otherwise, \bl\ discards $\mathbf{x'}$ (Line 22).
Finally, if~$\mathbf{x'}$ may provide a better solution, \bl\ inserts~$\mathbf{x'}$ into~$Q_\mathcal{F}$ and adds the edge (\astate, $\astate'$) to $\mathcal{T}_\mathcal{F}$ (Lines 24-25).

\section{Bidirectional Repaired Informed Trees}\label{sec:brit}
This section describes the expansion, path-validation, and tree-repair procedures of \bm. As for \bl, we describe each procedure for the forward search, and the backward search is analogous.

\subsection{\alg-Algorithmic Details}



\subsubsection{Expansion Procedure (Alg.~\ref{alg2})}

\setlength{\floatsep}{0pt}
The expansion procedure of \alg\ (Alg.~\ref{alg2}) is the same as that of \bl\ (Alg.~\ref{alg2-blit*}) up to the test with \textbf{O2} of whether ($\astate ,\mathbf{x'}$) is potentially valid (Lines 1-8). Its Lines 15-21 and 27-28 do what Lines 10-16 and 24-25 of Alg.~\ref{alg2-blit*} do, and it differs in three places.
First, if the edge is invalid and already in $\mathcal{T}_\mathcal{F}$, \alg\ removes it from $\mathcal{T}_\mathcal{F}$ and repairs the invalid tree with \textbf{O5} (Lines 9-13).
Second, if $\astate' \in Q_\mathcal{B} \cup V_\mathcal{B}$, that is, if $\astate'$ is already in $\mathcal{T}_\mathcal{B}$, and it provides a better solution, \alg\ updates the $\widehat{h}$-value with \textbf{O1} and updates the best solution found so far (Lines 22-24). Unlike \bl, it does not first validate the edge to the backward parent of $\astate'$.
Third, if $\astate'$ is the first intersecting state, \alg\ stops the search and starts to validate the candidate path (Lines 25-26 and Alg.~\ref{alg1}, Line 15).

\subsubsection{Path Validation Procedure (Alg.~\ref{alg3})}
 Let \rpT\ be a priority queue that stores the states of the invalid forward search tree, ordered by their $\fhat$-values. This queue is used in this procedure and in the next.

 \alg\ checks the validity of the edges ($\prf_\mathcal{F}$, $\astate'$) of the candidate path one by one, from $\astate_\mathcal{I}$ to \si. If such an edge is invalid, \alg\ checks the potential validity of the edges between $\prf_\mathcal{F}$ and its neighbors $\Tilde{\astate}$. If an edge ($\Tilde{\astate}$, $\prf_\mathcal{F}$) is invalid, \alg\ checks whether the edge ($\Tilde{\astate}$, $\Tilde{\astate}.{\mathbf{p}_\mathcal{F}}$) is valid, and if it is not, \alg\ inserts $\Tilde{\astate}$ into \rpT\ (Lines 3-5).

 If the path is invalid, \alg\ also checks the potential validity of the edges between $\astate_\mathcal{F}$, the child state of the first invalid edge, and its neighbors $\Tilde{\astate}$. If an edge ($\Tilde{\astate}$, $\astate_\mathcal{F}$) is potentially valid, \alg\ checks whether the edge ($\Tilde{\astate}$, $\Tilde{\astate}.{\mathbf{p}_\mathcal{F}}$) is valid (Lines 7-8), and if it is not, \alg\ inserts $\Tilde{\astate}$ into \rpT. \alg\ then starts to repair the invalid search tree (Line 9 and Alg.~\ref{alg4}).
 If the path is valid and $\astate_\mathcal{I}$ was labeled as the first intersecting state during the search, the search continues without collision checks until $f_{min} \geq C$ (Alg.~\ref{alg1}, Line 8).

\subsubsection{Tree Repair Procedure (Alg.~\ref{alg4})}
 Let $V_{\mathbf{\mathit{inv}}\mathcal{F}}$ denote the set of states of the invalid forward search tree. \alg\ first inserts \astate\ into \rpT\ (Line 1). While \rpT\ is not empty, \alg\ removes a state \astate\ from \rpT\ and adds it to $V_{\mathbf{\mathit{inv}}\mathcal{F}}$ (Line 3). If \astate\ has been expanded in the forward search, \alg\ resets the $g$-value of each child $\astate'$ of \astate\ and inserts $\astate'$ into \rpT\ (Lines 5-6). Then, for each neighbor $\astate'$ of $\astate$ that is in $V_\mathcal{F}$ and whose parent is not in the invalid tree, \alg\ inserts $\astate'$ into $Q_\mathcal{F}$ and removes it from $V_\mathcal{F}$ (Lines 8-9).




 \begin{figure*}[t!]
    \centering
\subfloat[\centering An Invalid Path and Labeled Obstacle-Near States]{
   \scalebox{0.5}{   \includegraphics[width=\linewidth]{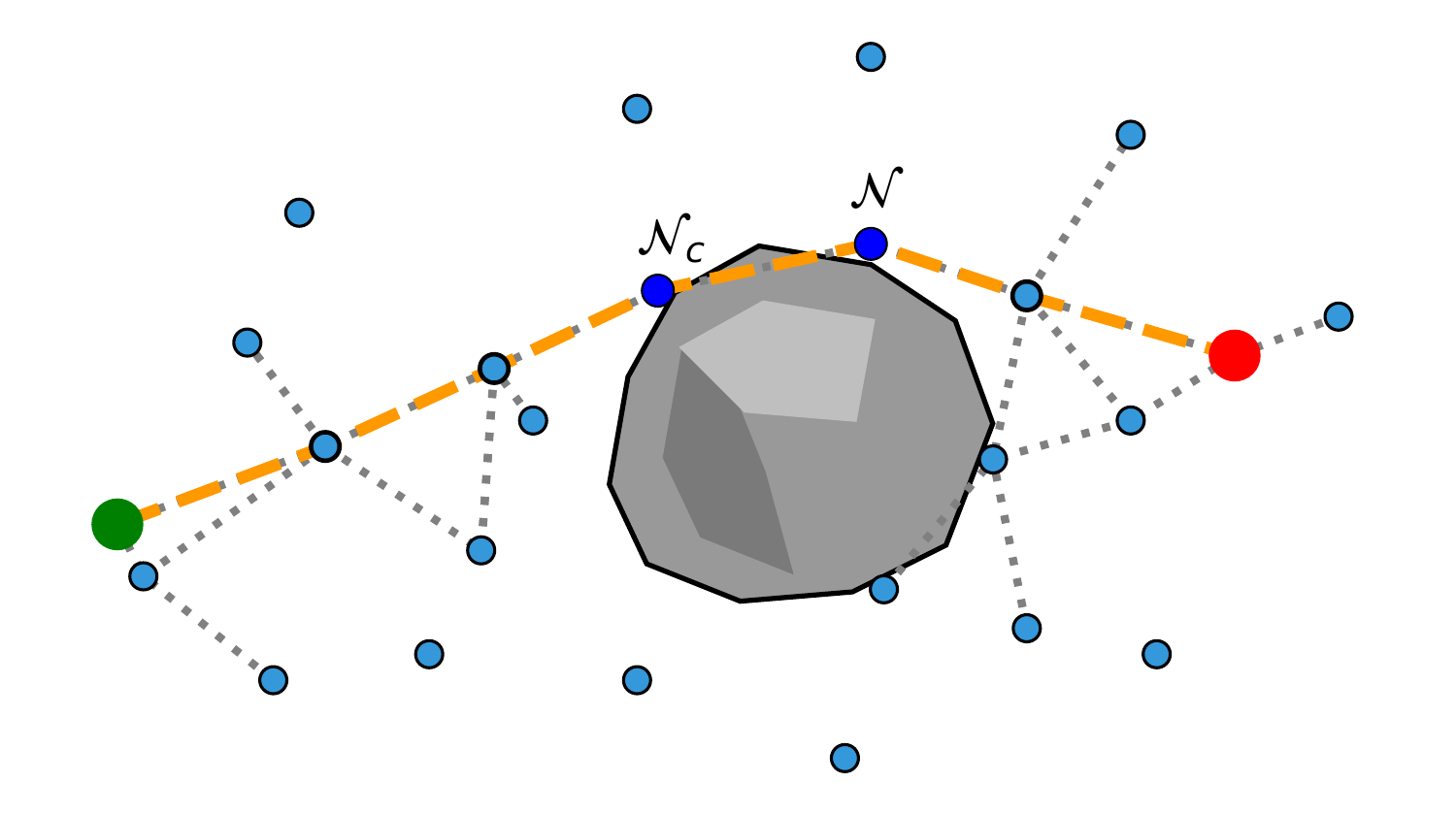}\label{isd}}
}
\subfloat[\centering An Initial Valid Path and Labeled Obstacle-Near States]{
   \scalebox{0.5}{   \includegraphics[width=\linewidth]{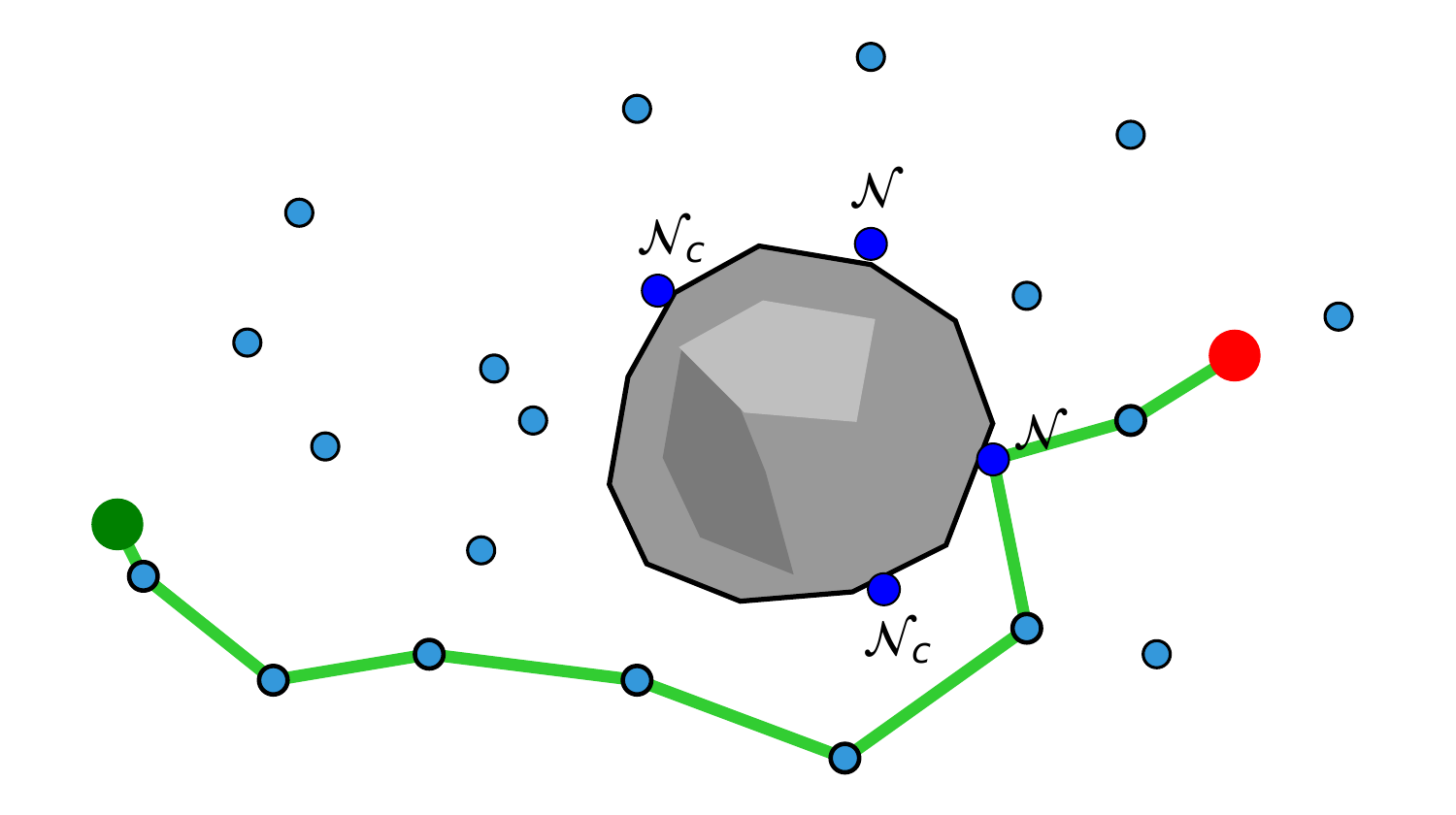}\label{vsd}}

}
\captionsetup{justification=justified, singlelinecheck=false}
\caption{The lazy edge evaluation strategy (\textbf{O2}). Fig.~\ref{isd} shows an invalid candidate path found by the lazy bidirectional heuristic search, in which the endpoints of the detected invalid edge are marked as obstacle-near states (\textcolor{blue}{$\bullet$}). Fig.~\ref{vsd} shows the labeled obstacle-near states (\textcolor{blue}{$\bullet$}) once an initial valid path has been found, where the states (\textcolor{blue}{$\bullet$}) in $\mathcal{N}$ and $\mathcal{N}_c$ are marked according to the current search direction.
The marks (\textcolor{darkgreen}{$\bullet$}),
(\textcolor{red}{$\bullet$}),
(\textcolor{vstate}{${\bullet}$}), (\textcolor{gray}{${\dreldbar}$}), (\textcolor{orange}{${\dreldbar}$}), and (\textcolor{green}{$\thickrelbar$}) represent $\si$, \sg, a valid state, a candidate edge, an invalid path, and a valid path, respectively. The strategy allocates collision-checking effort mainly to the labeled obstacle-near set. Once a valid path exists, candidate edges whose endpoints are not labeled as obstacle-near are not checked for collisions during the subsequent search, unless they are selected as part of a new candidate path.
} 
    \label{fig:lds}
\end{figure*}
\section{Algorithmic Components}\label{subsec:optimizations}

This section describes the algorithmic components \textbf{O1}--\textbf{O5} of \bl\ and \bm. Lazy heuristic search in SBMP aims to minimize computational effort and to accelerate convergence to the optimum. Concentrating computational effort on informed states near higher-risk regions is the most efficient way to achieve this.

\textbf{O1 (On-the-Fly Heuristic Update).}
Consider a configuration $\mathbf{x}$, and assume without loss of generality that
$\mathbf{x}$ is generated in the forward search and that~$\astate \notin Q_\mathcal{B}$
(the backward search is symmetric).
If $\ghat(\mathbf{x}) > \hhat(\mathbf{x})$, then we update its value to  $\hhat(\mathbf{x}) := \ghat(\mathbf{x})$.
This guarantees that the heuristic is admissible and that the forward search does not expand states that will not be part of the solution.
Intuitively, since the \fhat-values of expanded states form a non-decreasing sequence, a solution is found before any \astate\ with $\ghat(\astate) > C^*_G /{2}$ is expanded, where $C^*_G$ is the cost of an optimal solution in the current implicitly defined RGG~$G$.
Similar reasoning underlies the Bi-HS algorithm MM~\citep{mm}.

\textbf{O2 (Lazy Edge Evaluation).}
As illustrated in Fig.~\ref{fig:lds}, we use two types of collision detection, namely
\emph{complete collision detection} (C-CD), which calls a computationally expensive collision detector that guarantees that an entire edge is collision free,
and
\emph{sparse collision detection} (S-CD),\footnote{
 We update the current S-CD resolution to the newly detected higher level that causes a collision, continuing until an initial valid solution is found.
}
which estimates whether an edge is in collision by sparse sampling. \citet{EIT} give the exact details of S-CD.
C-CD is used to check that a sample is collision free before it becomes an RGG vertex. Edge evaluation is more subtle, and to describe it, we introduce a new definition.
We say that states~$\astate$ and $\astate'$ are \emph{close to an obstacle} if an edge $(\astate, \astate')$ was found to be in collision. We denote by $\mathcal{N}$ the set of all states that were found to be close to an obstacle, and by $\mathcal{N}_c \subset \mathcal{N}$ the set of states that were child states of invalid edges in the current search direction.
C-CD is used
(i)~when a potential solution has been found, to evaluate each edge along the path (i.e., when the forward and backward trees meet in a path whose cost is below that of the incumbent solution),
or
(ii)~when an edge~$(\astate,\astate')$ is to be evaluated and $\astate' \in \mathcal{N}_c$.
S-CD is used
(i)~for any edge when no solution has been found yet after \textbf{O1}, or
(ii)~when a solution has been found and one of the vertices of the edge $(\astate,\astate')$ to be evaluated is close to an obstacle (i.e., $\astate \in \mathcal{N}$ or $\astate' \in \mathcal{N}$). Finally, \alg\ adaptively removes a state \astate\ from $\mathcal{N}_{c}$ when it is expanded, while keeping it in $\mathcal{N}$.


 \textbf{O3 (Informed Sampling).} Informed sampling is a well-known method that samples only states that may contribute to a better solution, namely states in the \emph{informed set}~\citep{GammellBS18}, $X_{\widehat{f}}{:= \{ \mathbf{x} \in X_{free}~|~ \widehat{f}(\mathbf{x}) < C_{\text{best}} \}}$, where $X_{\widehat{f}}$ denotes an estimated set. This approach samples directly from the prolate hyperspheroid that defines the set. For real robotic systems, however, particularly nonholonomic and kinodynamic systems in high-dimensional continuous state spaces, the informed set does not in general admit a \emph{prolate hyperspheroid} representation, but is an implicit set whose structure depends on the system dynamics, curvature constraints, obstacles, and reachability~\citep{YiTGSS18}.


\textbf{O4 (First Intersecting State).} \textbf{O4} is applied only before the first intersecting state appears in the entire search. It can keep the search effort minimal, with the smallest explored region and the fewest state generations. If the candidate path is invalid, \textbf{O4} minimizes the computational effort of the repair and lets the search quickly recognize regions that may be in collision through the states on invalid edges and their neighbors.

\textbf{O5 (Lazy Tree Repair).} Recall from Secs.~\ref{ch} and~\ref{pli} that the repair strategies of~\citet{koenig2004lifelong,Dlite,AD*} are insufficient or inefficient for invalid search trees. \alg\ therefore uses a lazy repair strategy with two parts. (i)~It repairs an invalid search tree by updating not only the states directly associated with invalid paths but also the neighbors of invalid edges on these paths and their descendants (Alg.~\ref{alg3}, Lines 5 and 8). (ii)~To keep propagating optimality, \alg\ revisits only the states that neighbor invalid search trees (Alg.~\ref{alg4}, Line 9). These \emph{boundary} states are candidates for stitching together a new path, which preserves and propagates optimality.



\setlength{\floatsep}{0pt}
\begin{algorithm}[t]
 \scriptsize
    res $ \leftarrow \textsc{True}$; $\astate' := \astate$; $\astate_\mathcal{F} \leftarrow \emptyset$;\\
    \While{$\prf_\mathcal{F} \neq \emptyset$}{
    \If{$\texttt{IsEdgeInValid}\left(\prf_\mathcal{F},\astate'\right)$}{
           res $\leftarrow \textsc{False}$; $\astate_\mathcal{F} \leftarrow \astate'$;\\
           $\texttt{CheckNeighborsValidity}(\prf_\mathcal{F})$;\hfill 
         }
      $\astate' \leftarrow \prf_\mathcal{F}$;   
   }
    \If{res = \textsc{flase}}{$\texttt{CheckNeighborsValidity}(\astate_\mathcal{F})$;\\
    $C \leftarrow C_{\text{best}}$; \texttt{Repair}$_\mathcal{F}$($\astate_\mathcal{F}$);\hfill \tcp{\textcolor{blue}{\textbf{O5}}}
    }
    
    //Analogous operation in backward path;\\
    return {res};
    \caption{{\small \alg:~$\texttt{IsPathValid}(\astate)$}}
    \label{alg3}
\end{algorithm}

 \begin{algorithm}[t]
\scriptsize
         \rpT$ \xleftarrow{+} \{\astate\}$;\\
    \While{$Q_{\text{r}\text{-}\mathcal{F}} \neq \emptyset$}{
         $\astate \xleftarrow{-}$ \rpT; 
          $V_{\mathbf{\mathit{inv}}\mathcal{F}} \xleftarrow{+} \astate$; \\
         \If{$\astate \notin Q_\mathcal{F}$}{
           \ForEach{$\astate' \in \astate.\text
           {children}_{\mathcal{F}}$}{
              $\ghat(\astate') \leftarrow \infty$;
              \rpT $ \xleftarrow{+} \{\astate'\}$;
           }
                \ForEach{$\astate' \in \texttt{Neighbors}_\mathcal{F}(\astate)$}{
         \If{$\astate' \in V_\mathcal{F}~\&~\prf_\mathcal{F} \notin V_{\mathbf{\mathit{inv}}\mathcal{F}}~\&~\prf_\mathcal{F} \notin$ \rpT }{
            $Q_\mathcal{F}\xleftarrow{+} \{ \astate'\}$; $V_\mathcal{F} \xleftarrow{-} \{\astate'\} $; 
         }
     }
     }

   }  
//Analogous operation in backward repair;
    \caption{{\small \alg:~$\texttt{Repair}_\mathcal{F}(\astate)$}}
    \label{alg4}
\end{algorithm}
\section{Analysis}\label{sec:analysis}
This section establishes the probabilistic completeness and asymptotic optimality of \bl\ and \bm, together with their meet-in-the-middle property.


Let $\mathcal{G}_q$ be a random geometric graph constructed from a given number $q$ of informed samples with a connection strategy (e.g., the neighbor connection used by~\citet{bitj}).
Let $\mathbf{ALG}_\mathcal{M}$ be a batch-wise sampling-based motion planning algorithm that searches over $\mathcal{G}_q$. $\mathbf{ALG}_\mathcal{M}$ returns a solution with $C_{\text{best}} < \infty$, defined as the least-cost path in $\mathcal{G}_q$ from \si\ to \sg.

We now generalize the probabilistic completeness and asymptotic optimality results of BIT*~\citep[Theorems 2 and 3]{bitj} to the class of algorithms represented by $\mathbf{ALG}_\mathcal{M}$, under the assumption that $\mathbf{ALG}_\mathcal{M}$ is guaranteed to return $C_{\text{best}}$ for any finite $\mathcal{G}_q$.

\begin{theorem}[Probabilistic Completeness of $\textbf{ALG}_\mathcal{M}$]\label{t1}
  Let $\sigma \in \allpath$ be a path with cost $C(\sigma) < \infty$. Then,
  the probability that $\sigma$ is found by $\mathbf{ALG}_\mathcal{M}$ is one as the number of samples approaches infinity.
Formally,
\[
 \mathbb{P}\left(\lim_{q \rightarrow \infty} \sigma_{q, \mathbf{ALG}_\mathcal{M}} \in \allpath \right) = 1,
\]
where $\sigma_{q, \mathbf{ALG}_\mathcal{M}}$ is the path returned by $\mathbf{ALG}_\mathcal{M}$ from $q$ samples, with $\sigma_{q, \mathbf{ALG}_\mathcal{M}}(0) = \si$ and $\sigma_{q, \mathbf{ALG}_\mathcal{M}}(1) = \sg$.
\end{theorem}

\begin{proof}
    By assumption, $\mathbf{ALG}_\mathcal{M}$ operates over a sequence of increasingly dense graphs $\mathcal{G}_q$ constructed from $q$ samples of the state space. The connection strategy is such that, as $q$ increases, the graphs $\mathcal{G}_q$ asymptotically contain all feasible paths of finite cost. Hence, every feasible path $\sigma$ with $C(\sigma) < \infty$ is eventually approximated arbitrarily closely in some $\mathcal{G}_q$.

    Since $\mathbf{ALG}_\mathcal{M}$ performs a complete heuristic search over each finite $\mathcal{G}_q$ and is assumed to return a path with cost $C(\sigma)$ if such a path exists, $\mathbf{ALG}_\mathcal{M}$ finds a feasible path whenever one is present in $\mathcal{G}_q$~\citep{Pearl}.

    As $q$ approaches $\infty$, the sequence of graphs $\mathcal{G}_q$ almost surely includes a discretization of some $\sigma \in \allpath$. Therefore, the probability that $\mathbf{ALG}_\mathcal{M}$ finds a feasible solution goes to one, that is,
    \[
    \mathbb{P}\left(\lim_{q \to \infty} \sigma_{q, \mathbf{ALG}_\mathcal{M}} \in \allpath \right) = 1.
    \]
    Hence, $\mathbf{ALG}_\mathcal{M}$ is probabilistically complete.
\end{proof}


\begin{theorem}[Asymptotic Optimality of $\textbf{ALG}_\mathcal{M}$]\label{t2}
  Let $\sigma^*$ be an optimal path with cost $C(\sigma^*)$. Then,
  the probability that the cost $C_{\text{best}}$ found by $\mathbf{ALG}_\mathcal{M}$ converges to $C(\sigma^*)$ is one as the number of samples approaches infinity.
Formally,
\[
 \mathbb{P}\left(\lim_{q \rightarrow \infty} C(\sigma_{q, \mathbf{ALG}_\mathcal{M}}) = C(\sigma^*)\right) = 1,
\]
where $\sigma_{q, \mathbf{ALG}_\mathcal{M}}$ is the path returned by $\mathbf{ALG}_\mathcal{M}$ from $q$ samples and $\sigma^*$ is an optimal solution.
\end{theorem}
\begin{proof}
  Like BIT*, $\mathbf{ALG}_\mathcal{M}$ processes samples in batches and performs an admissible heuristic search over a growing $\mathcal{G}_q$. In each batch, $\mathbf{ALG}_\mathcal{M}$ considers all edges that connect each promising sample to existing samples of the same or previous batches under the specified connection strategy, and it minimizes path cost (i.e., the $g$-values of promising samples).
  
 This incremental process ensures that, as the number of samples $q$ grows without bound, the graph $\mathcal{G}_q$ eventually includes all edges that RRT* would evaluate on the same sample set (see the asymptotic optimality proof in the appendix of~\citealp{rrtStar}). Since $\mathbf{ALG}_\mathcal{M}$ uses an admissible heuristic and ensures optimality on any finite $\mathcal{G}_q$, it returns $\cbest$ in $\mathcal{G}_q$ whenever such a path exists. Each new batch of informed samples may provide a lower-cost path, and the sequence of paths returned by $\mathbf{ALG}_\mathcal{M}$ satisfies \emph{monotonic refinement}, that is, their costs form a monotone non-increasing sequence.
  
  As a result, the cost $\cbest$ returned by $\mathbf{ALG}_\mathcal{M}$ converges almost surely to $C(\sigma^*)$ as $q$ approaches infinity, that is,
       \[
        \mathbb{P}(\lim_{q\to\infty}\currCost(\sigma_{q,\mathbf{ALG}_\mathcal{M}}) =C_{\text{best}} = C(\sigma^*)) = 1.
   \]
 Hence, $\mathbf{ALG}_\mathcal{M}$ is asymptotically optimal and probabilistically complete.
\end{proof}

\begin{lemma} \label{l0}
    \textbf{O4} in \bm\ minimizes the computational effort needed for repair.
\end{lemma}
\begin{proof}
The total computational cost of the search procedure of \alg\ comprises state expansions, collision checks, and repairs of invalid paths. Operation (O4) defers collision checks until the first intersecting state (FIS) appears, and then immediately validates the candidate path and repairs it if needed. If the candidate path through the FIS is valid, earlier checks would waste effort, and if it is invalid, delaying the checks beyond the FIS would waste expansions on a path that is already invalid. Hence, no alternative strategy has a strictly lower cost, and (O4) minimizes the computational effort needed for repair.
\end{proof}



In $\mathcal{G}_q$, \bl\ and \bm\ run two concurrent best-first searches, from \si\ and from \sg. We assume that $\mathcal{G}_q$ contains a valid path with cost $C_{\text{best}}$ through a state $\mathbf{x}_\mathbf{M}$, so that $ C_{\text{best}}= g_\mathcal{F}(\mathbf{x}_\mathbf{M}) + g_\mathcal{B}(\mathbf{x}_\mathbf{M})$, with $g_\mathcal{F}(\mathbf{x}_\mathbf{M}) \leq g_\mathcal{B}(\mathbf{x}_\mathbf{M})$.

  Let a state $s$ be selected for expansion in the lazy forward search (the backward search is analogous), and assume that a path with cost $C_\text{curr} < \infty$ is valid. The following lemmas and theorem are proved for the forward search, and the proofs for the backward search are analogous.

 \begin{lemma}\label{l1}
 \bl\ and \alg\ never expand a state $s$ with $\widehat{g}_\mathcal{F}(s) > \frac{\cbest}{2}$. Hence, they satisfy the MMP.
\end{lemma}
\begin{proof}
     Seeking a contradiction, assume that $\exists~{s}$ expanded by \alg\ such that $\widehat{g}_\mathcal{F}({s}) > \frac{\cbest}{2}$. As $\widehat{h}_{\mathcal{F}}({s}) = \widehat{h}_{\mathcal{F}}({s})$, where $\widehat{h}_{\mathcal{F}}({s}) \geq \widehat{g}_{\mathcal{F}}({s})$, $~\text{or}~\widehat{h}_{\mathcal{F}}({s}) = \widehat{g}_{\mathcal{F}}({s})$, we have $\widehat{f}_\mathcal{F}(s) = \widehat{g}_\mathcal{F}(s) + \widehat{h}_\mathcal{F}(s)$, or $\widehat{f}_\mathcal{F}(s) = 2\widehat{g}_\mathcal{F}(s)$,
      implying $\widehat{f}_\mathcal{F}({s}) > \cbest$. Since \alg\ expands states in non-decreasing order of priority and $\widehat{f}_\mathcal{F}({s}) = f_{min}$, all states with priority $\leq \cbest$ have been expanded. Thus, \alg\ must already have found the current best solution, that is, $C_\text{curr} = \cbest$, and the search has terminated. This contradicts the assumption that $C_\text{curr}  > C_{\text{best}}$. Therefore, \bl\ and \bm\ maintain the MMP.
\end{proof}

\begin{lemma}\label{l2}
     $\widehat{h}_{\mathcal{F}}(s) \leq h_\mathcal{F}(s)$ holds whenever \bl\ or \alg\ expands $s$.
\end{lemma}
\begin{proof}
    When $s$ is generated, \alg\ updates $\widehat{h}_\mathcal{F}(s)$ as follows. If $s \notin \mathcal{T}_\mathcal{B}$ and $\widehat{g}_{\mathcal{F}}(s) > \widehat{h}_\mathcal{F}(s)$, then $\widehat{h}_\mathcal{F}(s)$ is set to~$\widehat{g}_\mathcal{F}(s)$.
    States are ordered from low to high by their $\widehat{f}_\mathcal{F}$-values, which take one of the forms $\widehat{f}_\mathcal{F}(s) = \widehat{g}_\mathcal{F}(s) + \widehat{h}_\mathcal{F}(s)$ or $\widehat{f}_\mathcal{F}(s) = 2\widehat{g}_\mathcal{F}(s)$, so the search examines all paths that may improve the current solution until $\cbest$ is found. Since states are expanded in non-decreasing order, when $s$ is expanded, (1)~if $\widehat{f}_\mathcal{F}(s) = 2\widehat{g}_\mathcal{F}(s)$, then $2\widehat{g}_\mathcal{F}(s) \leq \cbest$ (by Lemma~\ref{l1}), namely $\widehat{h}_\mathcal{F}(s) \leq h_\mathcal{F}(s)$, and (2)~$\widehat{f}_\mathcal{F}(s) = \widehat{g}_\mathcal{F}(s) + \widehat{h}_\mathcal{F}(s) \leq \cbest$, namely $\widehat{h}_\mathcal{F}(s) \leq h_\mathcal{F}(s)$, since $\widehat{h}_\mathcal{F}(s)$ is unchanged.
\end{proof}

\begin{lemma}\label{l:T2}
If \textbf{T2} holds for \bl, then $\cbest = C_\text{curr}$.
\end{lemma}

\begin{proof}
    Since $s \in \{ \mathcal{T}_\mathcal{F} \cap \mathcal{T}_\mathcal{B} \}$ and  $s' \in \texttt{neighbor(s)} \cap \mathcal{T}_\mathcal{B}$, if $ \currCost >\cbest$, that is, if $\cbest$ has not been found, then
    \[\fsuccf =\arg\min_{\astate' \in \text{Nbr}_\mathcal{B} }  \{\ghat(\astate') + \ghatb(\astate') \} \leq \currCost.\]
    
    Thus, if $\currCost < \fsuccf$, then $\cbest = \currCost$.
\end{proof}



\begin{lemma}\label{l:T1}
If $\mathbf{T1}$  holds and the corresponding path is valid, then \bl\ and \alg\ return with $\cbest = C_\text{curr} $.
\end{lemma}

\begin{proof}
States are expanded in non-decreasing order of their $f$-values, and $\widehat{h}_\mathcal{F}(s)$ is admissible when $s$ is expanded (Lemma~\ref{l2}). Hence, once $f_{min} \geq C_\text{curr} $ holds, no solution with an $f$-value lower than $C_\text{curr} $ exists, that is, $C_\text{curr} = \cbest$.
\end{proof}

\begin{theorem}\label{t3}
\bl\ and \alg\ are asymptotically optimal and probabilistically complete.
\end{theorem}

\begin{proof}
By Lemma~\ref{l:T1}, \bl\ and \alg\ terminate with a finite cost \( C_{\text{best}} \) if a solution exists in \(\mathcal{G}_q\). By Theorem~\ref{t2}, the cost \( C_{\text{best}} \) returned by any instance of \(\mathbf{ALG}_\mathcal{M}\), including \bl\ and \alg, converges almost surely to the optimal cost \( C(\sigma^*) \) as $q$ approaches infinity, that is,
\[
        \mathbb{P} \left(\lim_{q\to\infty}\currCost(\sigma_{q,\bl} ) =C_{\text{best}} = C(\sigma^*)\right) = 1,
   \]
$\text{and}$ 
       \[
        \mathbb{P} \left(\lim_{q\to\infty}\currCost(\sigma_{q,\bm}) =C_{\text{best}} = C(\sigma^*)\right) = 1.
   \]

Therefore, \bl\ and \alg\ are asymptotically optimal. Since they return a solution whenever one exists (i.e., \( C_{\text{best}} < \infty \)), they are also probabilistically complete.
\end{proof}



\section{Experimental Results}\label{sec:experiments}

The analysis of Sec.~\ref{sec:analysis} establishes asymptotic guarantees, but it does not tell how quickly \bl\ and \bm\ find an initial solution or how fast their solution cost decreases in practice. We therefore evaluated both planners against other sampling-based planners on geometric, nonholonomic, kinodynamic, and manipulator planning problems, in terms of success rate, initial solution time, and solution cost over time.

  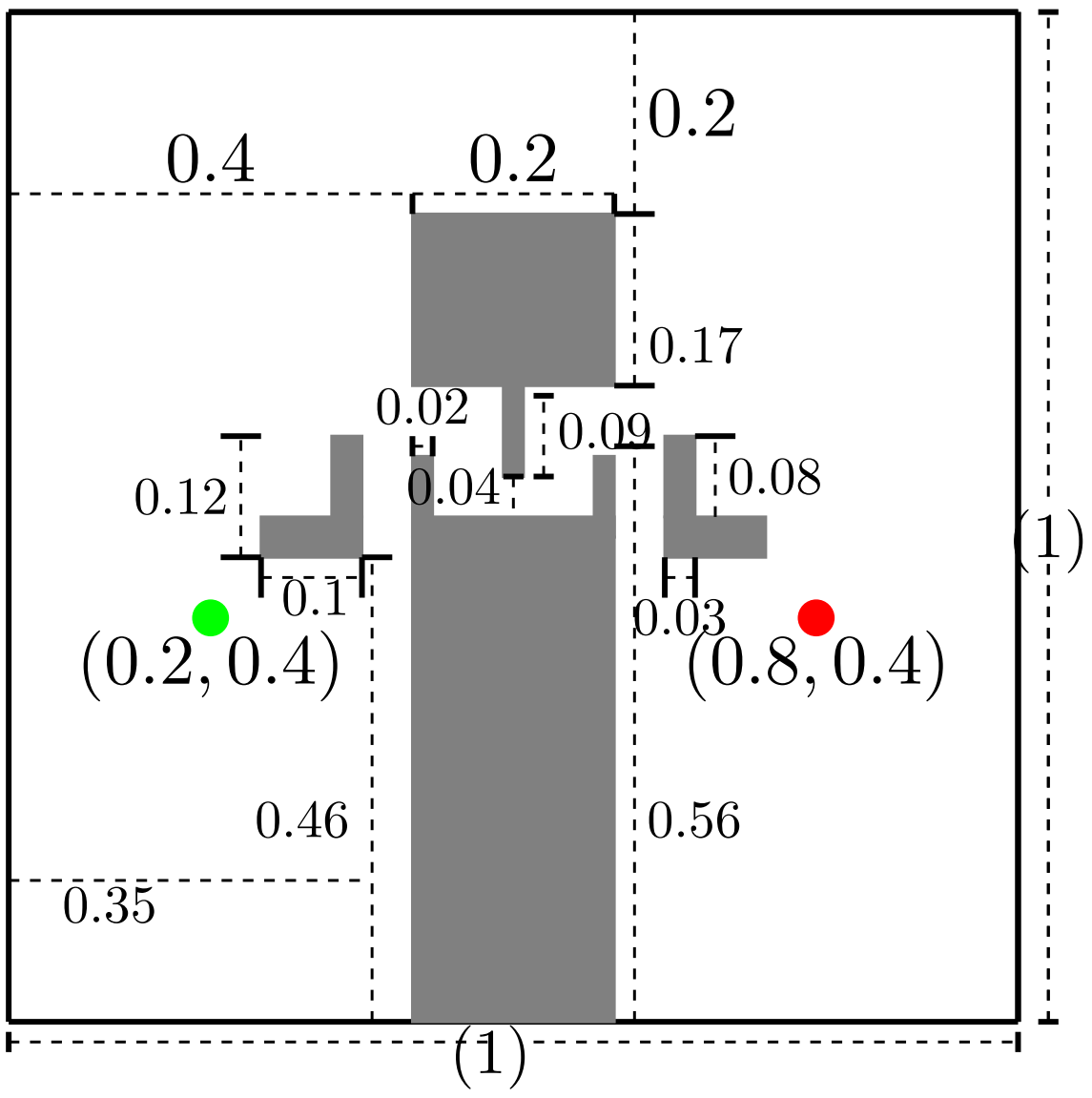
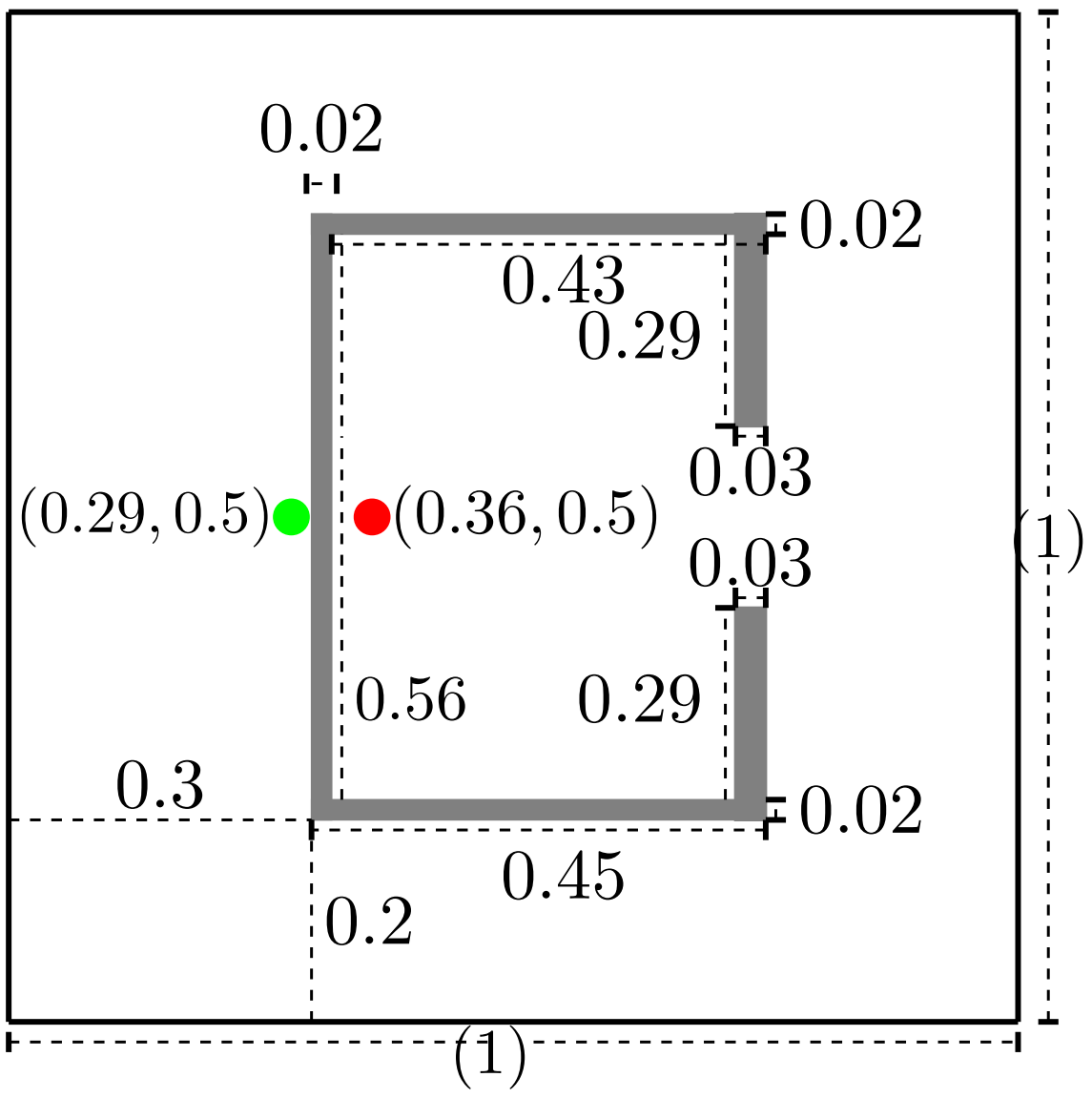
\begin{figure}[!ht]
    \centering
    \subfloat[\centering Wall Gap]{
    \scalebox{0.7}{
       \begin{tikzpicture}  
\draw[ultra thick] (0,0) -- (10,0) node[anchor=north west]{};
\draw[ultra thick] (0,0) -- (0,10) node[anchor=south east]{};
\draw[ultra thick] (0,10) -- (10,10) node[anchor=south east]{};
\draw[ultra thick] (10,0) -- (10,10) node[anchor=south east]{};

\filldraw[gray, thick](4,0) rectangle (6,4.8);
\filldraw[gray, thick](4,6.3) rectangle (6,8);

\filldraw[gray, thick](4,4.8) rectangle (6,5);

\filldraw[gray, thick](4,4.8) rectangle (4.2,5.6);

\filldraw[gray, thick](5.8,4.8) rectangle (6,5.6);
\filldraw[gray, thick](4.9,6.3) rectangle (5.1,5.4);


\filldraw[gray, thick](6.5,4.6) rectangle (7.5,5);
\filldraw[gray, thick](6.5,5) rectangle (6.8,5.8);

\filldraw[gray, thick](2.5,4.6) rectangle (3.5,5);
\filldraw[gray, thick](3.2,5) rectangle (3.5,5.8);


\draw[ultra thick] (0,10) -- (10,10) node[anchor=south east]{};
\draw[ultra thick] (10,0) -- (10,10) node[anchor=south east]{};
\draw[ultra thick] (10.2,0) -- (10.4,0) node[anchor=south east]{};
\draw[ultra thick] (10.2,10) -- (10.4,10) node[anchor=south east]{};
\draw[thick,dashed] (10.3,0) -- (10.3,5) node[anchor=south east]{};
\draw[thick,dashed] (10.3,0) -- (10.3,4.8) node[anchor=south east]{};
\draw[thick,dashed] (10.3,5.2) -- (10.3,10) node[anchor=south east]{};
\draw[thick,dashed] (0,-0.2) -- (4.8,-0.2) node[anchor=south east]{};
\draw[thick,dashed] (5.2,-0.20) -- (10,-0.20) node[anchor=south east]{};
\node[anchor=east] at(5.3,-0.35) {\scalebox{1.8}{$(1)$}};
\draw[thick,dashed] (0,8.2) -- (4,8.2) node[anchor=south east]{};
\draw[ultra thick] (4,8.2) -- (4,8) node[anchor=south east]{};
\node[anchor=south] at(2,8.2) {\scalebox{2}{$0.4$}};

\draw[thick,dashed] (4,8.2) -- (6,8.2) node[anchor=south east]{};
\draw[ultra thick] (6,8.2) -- (6,8) node[anchor=south east]{};
\node[anchor=south] at(5,8.2) {\scalebox{2}{$0.2$}};

\draw[thick,dashed] (0,1.4) -- (3.5,1.4) node[anchor=south east]{};
\node[anchor=north] at(1,1.45) {\scalebox{1.5}{$0.35$}};

\draw[thick,dashed] (6.2,0) -- (6.2,5.7) node[anchor=south east]{};

\draw[ultra thick] (6,5.7) -- (6.4,5.7) node[anchor=south east]{};
\node[anchor=west] at(6.2,2) {\scalebox{1.5}{$0.56$}};

\draw[thick,dashed] (4,5.7) -- (4.2,5.7) node[anchor=south east]{};
\draw[ultra thick] (4,5.6) -- (4,5.8) node[anchor=south east]{};
\draw[ultra thick] (4.2,5.6) -- (4.2,5.8) node[anchor=south east]{};
\node[anchor=south] at(4.1,5.8) {\scalebox{1.5}{$0.02$}};

\draw[thick,dashed] (5,5.4) -- (5,5) node[anchor=south east]{};
\draw[ultra thick] (4.9,5.4) -- (5.1,5.4) node[anchor=south east]{};

\node[anchor=east] at(5,5.3) {\scalebox{1.5}{$0.04$}};

\draw[ultra thick] (5.2,6.2) -- (5.4,6.2) node[anchor=south east]{};
\draw[ultra thick] (5.2,5.4) -- (5.4,5.4) node[anchor=south east]{};
\draw[thick,dashed] (5.3,5.4) -- (5.3,6.2) node[anchor=south east]{};
\node[anchor=east] at(6.5,5.85) {\scalebox{1.5}{$0.09$}};

\draw[ultra thick] (6,6.3) -- (6.4,6.3) node[anchor=south east]{};
\draw[thick,dashed] (6.2,6.3) -- (6.2,8) node[anchor=south east]{};
\node[anchor=east] at(7.4,6.7) {\scalebox{1.5}{$0.17$}};

\draw[ultra thick] (2.5,4.6) -- (2.5,4.2) node[anchor=south east]{};
\draw[ultra thick] (3.5,4.6) -- (3.5,4.2) node[anchor=south east]{};
\draw[thick,dashed] (2.5,4.4) -- (3.5,4.4) node[anchor=south east]{};
\node[anchor=east] at(3.5,4.2) {\scalebox{1.5}{$0.1$}};
\draw[ultra thick] (3.5,4.6) -- (3.8,4.6) node[anchor=south east]{};
\draw[thick,dashed] (3.6,0) -- (3.6,4.6) node[anchor=south east]{};
\node[anchor=east] at(3.5,2) {\scalebox{1.5}{$0.46$}};
\draw[ultra thick] (2.1,4.6) -- (2.5,4.6) node[anchor=south east]{};
\draw[ultra thick] (2.1,5.8) -- (2.5,5.8) node[anchor=south east]{};
\draw[thick,dashed] (2.3,4.6) -- (2.3,5.8) node[anchor=south east]{};
\node[anchor=east] at(2.3,5.2) {\scalebox{1.5}{$0.12$}};

\draw[ultra thick] (6.8,5.8) -- (7.2,5.8) node[anchor=south east]{};
\draw[thick,dashed] (7,5) -- (7,5.8) node[anchor=south east]{};
\node[anchor=west] at(7,5.4) {\scalebox{1.5}{$0.08$}};
\draw[ultra thick] (6.5,4.6) -- (6.5,4.2) node[anchor=south east]{};
\draw[ultra thick] (6.8,4.6) -- (6.8,4.2) node[anchor=south east]{};
\draw[thick,dashed] (6.5,4.4) -- (6.8,4.4) node[anchor=south east]{};
\node[anchor=north] at(6.65,4.3) {\scalebox{1.5}{$0.03$}};

\draw[thick,dashed] (6.2,8) -- (6.2,10) node[anchor=south east]{};
\draw[ultra thick] (6,8) -- (6.4,8) node[anchor=south east]{};
\node[anchor=west] at(6.2,9) {\scalebox{2}{$0.2$}};

\draw[ultra thick] (0,-0.1) -- (0,-0.3) node[anchor=south east]{};
\draw[ultra thick] (10,-0.1) -- (10,-0.3) node[anchor=south east]{};
\node[anchor=north] at(10.3,5.2) {\scalebox{1.8}{$(1)$}};
\filldraw[green] (2,4) circle(5pt);
\node[anchor=north] at(2,4) {\scalebox{2}{$(0.2,0.4)$}};
\node[anchor=north] at(8,4) {\scalebox{2}{$(0.8,0.4)$}};
\filldraw[red] (8,4) circle(5pt); 
\end{tikzpicture}   \label{fig:gap}
}
}

    \subfloat[\centering Goal Enclosure]{
    \scalebox{0.7}{
\begin{tikzpicture}  
   
\draw[ultra thick] (0,0) -- (10,0) node[anchor=north west]{};
\draw[ultra thick] (0,0) -- (0,10) node[anchor=south east]{};
\draw[ultra thick] (0,10) -- (10,10) node[anchor=south east]{};
\draw[ultra thick] (10,0) -- (10,10) node[anchor=south east]{};

\filldraw[gray, thick](7.2,5.9) rectangle (7.5,8);
\filldraw[gray, thick](7.2,2) rectangle (7.5,4.1);

\filldraw[gray, thin](3,2) rectangle (7.5,2.2);
\filldraw[gray, thin](3,7.8) rectangle (7.5,8);

\filldraw[gray, thin](3,2) rectangle (3.2,8);

\filldraw[green] (2.8,5) circle(5pt);

\draw[ultra thick] (10.2,0) -- (10.4,0) node[anchor=south east]{};
\draw[ultra thick] (10.2,10) -- (10.4,10) node[anchor=south east]{};

\node[anchor=south] at(3.1,8.5) {\scalebox{2}{$0.02$}};
\draw[thick,dashed] (3,8.3) -- (3.2,8.3); 
\draw[ultra thick] (2.95,8.4) -- (2.95,8.2); 
\draw[ultra thick] (3.25,8.4) -- (3.25,8.2); 

\draw[thick,dashed] (0,2) -- (3,2) 
node[anchor=south east]{};
\draw[ultra thick] (3,2) -- (3,1.8) node[anchor=south east]{};
\draw[thick,dashed] (3,0) -- (3,2) node[anchor=south east]{};

\node[anchor=south] at(1.5,2) {\scalebox{2}{$0.3$}};
\node[anchor=west] at(3,1) {\scalebox{2}{$0.2$}};
\draw[thick,dashed] (7.5,1.9) -- (3,1.9) node[anchor=south east]{};
\draw[ultra thick] (7.5,2) -- (7.5,1.8) node[anchor=south east]{};
\node[anchor=north] at(5.5,1.8) {\scalebox{2}{$0.45$}};

\draw[thick,dashed] (3.2,7.7) -- (7.5,7.7) node[anchor=south east]{};
\draw[ultra thick] (7.5,7.8) -- (7.5,7.6) node[anchor=south east]{};
\draw[ultra thick] (3.2,7.8) -- (3.2,7.6) node[anchor=south east]{};
\node[anchor=north] at(5.5,7.7) {\scalebox{2}{$0.43$}};

\draw[thick,dashed] (7.6,2) -- (7.6,2.2) node[anchor=south east]{};
\draw[ultra thick] (7.5,2) -- (7.7,2) node[anchor=south east]{};
\draw[ultra thick] (7.5,2.2) -- (7.7,2.2) node[anchor=south east]{};
\node[anchor=west] at(7.7,2.1) {\scalebox{2}{$0.02$}};

\draw[thick,dashed] (7.2,4.2) -- (7.5,4.2) node[anchor=south east]{};
\draw[ultra thick] (7.2,4.1) -- (7.2,4.3) node[anchor=south east]{};
\draw[ultra thick] (7.5,4.1) -- (7.5,4.3) node[anchor=south east]{};
\node[anchor=south] at(7.35,4.2) {\scalebox{2}{$0.03$}};

\draw[thick,dashed] (7.2,5.8) -- (7.5,5.8) node[anchor=south east]{};
\draw[ultra thick] (7.2,5.9) -- (7.2,5.7) node[anchor=south east]{};
\draw[ultra thick] (7.5,5.9) -- (7.5,5.7) node[anchor=south east]{};
\node[anchor=north] at(7.35,5.8) {\scalebox{2}{$0.03$}};

\draw[thick,dashed] (7.1,7.8) -- (7.1,5.9) node[anchor=south east]{};
\draw[ultra thick] (7,5.9) -- (7.2,5.9) node[anchor=south east]{};

\node[anchor=east] at(7,6.8) {\scalebox{2}{$0.29$}};

\draw[ultra thick] (7,4.1) -- (7.2,4.1) node[anchor=south east]{};
\draw[thick,dashed] (7.1,2.2) -- (7.1,4.1) node[anchor=south east]{};
\node[anchor=east] at(7,3.2) {\scalebox{2}{$0.29$}};

\draw[thick,dashed] (7.6,7.8) -- (7.6,8) node[anchor=south east]{};
\draw[ultra thick] (7.5,7.8) -- (7.7,7.8) node[anchor=south east]{};
\draw[ultra thick] (7.5,8) -- (7.7,8) node[anchor=south east]{};
\node[anchor=west] at(7.7,7.9) {\scalebox{2}{$0.02$}};

\draw[thick,dashed] (5.2,-0.20) -- (10,-0.20) node[anchor=south east]{};
\draw[thick,dashed] (0,-0.2) -- (4.8,-0.2) node[anchor=south east]{};
\node[anchor=east] at(5.3,-0.35) {\scalebox{1.8}{$(1)$}};
\draw[thick,dashed] (10.3,0) -- (10.3,4.8) node[anchor=south east]{};
\draw[thick,dashed] (10.3,5.2) -- (10.3,10) node[anchor=south east]{};

\draw[thick,dashed] (3.3,2.2) -- (3.3,5.8) node[anchor=south east]{};
\draw[thick,dashed] (3.3,5.9) -- (3.3,7.8) node[anchor=south east]{};


\node[anchor=west] at(3.3,3.2) {\scalebox{1.8}{$0.56$}};

\node[anchor=north] at(10.3,5.2) {\scalebox{1.8}{$(1)$}};
\node[anchor=east] at(2.75,5) {\scalebox{1.7}{$(0.29,0.5)$}};
\node[anchor=west] at(3.65,5) {\scalebox{1.8}{$(0.36,0.5)$}};
\filldraw[red] (3.6,5) circle(5pt);
\draw[ultra thick] (0,-0.1) -- (0,-0.3) node[anchor=south east]{};
\draw[ultra thick] (10,-0.1) -- (10,-0.3) node[anchor=south east]{};
\end{tikzpicture} \label{fig:enclosewithgap}
}
} 
\captionsetup{justification=justified, singlelinecheck=false}
\caption{The two-dimensional test domains. Start and goal states are shown in green (\textcolor{green}{$\bullet$}) and red (\textcolor{red}{${\bullet}$}), respectively, and gray areas are collision regions. In both domains, (a) and (b), sampling is limited to the interval [0,1].
}
    \label{fig:TestDomain}
\end{figure}

\begin{figure*}[!ht]
    \centering
\subfloat[\centering LAB (Double Integrator, 4-D)]{
   \scalebox{0.41}{\includegraphics[width=\linewidth]{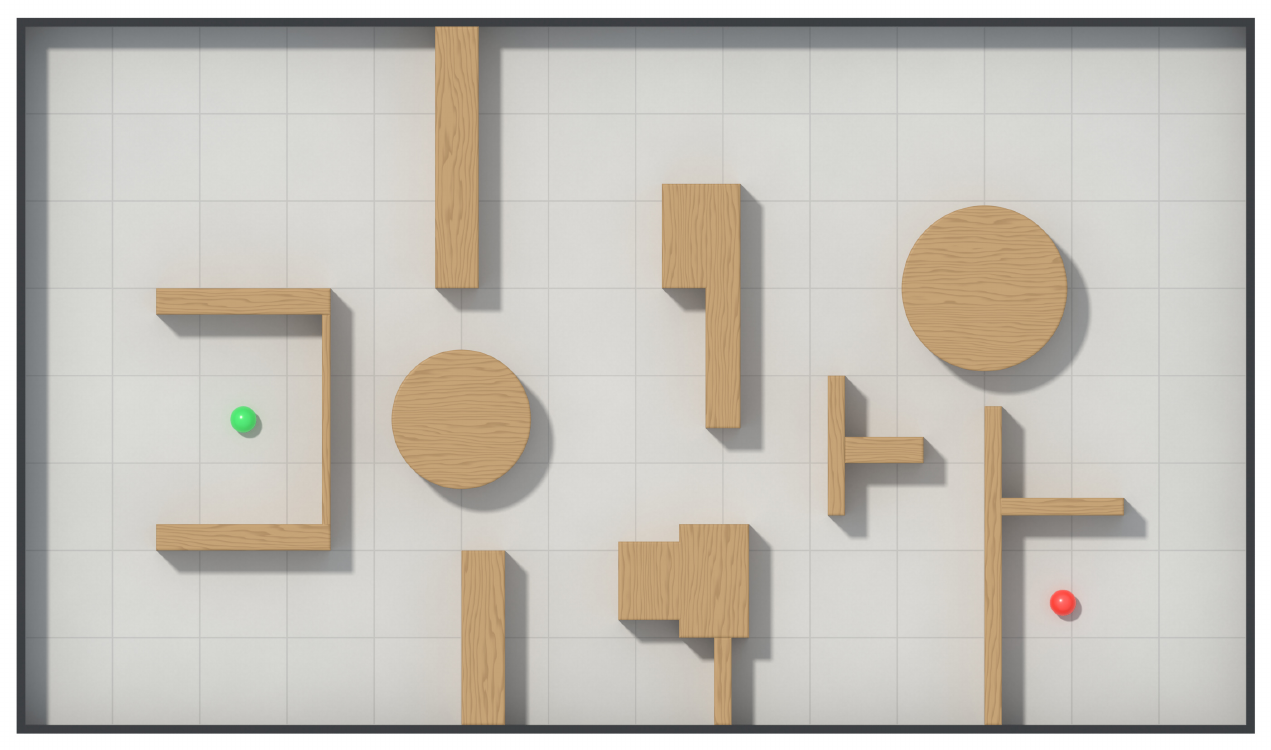}} \label{di}
}
\subfloat[\centering LAB1 (3D Dubins, 5-D)]{
   \scalebox{0.25}{ \includegraphics[width=\linewidth]{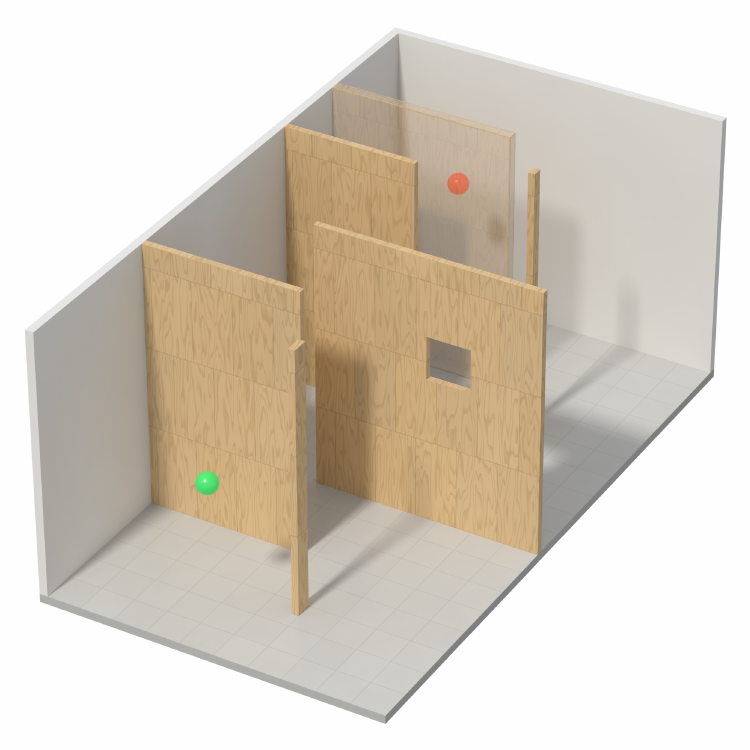} }
  \label{labs3}
}
\subfloat[\centering LAB2 (10-D Linearized Quadrotor)]{
   \scalebox{0.25}{ \includegraphics[width=\linewidth]{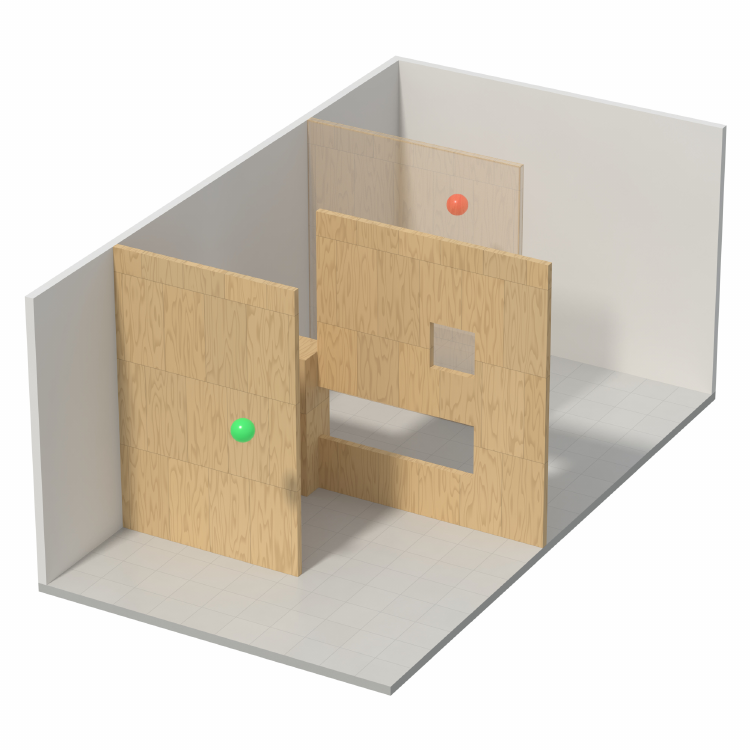} }
  \label{lq}
}

    \caption{\centering Illustrations of the real-world lab scenes.}
    \label{lab}
\end{figure*}

\begin{figure*}[!ht]
  \centering
\subfloat[\centering Wall Gap ($\mathbb{R}^{8}$)]{
        \scalebox{0.49}{ \includegraphics[width = \textwidth]{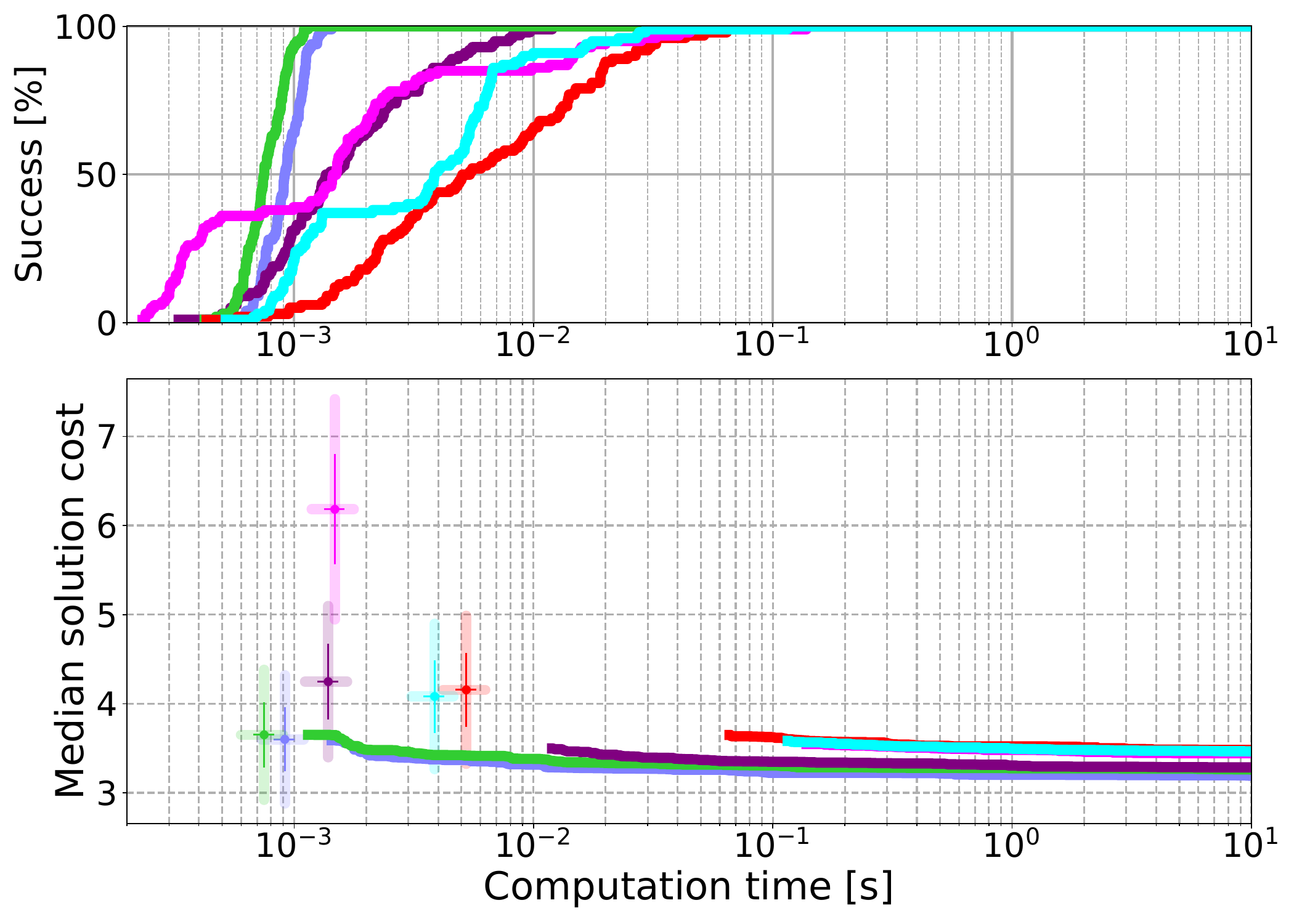} \label{wg16} }  
}
        \subfloat[\centering {Goal Enclosure ($\mathbb{R}^8$)}]{
        \scalebox{0.49}{ \includegraphics[width = \textwidth]{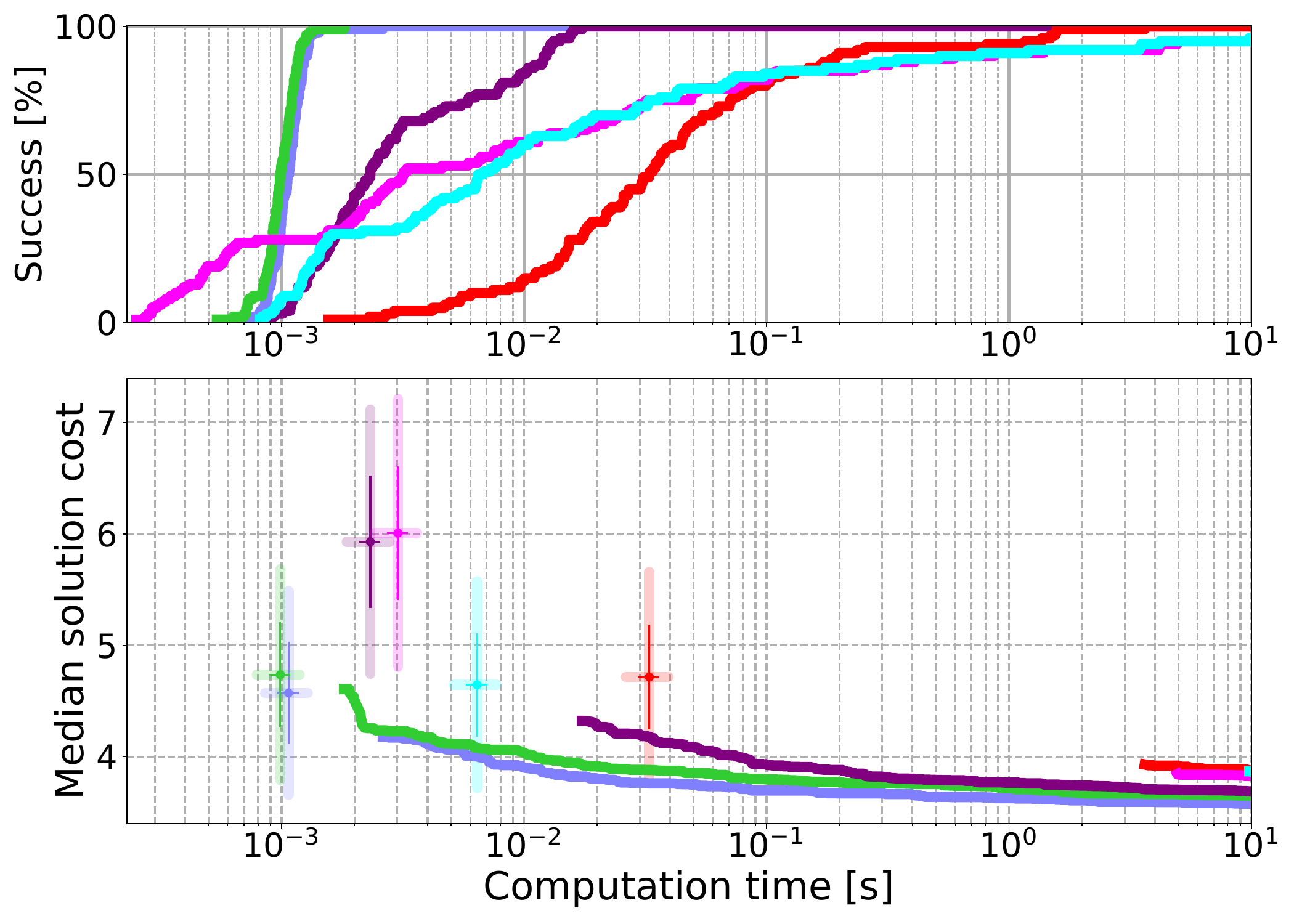}
         \label{weg8}
        }
  
}

\subfloat[{Goal Enclosure (\centering $\mathbb{R}^{16}$)}]{
        \scalebox{0.48}{ \includegraphics[width = \textwidth]{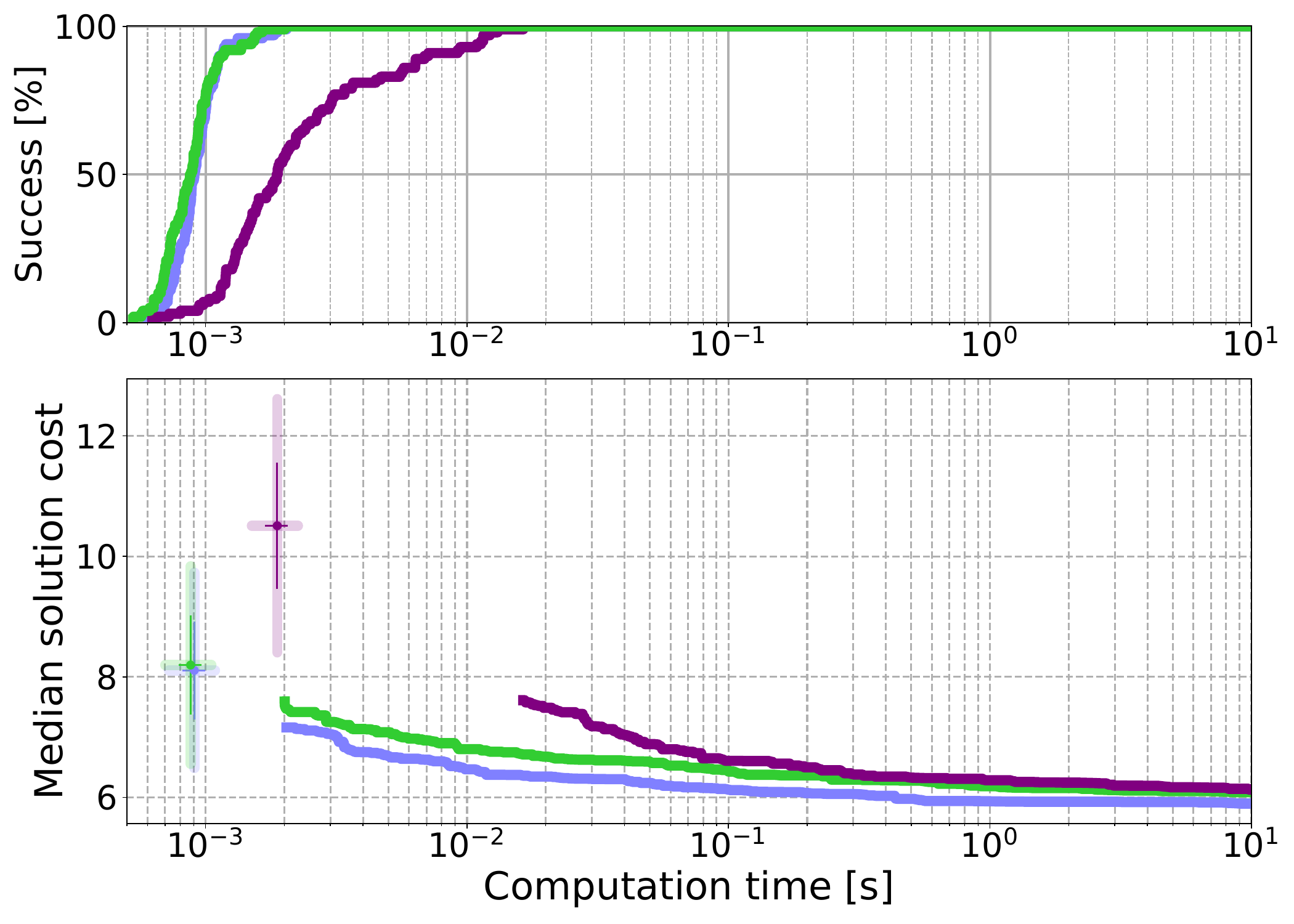} \label{weg16} }
  
}
\subfloat[\centering LAB (Double Integrator, 4-D)]{
        \scalebox{0.48}{ \includegraphics[width = \textwidth]{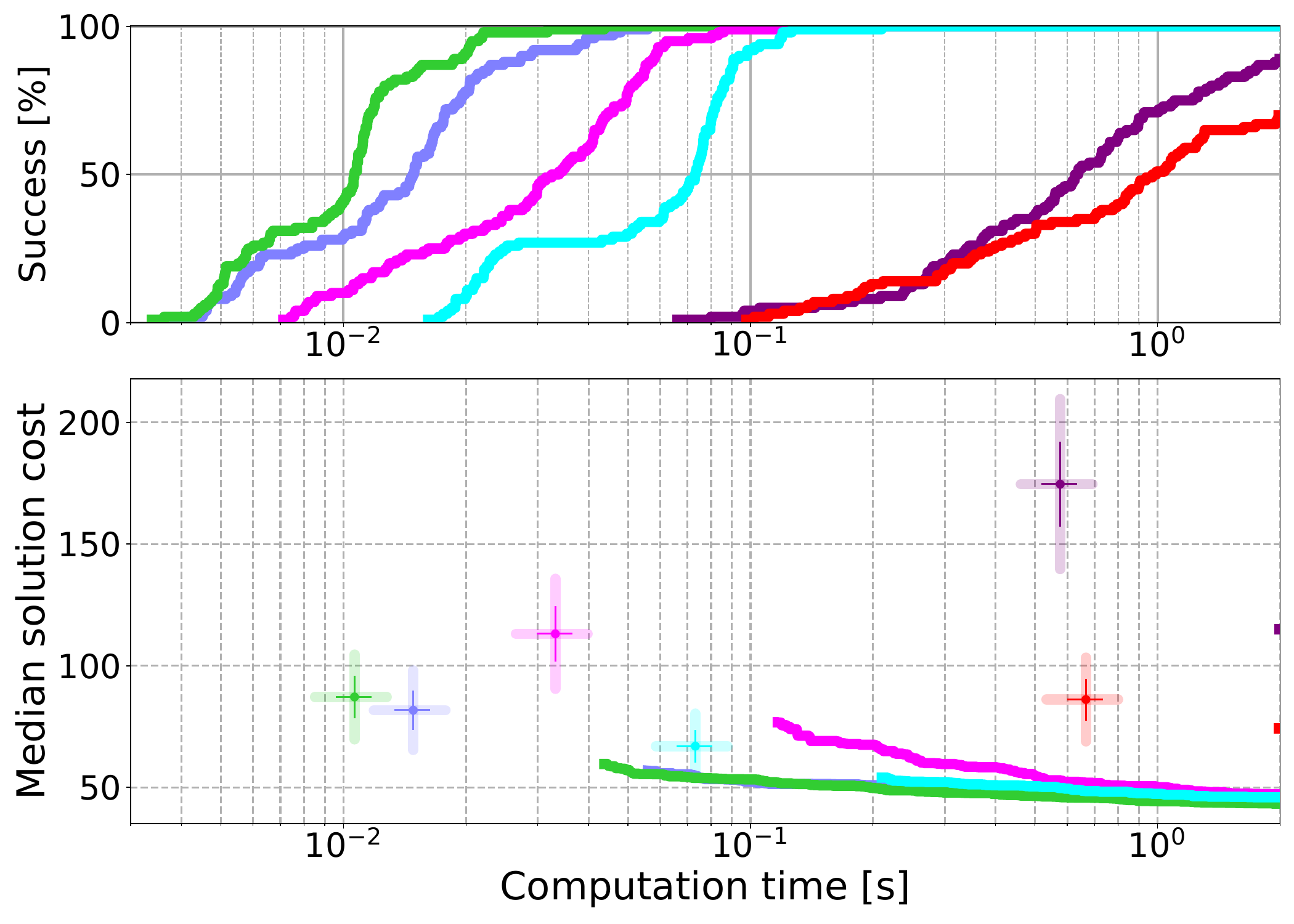}\label{DI}
        } 
  
}

        \subfloat[\centering LAB1 (3D Dubins, 5-D)]{
        \scalebox{0.49}{\includegraphics[width = \textwidth]{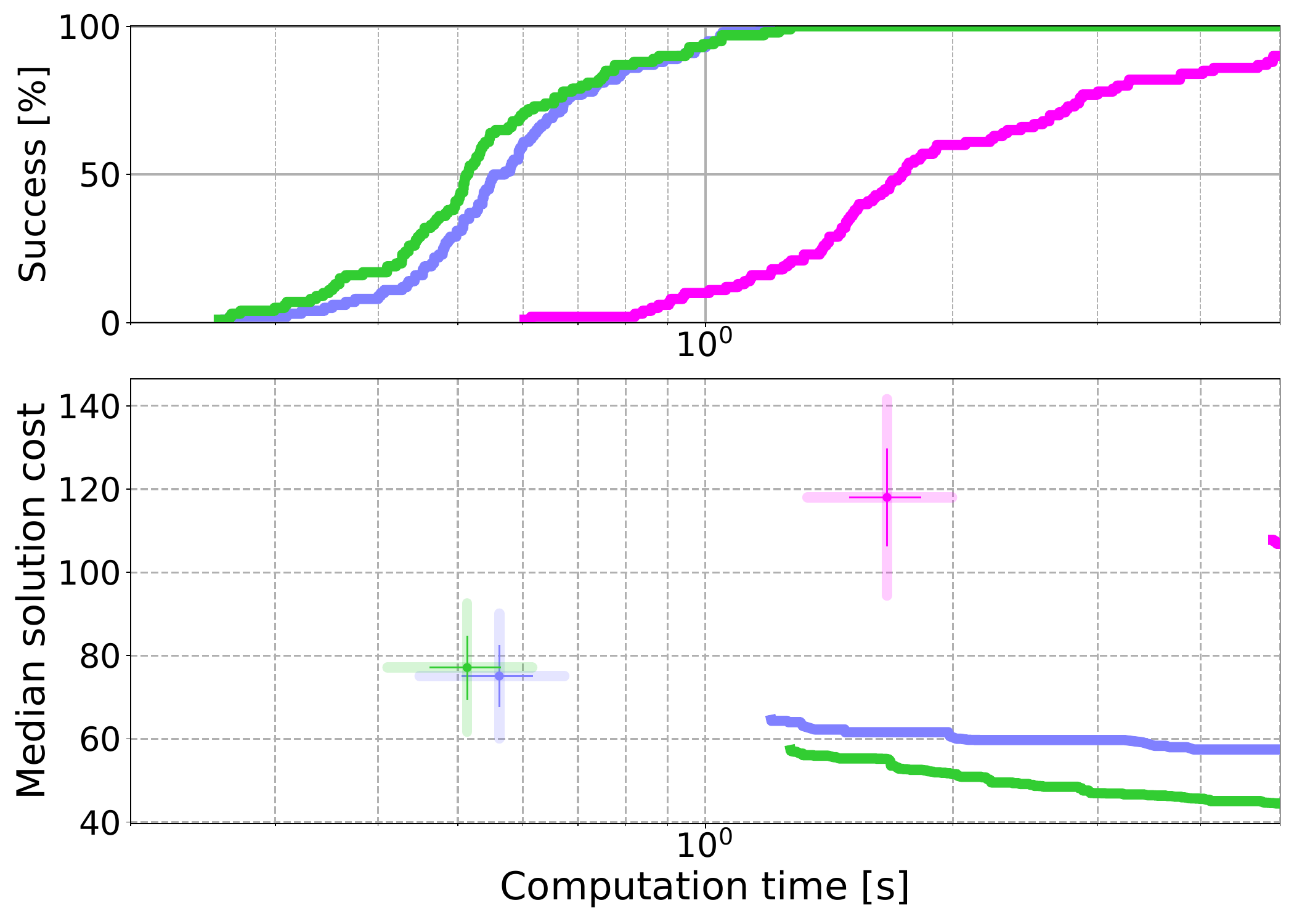
        } \label{dbs}
        }
  
}
\subfloat[\centering LAB2 (10-D Linearized Quadrotor)]{
        \scalebox{0.49}{ \includegraphics[width = \textwidth]{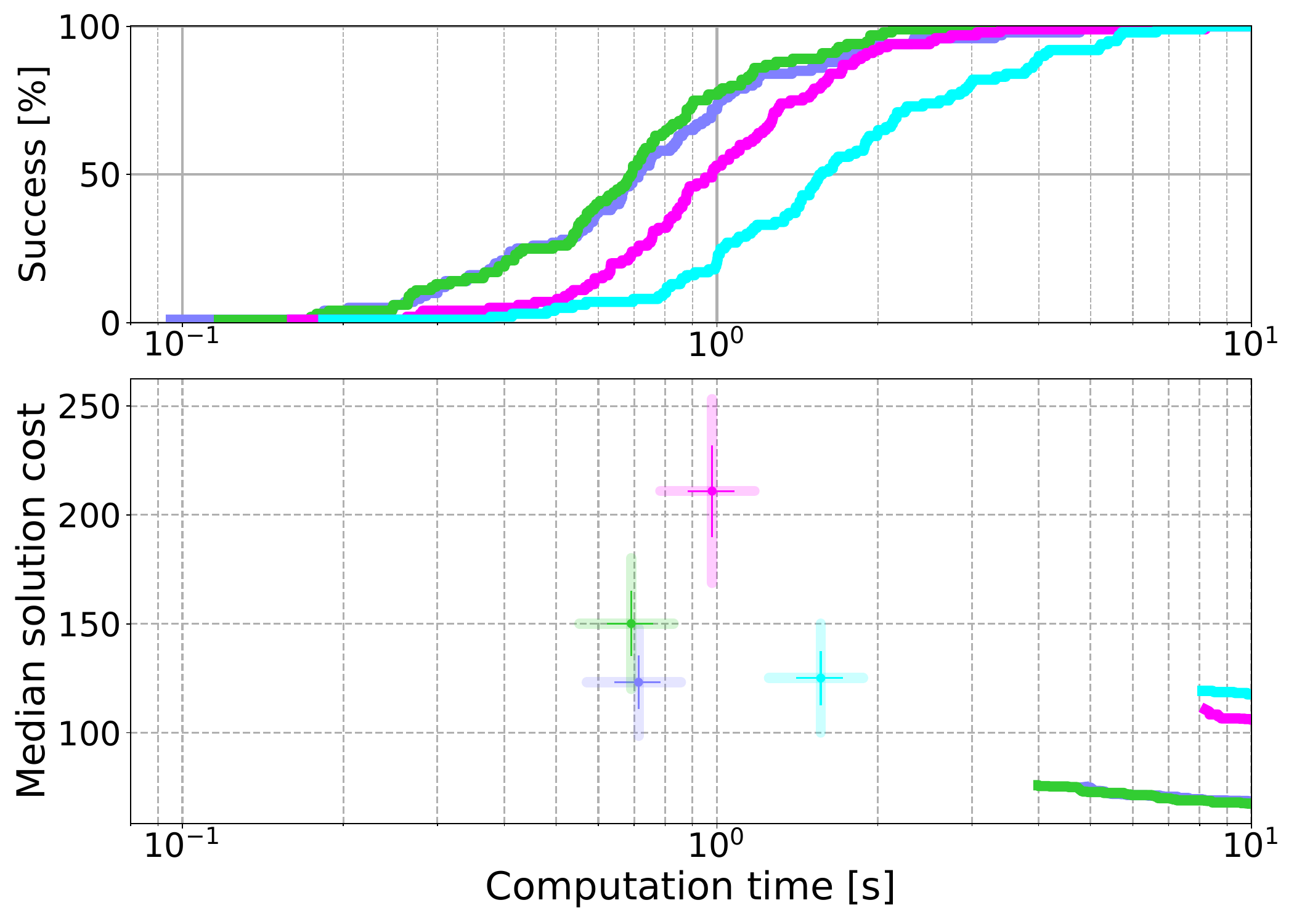}
         \label{elq}
        }
  
} 
\vspace{2.5mm}
\scalebox{0.7}{\includegraphics[width = \textwidth]{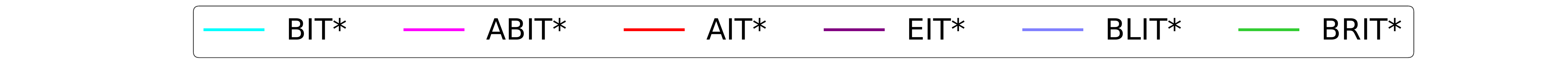} \label{lg} }
\captionsetup{justification=justified, singlelinecheck=false}
\caption{Median solution cost and success rate over time of the evaluated planners in the non-manipulator domains, over 100 trials per planner, with 95$\%$ confidence intervals (CIs) in each plot. The median solution cost is $\infty$ while the success rate of a planner is below 50$\%$. The dots show the median initial solution times and costs with 95$\%$ CIs, and the shaded regions around the dots show the more conservative 99$\%$ CIs.
} 
\end{figure*}





\textbf{Planners and Implementation.}
We implemented \bl\ and \alg\ in the Open Motion Planning Library (OMPL)~\citep{sucan2012open}. We compared them with other sampling-based planners in OMPL, namely EIT*, AIT*, ABIT*~\citep{abit}, BIT*, and AORRTC~\citep{Wilson_2025}.\footnote{AORRTC is an anytime asymptotically optimal planner based on RRT-Connect that has shown strong performance on high-dimensional geometric manipulation problems, outperforming FCIT*~\citep{Wilson_2025} in the reported benchmarks. We therefore include only AORRTC as an additional baseline in the manipulator experiments.}
All planners are implemented in C++ and ran on a desktop computer with an Intel i7 CPU and 16GB of RAM under Ubuntu 20.04.\footnote{For the non-manipulator robots, collisions are checked at 200 segments between states, and the solution quality stayed the same when we increased this number to 10,000.}

\textbf{Benchmarks.}
Our evaluation covers four classes of motion planning, namely (i)~geometric planning in two abstract problems in $\mathbb{R}^8$ and $\mathbb{R}^{16}$, (ii)~nonholonomic planning with a 3D Dubins robot (5-D)~\citep{vana20minimal}, (iii)~two kinodynamic systems, a double integrator robot (4-D DIR)~\citep{webb2013kinodynamic,kinorrt*} and a 10-D linearized quadrotor (10-D~LQ)~\citep{kinorrt*}, and (iv)~geometric
manipulator planning with two robotic arms, a 7-DOF Panda and an 8-DOF Fetch, on problems from
MotionBenchMaker (MBM)~\citep{chamzas2021motionbenchmaker}.

\textbf{Parameters.}
Unless stated otherwise, all parameters were set as in~\citet{EIT}. We used the $k$-nearest-neighbor connection strategy in the abstract domains and the $r$-disk strategy in the lab scenes and the manipulator problems.
Each planner performed 100 trials. The batch sizes and the time limits per trial were 100 states and 10 seconds (s) in the abstract problems ($\mathbb{R}^8$ and $\mathbb{R}^{16}$), 200 states and 2s in LAB (4-D~DIR), 300 states and~5s in LAB1 (3D Dubins), 300 states and 10s in LAB2 (10-D~LQ), and 100 states and 10s in the Panda (7-DOF) and Fetch (8-DOF) manipulator problems. For the kinodynamic systems, the fixed-final-state free-final-time optimal controller~\citep{kinorrt*} serves as the \emph{steering} function that computes the optimal trajectory between states, and the heuristic value and the admissible edge cost are derived from this controller. In the Dubins domain, these values are derived from the 3D Dubins model. In all figures, green and red dots denote \si\ and \sg, respectively.

\subsection{Abstract Problems}

 \textbf{Wall Gap.} This domain, inspired by EIT*~\citep{EIT}, has a wall with a narrow passage and several staggered bottlenecks (Fig.~\ref{fig:gap}). It is particularly challenging because the homotopy class of the shortest path is accessible only through a cluster of very low-clearance openings near the central wall, whereas other homotopy classes are easier for a sampling-based planner to discover and explore. Appendix~\ref{app:domains} details its geometry and topology.

 As Fig.~\ref{wg16} shows, \alg\ achieves a median initial solution time about $1.87 \times$ faster than EIT* or ABIT* in $\mathbb{R}^{8}$, respectively.
 Similarly, \bm\ achieves a median initial solution time about $1.52 \times$ faster than EIT* or ABIT* in $\mathbb{R}^{8}$, respectively. It also finds shorter initial paths and converges to the optimum faster than these two planners.

\textbf{Goal Enclosure.} This scenario (Fig.~\ref{fig:enclosewithgap}) poses two difficulties for SBMP with heuristics, namely
(i)~many invalid edges near \si, \sg, and the wall between them, particularly as the RGG becomes denser,
and
(ii)~a highly inaccurate heuristic, which often drives the search into local minima. Lazy heuristic search in SBMP aggravates both difficulties.

Figs.~\ref{weg8} and~\ref{weg16} show the results in $\mathbb{R}^{8}$ and $\mathbb{R}^{16}$, respectively.
In $\mathbb{R}^{8}$, BIT* and ABIT* do not reach a 100$\%$ success rate. In~$\mathbb{R}^{16}$, \alg\ and EIT* consistently reach a 100$\%$ success rate, whereas the other planners perform much worse, with $29\%$ for ABIT* and BIT* and only $11\%$ for AIT*.
\alg\ also outperforms EIT* in the key metrics. Its median initial solution time is $2.35\times$ and $2.14\times$ faster than that of EIT* in~$\mathbb{R}^{8}$ and~$\mathbb{R}^{16}$, respectively.
Similarly, \bl\ is
2.17$\times$ and 2.08$\times$ faster than EIT* in~$\mathbb{R}^{8}$ and~$\mathbb{R}^{16}$, respectively.
It also finds shorter initial paths and converges to the optimum faster.


\textbf{Metrics for the Robotic Systems.} For the robotic systems, we use two additional metrics to compare the final solution costs of two planners A and B, namely the \emph{improvement ratio} (IR),
$$ \text{IR} = \frac{\text{cost}(A)}{\text{cost}(B)}, $$
and the \emph{reduction percentage} (RP),
$$ \text{RP} = \frac{\text{cost}(A)-\text{cost}(B)}{\text{cost}(A)}\times 100. $$

\begin{table*}[!t] 
\centering
\resizebox{\textwidth}{!}{%
\begin{tabular}{@{}lccccccc@{}}
\toprule
Robot System & BIT*  & AIT* & ABIT* & EIT* & \bl\ & \alg \\
\midrule
4-D Double Integrator Robot &1.06 (5$\%$) & 1.71 (42$\%$) & 1.09 (8$\%$) & 2.65 (62$\%$)  & 1.01 ($1\%$) & 1.0 ($0\%$) \\
\hline
3D Dubins (5-D) & --- & ---  &2.38 (58$\%$) & --- & 1.29 (23$\%$) & 1.0 ($0\%$)\\
\hline
10-D Linearized Quadrotor & 1.75 (43$\%$) & --- &1.57 (36$\%$) & --- &1.02 ($2\%$) & 1.0 ($0\%$) \\
\bottomrule

\end{tabular}%

}
\captionsetup{justification=justified, singlelinecheck=false}
\caption{Final median solution costs for the non-geometric real-world robotic systems, reported as the improvement ratio (IR) of \bm\ over each planner, with the corresponding reduction percentage (RP) in brackets.
The IR is the ratio of the planner's median final cost
to that of \bm, so a larger value means a greater
improvement by \bm.
A dash (``$-$'') marks a planner whose success rate is below 50$\%$.
}
\label{tb1}
\end{table*}

\subsection{4-D Double Integrator Robot}

The double integrator robot (DIR)~\citep{kinorrt*,webb2013kinodynamic} is a simplified yet realistic kinodynamic system with second-order dynamics, controlled through its acceleration. Its state space is 4-D, with states $x = [l^T~v^T]^T$, where $l$ denotes the 2D position and $v$ the 2D velocity. We evaluate all planners with this system in a $14\times8\,\mathrm{m}^2$ lab environment, with $v \in[-2,2]^2\,\mathrm{m/s}$ (Fig.~\ref{di}).
The lab combines start and goal enclosures, narrow passages, irregular obstacle layouts, sharp turns, dead ends, and multiple homotopy classes, which stress sampling-based motion planning with heuristic search increasingly as the RGG becomes denser (Appendix~\ref{app:domains}).

As Fig.~\ref{DI} shows, EIT* ($89\%$) and AIT* ($70\%$) do not reach a $100\%$ success rate, unlike the other planners. \bm\ achieves a median initial solution time $3.3\times$ and $7.3\times$ faster than ABIT* and BIT*, respectively, and \bl\ $2.2\times$ and $4.8\times$ faster than ABIT* and BIT*, respectively.
Compared with BIT*, the best-performing planner of the other, Uni-HS-based class in this domain, \alg\ achieves a median final-cost IR of 1.06, that is, an RP of $5\%$ (Table~\ref{tb1}).

\subsection{3D Dubins Robot (5-D)}
The 3D Dubins path~\citep{vana20minimal} is a widely used model for fixed-wing UAVs and underwater robots, with bounded curvature and pitch. The state of the system is $[x,y,z,\phi,\gamma]$, where $[x,y,z]$ denotes the 3D location, $\phi$ the heading angle, and $\gamma$ the pitch angle. We test each planner in an $18\times10\times8\,\mathrm{m}^{3}$ lab environment (LAB1, Fig.~\ref{labs3}), with $\phi$ in $[0,2\pi]$ and $\gamma $ in $ [-15^{\circ},20^{\circ}]$.
Computing minimal 3D Dubins paths is computationally expensive because of the decoupled horizontal and vertical planning, the constraints on curvature and pitch angle, and the iterative optimization that refines the path. These factors make edge computation and collision detection challenging. The domain also has (i)~a narrow passage, which challenges random sampling and lazy heuristic search because fixed heuristics are inherently inaccurate, and (ii)~closely spaced obstacles, which complicate collision detection and the analysis of path feasibility.

As Fig.~\ref{dbs} shows, only \alg\ reaches a 100$\%$ success rate, whereas the other planners, including BIT* (46$\%$), ABIT* (90$\%$), and EIT* (AIT*), do not. \alg\ finds initial solutions 3.3$\times$ faster than ABIT* in terms of median time, and \bl\ 2.96$\times$ faster. Compared with ABIT*, the best-performing Uni-HS-based
planner in this domain, \alg\ achieves a median cost IR of 2.38, that is, an RP of 58$\%$ (Table~\ref{tb1}).

%

%

\subsection{10-D Linearized Quadrotor}
 In LAB2 (Fig.~\ref{lq}), we use the linearized quadrotor model of~\citet{kinorrt*}. Its 10-D state, $x = [l^T~v^T~r^T~w^T]^T$, comprises the 3D location $(l)$, velocity $(v)$, 2D orientation $(r)$, and angular velocity $(w)$.\footnote{\scriptsize Sampling intervals for each planner: $l$ covers an $18 \times 10 \times 8$ $\mathrm{m}^3$ space, $v$ ranges within $[-2.5,2.5]^3 $ $\mathrm{m/s}$, $r$ within $ [-1.5,1.5]^2 $ rad, and $w$ within $ [-4,4]^2$ rad/s.} This domain is tailored to the 10-D LQ and contains non-convex corridors and narrow passages that create severe connectivity bottlenecks. Its concave geometry produces a systematic mismatch between heuristic guidance and feasible kinodynamic progress (Appendix~\ref{app:domains}).
 
 
 AIT* and EIT* fail in this domain because of their many NN queries and frequent edge-cost computations.
As Fig.~\ref{elq} shows, \alg\ finds initial solutions 1.45$\times$ faster than ABIT* in terms of median time, and \bl\ 1.37$\times$ faster. Compared with ABIT*, the best-performing Uni-HS-based
planner in this domain, \alg\ achieves a median cost IR of 1.57, that is, an RP of 36$\%$ (Table~\ref{tb1}).

\subsection{Manipulator Problems}
\begin{figure*}[!t]
  \centering
    \subfloat[\centering Panda Arm (7-DOF): Bookshelf Interior]{%
    \includegraphics[width=0.4\textwidth]{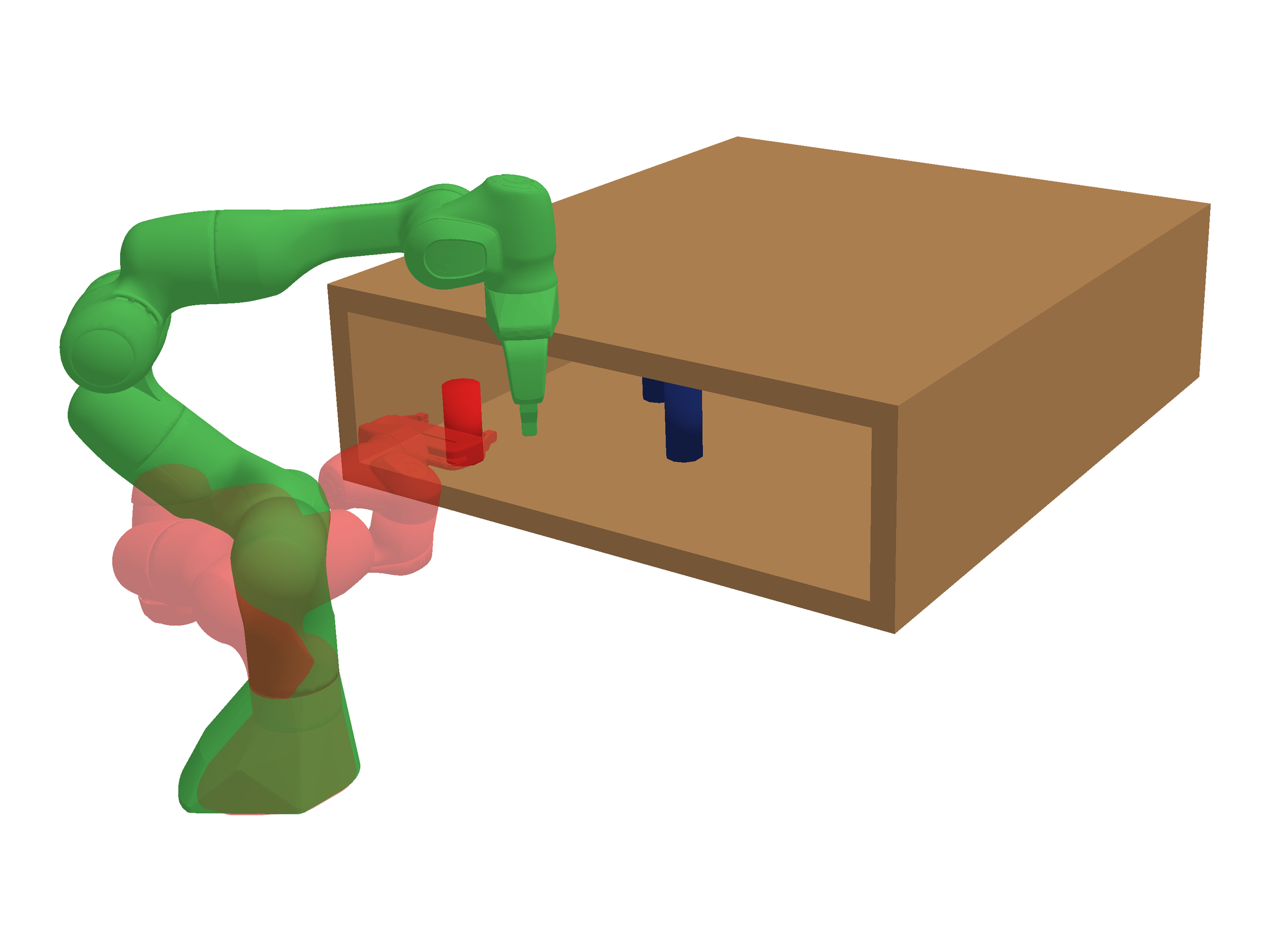}\label{fig:hard:panda}}\hfill
    \subfloat[\centering Fetch (8-DOF): Table Under Pick]{%
    \includegraphics[width=0.4\textwidth]{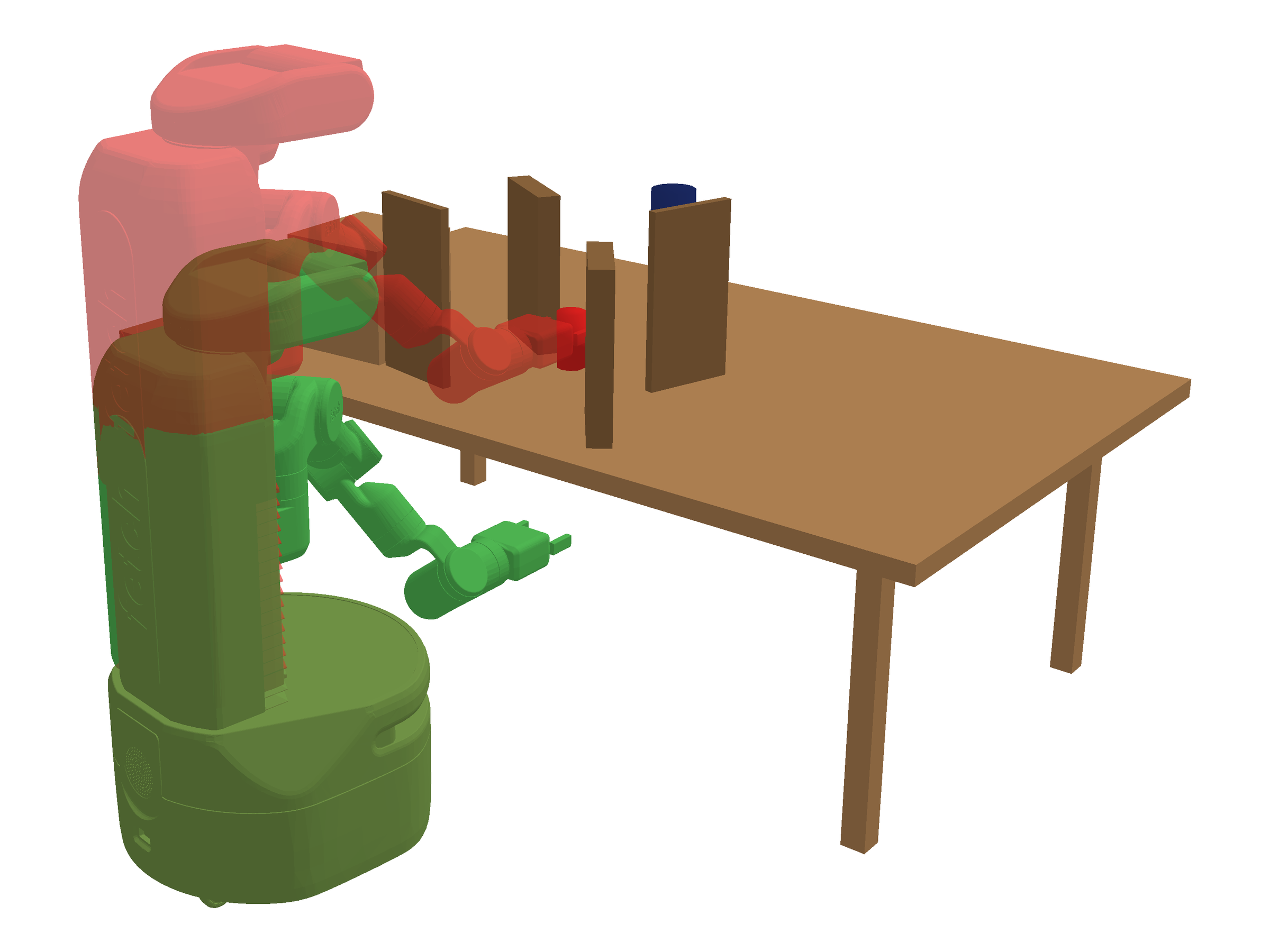}\label{fig:hard:fetch}}

  \captionsetup{justification=justified, singlelinecheck=false}
\caption{Two manipulation instances from \textsc{MotionBenchMaker}~\citep{chamzas2021motionbenchmaker},
for the 7-DOF Panda arm (Fig.~\ref{fig:hard:panda}) and the 8-DOF Fetch (torso lift and arm,
Fig.~\ref{fig:hard:fetch}). The start and goal configurations are shown in green (\cbar{figstart}) and red (\cbar{figgoal}),
respectively. Furniture and boxes
(\cbar{figobst}) are obstacles, navy cylinders (\cbar{figcan}) are obstacle cans, and the red
cylinder (\cbar{figtarget}) is the \emph{target can}, enclosed by the goal gripper.}
\label{fig:hard-cases}
\end{figure*}
\begin{figure*}[!ht]
  \centering
\subfloat[\centering Panda Arm (7-DOF), FCL]{
        \scalebox{0.49}{ \includegraphics[width = \textwidth]{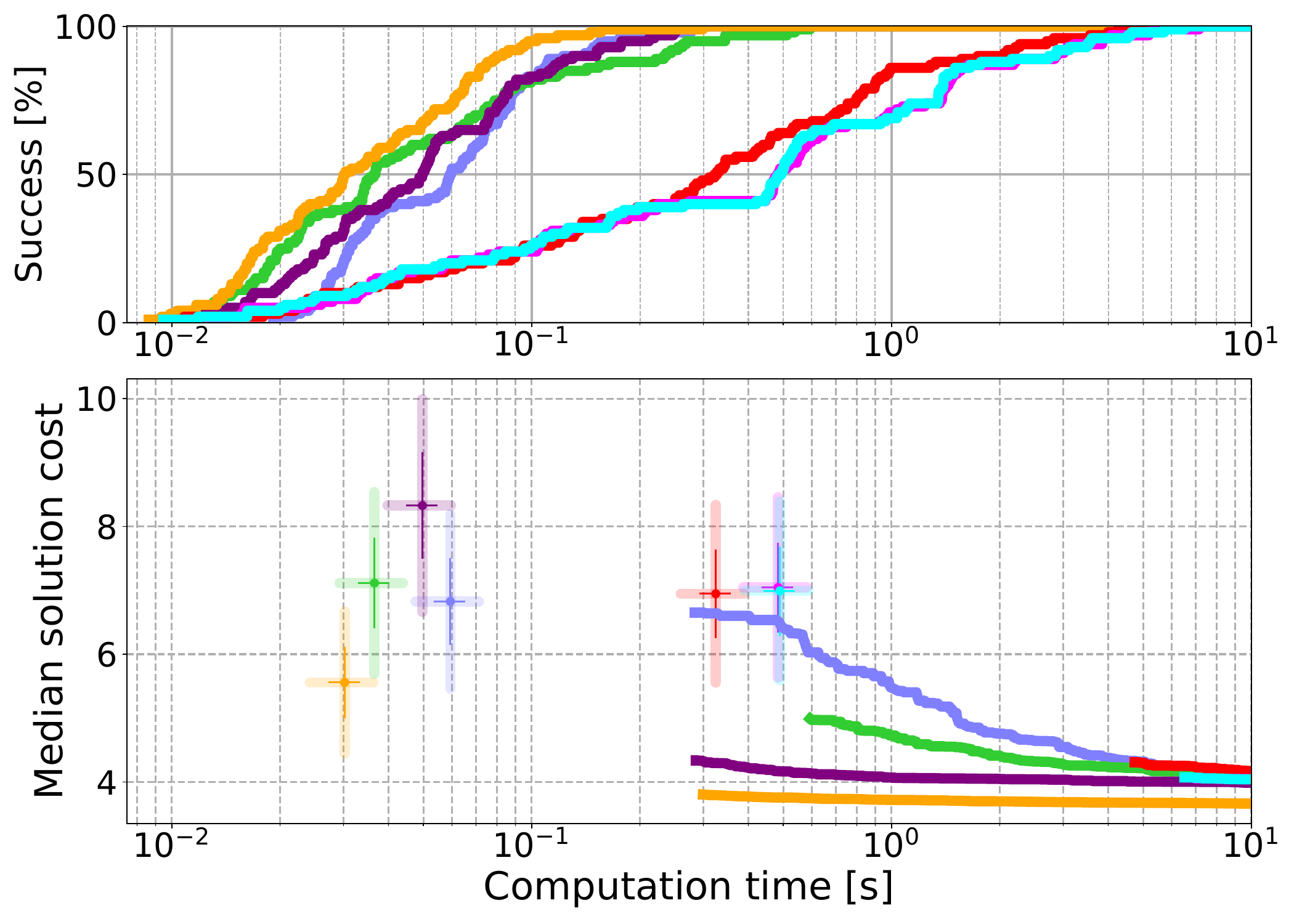} \label{panda} }  
}
\subfloat[\centering Panda Arm (7-DOF), VAMP]{
        \scalebox{0.49}{ \includegraphics[width = \textwidth]{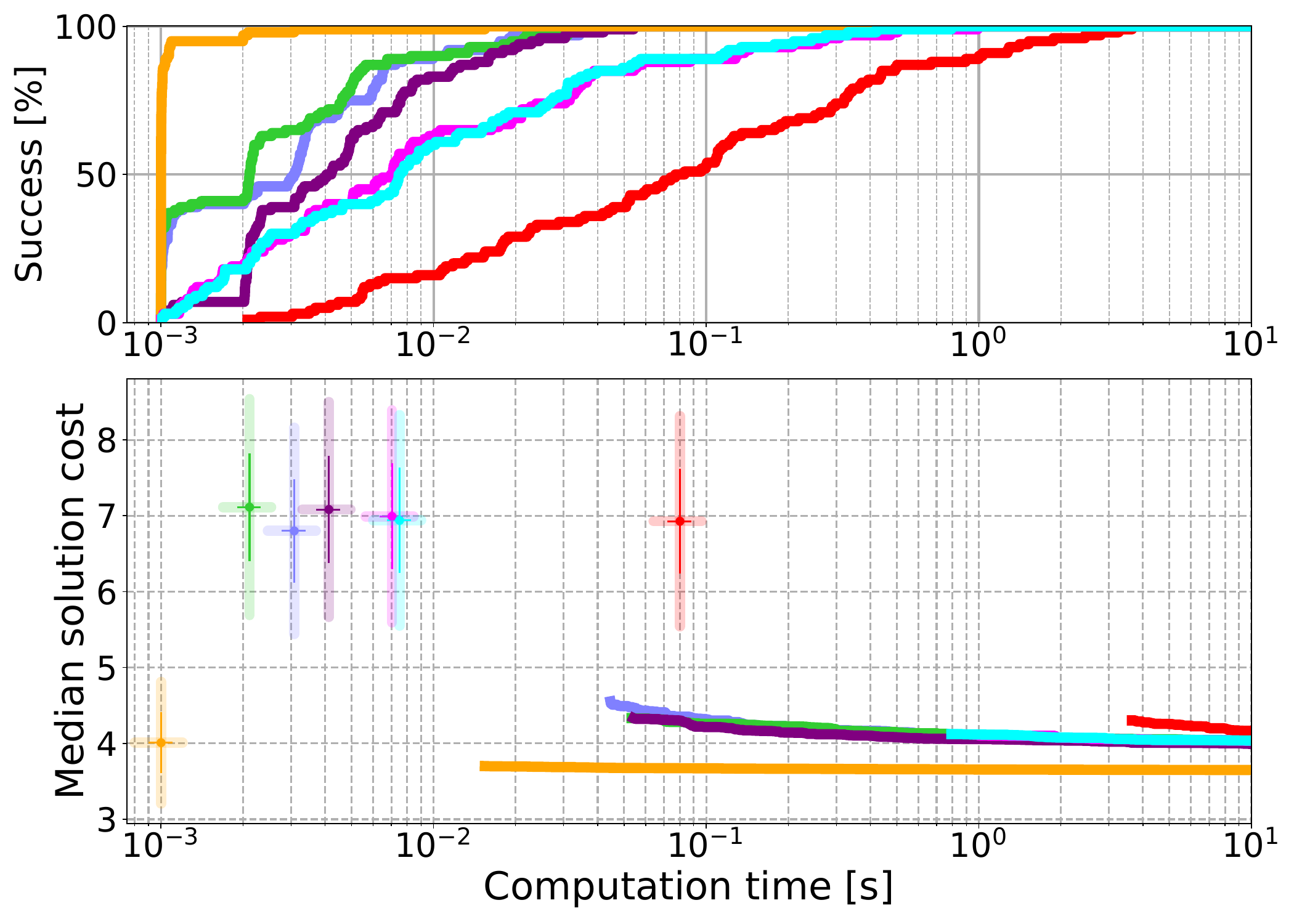} \label{pandavamp} }  
}

        \subfloat[\centering {Fetch (8-DOF), FCL}]{
        \scalebox{0.49}{ \includegraphics[width = \textwidth]{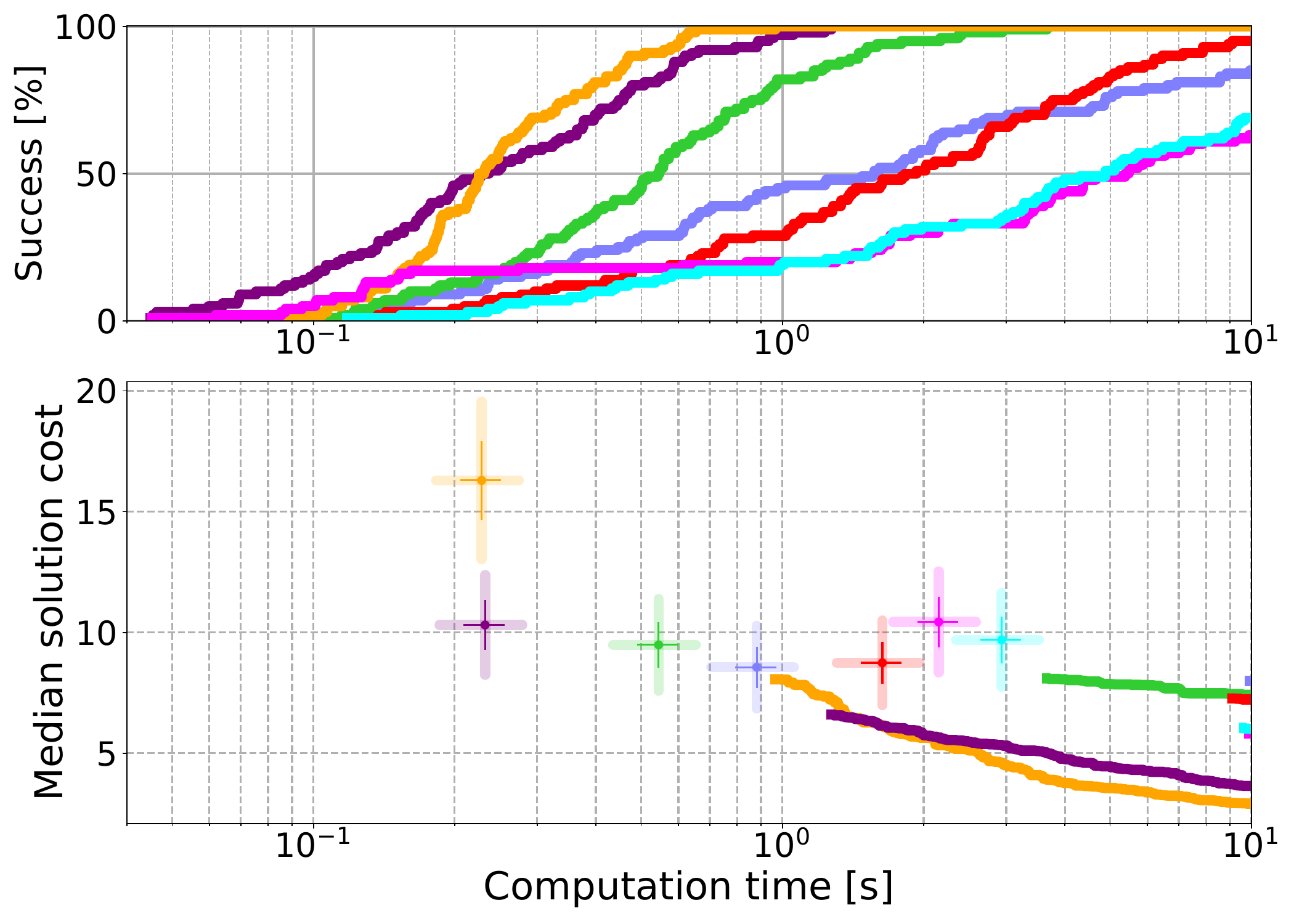}
         \label{fetch}
        }
  
}
        \subfloat[\centering {Fetch (8-DOF), VAMP}]{
        \scalebox{0.49}{ \includegraphics[width = \textwidth]{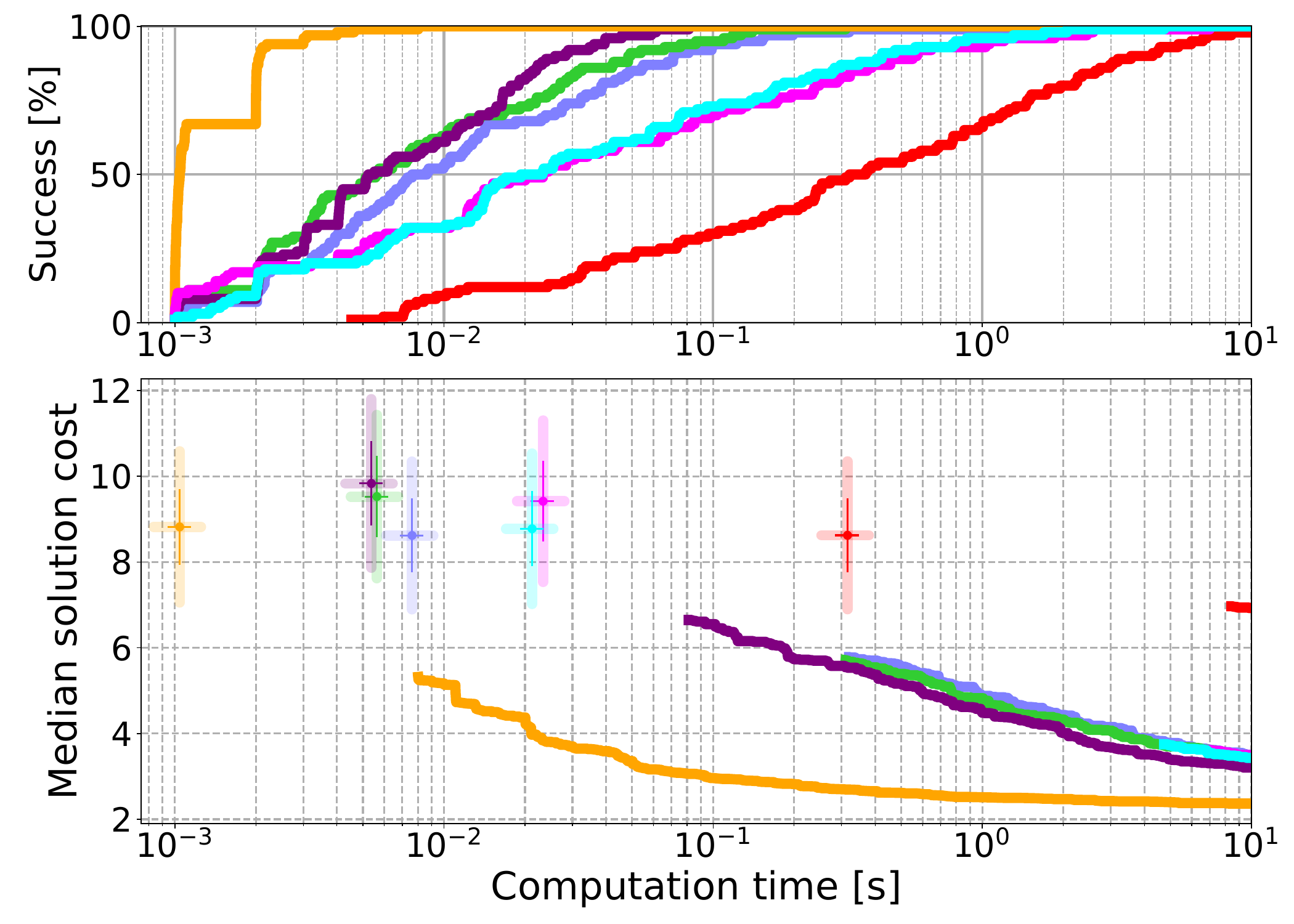}
         \label{fetchvamp}
        }
  
}
\vspace{2.5mm}
\scalebox{0.7}{\includegraphics[width = \textwidth]{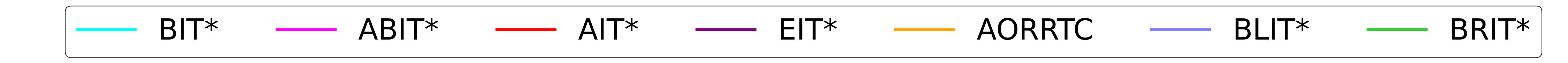} \label{rrtclg} }
\captionsetup{justification=justified, singlelinecheck=false}
\caption{Median solution cost and success rate over time of the evaluated planners on the manipulator problems, over 100 trials per planner, with 95$\%$ confidence intervals (CIs) in each plot. The median solution cost is $\infty$ while the success rate of a planner is below 50$\%$. The dots show the median initial solution times and costs with 95$\%$ CIs, and the shaded regions around the dots show the more conservative 99$\%$ CIs.
} 
\end{figure*}

Manipulator motion planning is an important application of sampling-based motion planning. It often involves high-dimensional configuration spaces in which feasible motions must respect joint limits and avoid self-collisions and obstacles~\citep{chamzas2021motionbenchmaker,VAMP}.\footnote{For the manipulator problems, we reset the S-CD resolution whenever a new batch of samples is added before the first feasible solution is found, and we keep the original maximum-resolution update policy during the search but cap the resolution at the previous batch's maximum. Collisions are checked with FCL~\citep{pan2012fcl}
at a fixed resolution of 32 checks per radian of joint-space motion for the
Panda and the Fetch, identically for all planners. We repeat all manipulator
experiments with the vectorized collision checker of VAMP~\citep{VAMP}, which
validates eight configurations per SIMD pass at the same resolution.} We evaluate each planner with two collision checkers, namely (i)~the Flexible Collision Library (FCL)~\citep{pan2012fcl}, which checks one intermediate state at a time along a candidate edge, and (ii)~VAMP~\citep{VAMP}, which validates an entire edge by checking evenly spaced intermediate states in parallel with SIMD instructions~\citep{ramsey2024collision}.

\textbf{Lazy Edge Evaluation with Vectorized Collision Checking.}
The S-CD of EIT*, \bl, and \bm\ checks intermediate states along an edge at increasing resolutions, which does not match the SIMD passes of VAMP. We therefore count their sparse checks in whole SIMD passes, identically for the three planners, and the other planners already use the vectorized collision checking of VAMP (Appendix~\ref{app:vamp} gives the details).

\subsubsection{Franka Emika Panda (7-DOF)}
The Franka Emika Panda~\citep{franka2017panda} is a robot
arm widely used in sampling-based motion planning research and the standard single-arm
platform of recent benchmark suites. Its task, problem 79 of the MBM scene~\emph{bookshelf\_small}~\citep{chamzas2021motionbenchmaker}, is to reach a can inside a bookshelf through the shelf opening (Fig.~\ref{fig:hard:panda}). The narrow opening restricts the feasible motions of the arm, which must fold through it without touching the shelf boards or the other cans.

With FCL (Fig.~\ref{panda}), all planners reach a 100$\%$ success rate. \bm\ achieves a median initial solution time 1.25$\times$ faster than EIT* and more than an order of magnitude faster than BIT*, ABIT*, and AIT*, and only AORRTC outperforms \bm. Its initial solutions are also shorter than those of EIT*. However, the solution costs of \bl\ and \bm\ converge more slowly than those of the other planners.

With VAMP (Fig.~\ref{pandavamp}), all planners again reach a 100$\%$ success rate, and the median initial solution times decrease by more than an order of magnitude. \bm\ finds initial solutions 1.16$\times$ faster than EIT* and is outperformed only by AORRTC, and the solution costs of \bl\ and \bm\ still converge more slowly than those of the other planners.

\subsubsection{Fetch Mobile Manipulator (8-DOF)}
Fetch~\citep{wise2016fetch} is a common research platform for mobile
manipulation, and its arm-plus-torso configuration appears in the same
benchmark suites. We plan for its
7-DOF arm together with the torso lift, with the base held fixed. Its task is problem 3 of the MBM scene~\emph{table\_under\_pick}~\citep{chamzas2021motionbenchmaker}. Starting with the arm tucked below the table top, the robot must raise its torso and reach over the table edge to a can standing among boxes and upright panels (Fig.~\ref{fig:hard:fetch}). The task requires coordinated arm and torso motion around the table edge and the obstacles while avoiding self-collisions.

With FCL (Fig.~\ref{fetch}), only \bm, EIT*, and AORRTC
reach a $100\%$ success rate, whereas AIT*, \bl, BIT*, and ABIT* reach success rates of $95\%$, $79\%$, $69\%$, and $63\%$, respectively.
EIT* and AORRTC find their initial solutions faster than \bm, but \bm\ finds initial solutions of lower cost than either planner.
As on the Panda, \bl\ and \bm\ improve their solutions more slowly than the other planners.

With VAMP (Fig.~\ref{fetchvamp}), all planners except AIT* reach a 100$\%$ success rate, and the median initial solution times decrease by one to two orders of magnitude. In this setting, AORRTC and EIT* find initial solutions faster than \bm, and only \bl\ finds a slightly shorter solution than EIT*. As on the Panda, the solution costs of \bl\ and \bm\ still converge more slowly than those of the other planners.

\textbf{Discussion.} The advantage of \bl\ and \bm\ is smaller on our manipulator problems than in the non-manipulator domains. The bounded reachable workspace of fixed-base manipulators, together with goal configurations that often place the gripper near obstacles such as shelves or tables, may make the connectivity of the start and goal search directions highly asymmetric. For example, among the first 1000 samples drawn in a Panda instance, 843 can be connected to the start by a collision-free straight edge but only 7 to the goal, compared with 122 and 2, respectively, in a Fetch instance. This high connectivity may mislead bidirectional heuristic search into exploring many seemingly promising but unproductive candidate connections in one search direction, which incurs substantial overhead from nearest-neighbor queries and possibly unnecessary sparse collision detection before the first feasible solution is found.

Because the reachable workspace is limited by the physical dimensions of the robot, the solution paths of these manipulator problems are also relatively short, so bidirectional expansion and search-tree repair may save relatively little search effort. The relatively low cost of rejecting certain invalid edges may further reduce the benefits of both bidirectional heuristic search and lazy edge evaluation. We attribute the slower convergence of the solution cost mainly to the conservative termination conditions of \bl\ and \bm. Nevertheless, \bm\ remains competitive in finding initial solutions and is robust across the evaluated manipulator problems.

In contrast, larger planning environments, whose spatial extent is not bounded by the physical dimensions of the robot, may contain infeasible connections that require more expensive collision checking and more extensive tree search, which makes lazy edge evaluation, bidirectional heuristic search, and incremental repair more advantageous. Nonholonomic and kinodynamic systems can be expensive in edge-cost evaluation as well as in collision checking, since they may require steering functions or the solution of optimal control problems. In geometric manipulator problems, in contrast, edge costs are inexpensive to compute, and collision checking is the main computational expense. The former systems are therefore more demanding tests of a lazy edge evaluation framework and of an efficient algorithmic foundation, and they are where \bl\ and \bm\ show their clearest advantages.

\textbf{Batch Size.} The advantage of AORRTC in our manipulator experiments may be due in part to the batch size of 100 samples used by the Bw-SBMP planners, whereas AORRTC samples incrementally. Bw-SBMP planners often need several batches before their graphs contain a feasible path, and each batch incurs the cost of searching the graph again. Based on our experimental observations, we hypothesize that this advantage diminishes with larger batches, with which a feasible path may already exist after the first batch. Our manipulator experiments are intended mainly to demonstrate the generality of the framework across robot models, not to provide a comprehensive study of manipulator motion planning. A more comprehensive investigation, including the choice of batch size, is left to future work.

\section{Limitations}\label{limita}
  \alg\ mitigates the computational overhead in high-dimensional continuous state spaces and outperforms \bl\ in most of our evaluated domains, but it still has to repair invalid search trees, which takes additional processing time. For example, in a low-dimensional setting, the forward search tree may contain a large share of invalid states while the backward tree is valid. Restarting the forward search can then be computationally preferable to repairing it and may find an initial solution faster. S-CD is also used for edges far from high-risk collision regions until the initial solution is found, which seems unnecessary. On manipulator planning problems, the advantages of lazy bidirectional heuristic search may be diminished by the characteristics of the planning domain itself under the current lazy edge evaluation strategy and conservative termination condition. Finally, \bl\ and \bm\ rely mainly on a conservative termination condition, which may lead to unnecessary expansions and slightly longer search times.

\section{Conclusions}
\label{sec:conclusion }

We considered optimal sampling-based motion planning in high-dimensional continuous state spaces, where collision checks, nearest-neighbor queries, and the curse of dimensionality still incur computational overhead as the number of samples grows, and where unidirectional heuristic search adds inefficiencies of its own. Whether a batch-wise sampling-based motion planner based on anytime incremental lazy bidirectional heuristic search can preserve the MMP and optimality and deliver practical gains in search efficiency was an open question.

We answered this question affirmatively with the first algorithmic framework that brings anytime incremental lazy bidirectional heuristic search into batch-wise sampling-based motion planning, instantiated as \bl\ and \alg. \bm\ showed that an invalid search tree can be repaired efficiently without complex algorithmic components, such as those proposed by~\citet{aine2013truncated}, and without restarting from scratch. \alg\ is the first anytime incremental bidirectional heuristic search algorithm within batch-wise sampling-based motion planning, enabled by a lazy tree-repair strategy that recovers efficiently from graph invalidation. In our experiments, \bl\ and \alg\ found initial solutions quickly and converged rapidly to the optimal solution. More broadly, our work suggests that bidirectional heuristic search is not only an alternative search direction for sampling-based motion planning, but also an algorithmic foundation for efficient and scalable optimal motion planning in high-dimensional continuous state spaces, especially for complex non-geometric robotic systems.

 \textbf{Future Work.} We aim to reduce or eliminate the limitations discussed in Sec.~\ref{limita}, and thereby to improve search efficiency further. Our results also suggest that bidirectional heuristic search may outperform search with an inadmissible heuristic in runtime while preserving optimality, which inadmissible heuristics do not.
 For real robotic systems, particularly nonholonomic and kinodynamic systems in high-dimensional continuous state spaces, the curse of dimensionality remains a fundamental challenge even with informed sampling (Sec.~\ref{subsec:optimizations}, \textbf{O3}). Dynamic constraints, such as velocity, angular-velocity, torque, and jerk limits, make high-dimensional sampling even less efficient. It is therefore necessary to determine a theoretical lower bound for the hyperspheroid in geometric settings and for the informed set in kinodynamic settings~\citep{LES,YiTGSS18,kyaw2024greedy}.
Finally, we aim to extend \bl\ and \bm\ with the VAMP framework, to incorporate a tighter termination condition inspired by BTIT*~\citep{wang2026optimal}, and to develop kinodynamic VAMP-style planners.

\begin{acks}
This research was supported in part by the Technion Autonomous Systems Program (TASP) and by the Israeli Ministry of Science $\&$ Technology grant No. 3-17385.
\end{acks}


\bibliographystyle{SageH} 
\bibliography{blitstar.bib}

\appendix
\section{Benchmark Domains}\label{app:domains}
This appendix details the difficulties that three of the benchmark domains of Sec.~\ref{sec:experiments} pose for sampling-based motion planning with heuristic search.

\textbf{Wall Gap.} Geometrically, the central obstacle and the small obstacles around it form low-clearance passages, so the critical feasible regions occupy only a small fraction of the workspace. Sampling-based planners are therefore unlikely to place samples in these regions and may fail to establish collision-free local connections through the openings. Topologically, these openings belong to the homotopy class of the shorter path, whereas wider and more visible open regions lead the planner toward other feasible but longer homotopy classes. The core difficulty is thus not only the narrow passages, but their combination with geometric bottlenecks of small measure and a hard-to-discover homotopy class of the shortest path.

\textbf{4-D Double Integrator Robot (LAB).} The domain is designed to stress sampling-based motion planning with heuristic search through several compounding challenges, namely (i)~start and goal enclosures that restrict the feasible departure and arrival directions, (ii)~narrow passages that demand precise regulation of the dynamics for collision-free traversal, (iii)~irregular obstacle layouts that degrade simple distance-to-go heuristics and induce locally attractive but globally suboptimal expansions, (iv)~sharp turns that are difficult to negotiate under bounded velocity and acceleration, (v)~dead ends that amplify unproductive exploration and backtracking, and (vi)~multiple homotopy classes, which yield topologically diverse families of solutions. These challenges intensify as the random geometric graph (RGG) becomes denser, because a higher sampling density increases the number of vertices and of candidate transitions between neighbors, which inflates the effective branching factor and thereby the search effort and the computational cost.
The velocity constraints also require accurate handling of sharp turns and more complex planning of direction changes.

\textbf{10-D Linearized Quadrotor (LAB2).} Heuristics based on geometric proximity or on the unconstrained LQ cost-to-go often favor states near concave boundaries, whereas valid trajectories must follow the corridor through a sequence of intermediate states that may temporarily increase the heuristic cost. Heuristic-guided search can therefore spend substantial effort on locally attractive expansions near the corridor entrances and exits before it discovers the few gateway states that traverse the corridor. These effects grow as the RGG becomes denser, since open regions contribute many near-equivalent neighbors, which inflates the branching factor and increases the number of expansions and collision checks, and thus the runtime.

\section{Vectorized Collision Checking in Lazy Edge Evaluation}\label{app:vamp}
The S-CD of EIT*, \bl, and \bm\ validates intermediate states along an edge at increasing resolutions, and C-CD is performed when an edge becomes part of a candidate path or, in \bl\ and \bm, when certain additional conditions hold. This strategy does not match the model of VAMP, which instead
validates a vector-width block of $w$ configurations per SIMD pass ($w=8$ with Advanced Vector Extensions 2 (AVX2)). We therefore count sparse checks in whole SIMD passes. A sparse check at
level~$k$ evaluates $w\lceil k/w\rceil$ states, i.e., $k$ rounded up to a multiple of $w$, in $\lceil k/w\rceil$ passes, edges with
at most $w$ interior states are validated completely in one pass, and resolution updates
are rounded to whole passes. This adaptation preserves the original search order
and edge management and reduces to the original
procedure when $w=1$. We apply it identically to EIT*, \bl,
and \bm\ to ensure a fair comparison, and the other planners already
use the vectorized collision checking of VAMP.

\end{document}